\pdfoutput=1

\documentclass{article} %
\usepackage{iclr2027_conference,times}

\usepackage[utf8]{inputenc} %
\usepackage[T1]{fontenc}    %
\usepackage{booktabs}       %
\usepackage{nicefrac}       %
\usepackage{microtype}      %
\usepackage{amssymb,amsmath,amsfonts,amsthm,bbm,dsfont}
\usepackage{verbatim,float}
\usepackage{graphicx,subfigure,psfrag,stackengine}
\usepackage{mathtools,enumitem}
\mathtoolsset{showonlyrefs}
\usepackage{tcolorbox}
\usepackage{breqn,lipsum}
\usepackage{thmtools,thm-restate}
\usepackage{array}
\usepackage{caption}
\usepackage{boldline}
\usepackage{multirow}
\usepackage{makecell}
\usepackage{mdframed}
\usepackage[colorlinks,citecolor=blue]{hyperref}
\usepackage{url}
\usepackage{wrapfig}

\usepackage{tikz}
\usetikzlibrary{shapes,arrows}

\usetikzlibrary{positioning, quotes}
\usepackage[ruled,vlined,linesnumbered]{algorithm2e}
\SetKw{Break}{break} 

\newtheorem{theorem}{Theorem}
\newtheorem{lemma}[theorem]{Lemma}
\newtheorem{corollary}[theorem]{Corollary}
\newtheorem{proposition}[theorem]{Proposition}
\newtheorem{remark}[theorem]{Remark}
\newtheorem{definition}[theorem]{Definition}

\def\shownotes{1}  %
\ifnum\shownotes=1
\newcommand{\authnote}[2]{$\ll$\textsf{\footnotesize #1 notes: #2}$\gg$}
\else
\newcommand{\authnote}[2]{}
\fi

\usepackage{accents}

\makeatletter
\newcommand*\rel@kern[1]{\kern#1\dimexpr\macc@kerna}
\newcommand*\widebar[1]{%
  \begingroup
  \def\mathaccent##1##2{%
    \rel@kern{0.8}%
    \overline{\rel@kern{-0.8}\macc@nucleus\rel@kern{0.2}}%
    \rel@kern{-0.2}%
  }%
  \macc@depth\@ne
  \let\math@bgroup\@empty \let\math@egroup\macc@set@skewchar
  \mathsurround\z@ \frozen@everymath{\mathgroup\macc@group\relax}%
  \macc@set@skewchar\relax
  \let\mathaccentV\macc@nested@a
  \macc@nested@a\relax111{#1}%
  \endgroup
}
\makeatother

\newcommand{\argmax}{\mathop{\mathrm{argmax}}}

\makeatletter
\newcommand{\setword}[2]{%
  \phantomsection
  #1\def\@currentlabel{\unexpanded{#1}}\label{#2}%
}
\makeatother

\def\cB{\mathcal{B}}

\def\cE{\mathcal{E}}

\def\cG{\mathcal{G}}

\usepackage{xparse}
\NewDocumentCommand{\D}{ d() }{%
  \ensuremath{\Delta_{#1}}%
}

\title{Fixed-Budget Target-Time Best-Arm Identification in Temporally Evolving Bandits}

\definecolor{authemailcolor}{RGB}{0,82,147}
\newcommand{\authemail}[1]{{\mdseries\color{authemailcolor}\texttt{#1}}}

\author{\hspace*{-\tabcolsep}%
\begin{tabular*}{\dimexpr\textwidth-\tabcolsep\relax}[t]{@{\extracolsep{\fill}}ccc@{}}
Dheeraj Baby & Yu-Xiang Wang & Rohit Pyati \\
\mdseries Amazon & \mdseries University of California, San Diego & \mdseries Amazon \\
\authemail{dheebaby@amazon.com} & \authemail{yuxiangw@ucsd.edu} & \authemail{pyarohit@amazon.com}
\end{tabular*}%
}

\makeatletter
\renewcommand\section{\@startsection{section}{1}{\z@}%
  {-1.2ex plus -0.4ex minus -.2ex}{0.9ex plus 0.2ex minus 0.1ex}%
  {\large\sc\raggedright}}
\renewcommand\subsection{\@startsection{subsection}{2}{\z@}%
  {-1.0ex plus -0.4ex minus -.2ex}{0.5ex plus .1ex}{\normalsize\sc\raggedright}}
\renewcommand\paragraph{\@startsection{paragraph}{4}{\z@}%
  {0.6ex plus 0.3ex minus .2ex}{-1em}{\normalsize\bf}}
\makeatother

\iclrfinalcopy %
\begin{document}

\maketitle

\begin{abstract}
Best-arm identification (BAI) in multi-armed bandits usually assumes stationary reward 
distributions while existing works on non-stationary BAI  typically chase an arm with 
largest average reward over a predefined timespan. We introduce the new setting of 
\emph{fixed-budget target-time BAI} where rewards may evolve away from a target
decision time, and the learner must identify the best arm at that target without
knowing the relevant temporal scale of non-stationarity in advance. 
This setting is motivated by laboratory studies that seek to
identify the intervention producing the most favorable outcome
at a target time --for example, at the beginning or at the end of a
prescribed treatment schedule. Observations farther from the target may be
less representative (i.e., \emph{biased}) and deploying or evaluating an arm can be costly. 
This introduces a unique challenge where 
a learner has to manage the budget constraint using the right amount of 
data that can strike an optimal bias-variance tradeoff when performing BAI. 
In this work, we 
explore the limits of identifiability for the target-time non-stationary 
BAI problem and 
propose an algorithm that is information-theoretically 
near \emph{optimal} (up to polylog factors) and \emph{does not} require a priori knowledge of drift. 
Experiments on 
synthetic and real-world data expose the strengths and weaknesses of the proposed 
methods over existing BAI algorithms. 
\end{abstract}

\section{Introduction}
In this paper, we study a new variant of the problem of Best Arm Identification (BAI) in multi armed bandits.
In the considered setup, a learner needs to identify the arm with highest reward at a prespecified target time.
However, it differs from the usual stationary formulation of BAI in that arm pulls reveal noisy observations
that are sampled from distributions that can be drifted away from the target-time reward distribution.
More precisely, associated with each arm, there is an expected reward stream $\mu_1,\ldots,\mu_T$, where $1$ 
denotes the target time and $2$ is the reward at the timestamp closest to the timestamp denoted by $1$ and so on. 
The progression of timestamps can be either retrospective (backward running) or prospective (forward running) depending on the application.
The reward of the arm, if observed, at time $t$ is given by $Y_t = \mu_t + \epsilon_t$ for some iid subgaussian noise $\epsilon$.
The learner is tasked to identify the best arm at time $1$ with a budget constraint that it can only perform atmost $B$ arm pulls before declaring the best arm.
When the learner decides to explore a particular arm, it receives a reward that
is sampled from the next available distribution of that arm based on pulled history of that arm so far. 
Hence the observed reward stream is emitted from a temporally varying distribution.

As a concrete practical motivation, consider a completed preclinical experiment 
comparing several treatment protocols. The actionable objective is to select
which protocol should be advanced to the next stage of investigation, and this
decision is naturally based on treatment efficacy at a prespecified
endpoint---the target time---rather than on average performance over the entire
treatment course. Although samples may have been collected and stored
throughout the duration of the study, 
obtaining the reward of interest from each sample can
require an expensive downstream annotation and expert interpretation. 
Hence the available annotation budget
may permit evaluation of only a subset of all stored samples. When target-time
observations do not clearly distinguish the leading treatments, earlier samples
offer additional statistical evidence. However, their relevance to the
target-time ordering may deteriorate as the biological system evolves. 

Pulling an arm corresponds to analyzing the next most recent unevaluated
sample from the cohort receiving that treatment protocol. 
The learner therefore begins
with samples closest to the treatment endpoint and consults progressively
earlier samples only when the recent evidence is insufficient to distinguish
the leading protocols. This exposes the central tradeoff of the setting:
incorporating older observations can reduce statistical uncertainty, but their
relevance to the terminal arm-ordering may deteriorate with temporal distance. 
Though we used the example of 
preclinical trials as a practical motivation, we emphasize that our 
setting, formally described in Fig.\ref{fig:setting}, is 
more broadly applicable. We
refer the reader to Appendix~\ref{app:practical-motivation} for other motivating 
applications for the non-stationary BAI framework.

More generally, non-stationary BAI presents two complementary challenges.
First, an \emph{exploration} challenge requires allocating the limited pull
budget toward promising arms rather than continuing to measure clearly
inferior ones. Second, an \emph{estimation} challenge requires reliably
inferring the ordering of arms at the target time from non-stationary
historical observations. Without structural knowledge of how rewards evolve, the learner must therefore
adapt to both which arms to continue sampling and how much historical data to use
when estimating their relative ordering. We study the statistical limits of
this problem and algorithmic designs that address these two challenges 
jointly.

Following is the list of our contributions:

\begin{itemize}
    \item We introduce and formalize fixed-budget target-time BAI with
    temporally ordered, non-stationary reward streams. Each arm's reward trajectory
    is fixed before interaction and is not altered by sampling. The reward 
    trajectory can be non-monotone and exhibit repeated reversals in 
    the relative ordering of
    the arms. The framework therefore separates the decision-relevant target-time
    ordering from stationary, horizon-average, and learning-curve objectives, and
    captures applications in which temporally displaced observations are
    informative but potentially mismatched; see introduction and 
    Appendix~\ref{app:practical-motivation} for motivating applications.

    \item We develop \texttt{SignCount-SH} (Algorithm \ref{alg:signcount-sh}), 
    which combines multiresolution pairwise sign estimation with the elimination structure of 
    Sequential Halving~\citep{seqhalving2013}. 
    We prove a high-confidence simple-regret guarantee (Theorem~\ref{thm:main}) and a 
    minimax lower bound matching upto poly-logarithmic factors (Theorem~\ref{thm:delta-minimax-lower-bound})
    over a complexity-bounded problem class.

    \item We evaluate the method on simulated and real datasets and show 
     performance improvements over existing baselines in non-stationary environments (Section~\ref{sec:experiments}). 
    Ablation studies further characterize when the proposed methods are most beneficial.
\end{itemize}

Due to space limitations, a discussion on related work is presented in Appendix \ref{app:related}.

\section{Setting} \label{sec:setting}

In this section, we formalize the problem setting and fix notations. The interaction protocol
is summarized in Fig.\ref{fig:setting}. Though we restrict to the scenario where 
an arm pull reveals one observation, extension of our results 
to the case where a pull results in 
a batch of observations is analogous.

\begin{figure}[h!]
	\centering
	\fbox{%
		\begin{minipage}{\dimexpr\linewidth-2\fboxsep-2\fboxrule\relax}
            \begin{itemize}
                \item The learner is given a maximum arm-pull budget $B$. Each arm $i \in \{1, \ldots, K \} := [K]$ has its own target-indexed reward stream
                $Y_{i,1},\ldots Y_{i,t}, \ldots Y_{i,T}$,
                where $t=1$ is closest to the target and larger $t$ is farther from it
                (older retrospectively or later prospectively). The reward model is
                \[
                    Y_{i,t}=\mu_i(t)+\epsilon_{i,t},
                \]
                where $\mu_i(t)$ may vary with depth $t$ and $\epsilon_{i,t}$ is independent mean-zero sub-gaussian noise.
            
                \item Let $N_i(b)$ denote the number of times arm $i$ has been pulled after $b$ total pulls across all arms. If the learner pulls arm $i$ at global pull $b+1$, it observes the next unrevealed sample in arm $i$'s target-indexed stream $Y_{i,N_i(b)+1}$.
            
                \item The learner chooses pulls adaptively. At each global pull $b+1$, conditional on the history
                $\mathcal F_b = \sigma\!\left(\left\{I_\ell,Y_{I_\ell,N_{I_\ell}(\ell-1)+1}\right\}_{\ell=1}^b\right)$,
                the learner selects an arm $I_{b+1}\in[K]$ to pull. The selected arm $I_{b+1}$ is $\mathcal F_b$-measurable.
            
                \item The learner stops after $B$ global pulls. $\sum_{i=1}^K N_i(B)= B$.
                \item The learner outputs a recommendation $\widehat i\in[K]$.
                Let $i^\star\in\arg\max_{i\in[K]}\mu_i(1)$ be the terminal-time best arm.
                The objective is to control the 
                simple regret by reducing  $\mathbb P(\mu_{i^*}(1) - \mu_{\hat i}(1) > \epsilon)$ for any $\epsilon \ge 0$, subject to the budget cap $B$, 
                where the probability is wrt randomness in observations and algorithms.
            \end{itemize}
        \end{minipage}%
	}
	\caption{Problem setting for target-time non-stationary BAI under budget constraints}
	\label{fig:setting}
\end{figure}

\paragraph{Assumptions. }We consider the class of instances where the mean gaps $\Delta_{a,b}(t) = \mu_a(t) - \mu_b(t)$ 
are uniformly bounded. That is $|\Delta_{a,b}(t)| < \infty$ for any time $t$ and for any pair of arms $a$ and $b$.
Further, we assume that the sub-gaussian parameter of the noise of the observations $Y_{i,t}$ 
is known to be $\sigma$. Let $\Delta_a := \mu_1(1)- \mu_a(1)$.  Without loss of generality, we suppose that arm 1 is optimal 
at terminal time 1 and that $0 < \Delta_2 \le \ldots \le \Delta_K$.

\section{Main Results}
In this section, we present our main algorithm, its bounds, 
followed by a nearly matching information theoretic lower bound on 
simple regret. All proofs are deferred to Appendix~\ref{app:proofs}.

\subsection{Algorithm}

\begin{figure}[!t]
\begin{algorithm}[H]
\caption{\textsc{Multi-Resolution-Duel}}
\label{alg:sign}

\KwIn{Arms $a, b$. Their reward stream $Y_{r,1},\ldots,Y_{r,n}$ for $r=a, b$; Confidence parameter $\delta$, 
noise-std deviation $\sigma$.}
\KwOut{Estimate of which arm has higher terminal mean}

$j \gets \lfloor\log_2n \rfloor; \quad W_{a,b}\gets 1/2$\; 
\For{$i=0,\ldots,j$}{
    $k_i \gets 2^i; \quad q_i(\delta) = 2\sigma \sqrt{\frac{2}{k_i} \log(\frac{\pi^2 K (i+1)^2}{3\delta})}$ \;
    $\hat \mu_a(k_i) \gets 1/k_i \sum_{r=1}^{k_i} Y_{a,r}$;
    $\hat \mu_b(k_i) \gets 1/k_i \sum_{r=1}^{k_i} Y_{b,r}$;
    $\hat d_{a,b}(k_i) = \hat \mu_a(k_i) - \hat \mu_b(k_i)$\;
    \If{$|\hat d_{a,b}(k_i)| > 2q_i(\delta)$}{
        $W_{a,b} \gets \mathbb I(\hat d_{a,b}(k_i) \ge 0)$, where $\mathbb I$ is the binary indicator function\;
        \Break \tcp*{Exits the loop}
    }
}

\Return $W_{a,b}$;
\end{algorithm}

\vspace{\floatsep}

\begin{algorithm}[H]
\caption{\textsc{SignCount-SH}}
\label{alg:signcount-sh}

\KwIn{Arms $[K]$, pull budget $B$, confidence $\delta$, noise-std deviation $\sigma$.}
\KwOut{Estimated best arm $\widehat i$}

$L \gets \lceil \log_2 K\rceil$; \quad $A_1\gets [K]$\;
Initialize pull counts $N_i\gets 0$,  for all $i\in[K]$\;

\For{$\ell=1,2,\ldots,L$}{
    $C_i^{\ell} \gets 0$ for all $i\in[K]$\;
    \If{$|A_\ell|=1$}{
        \Return the unique arm in $A_\ell$\;
    }

    $n_\ell\gets |A_\ell|$\;
    $q_\ell\gets \left\lfloor B/(L n_\ell)\right\rfloor$\;

    \For{$r=1,2,\ldots,q_\ell$}{
        \For{each arm $a\in A_\ell$}{
            Pull arm $a$ once and observe $Y_{a,N_a+1}$\;
            $N_a\gets N_a+1$\;
        }
    }

    $T_\ell \gets N_a$ for any $a\in A_\ell$\tcp*{all active arms have equal depth}

    \For{each arm pair $(a,b)\in A_\ell\times A_\ell$ with $a < b$}{
        $W_{a,b} \gets \text{Result of Algorithm \ref{alg:sign} run on data of arms $a$ and $b$; $Y_{\cdot,1},\ldots, Y_{\cdot, T_\ell}$}$\;
        $C_a^{\ell} \gets C_a^{\ell} + W_{a,b}; \quad C_b^{\ell} \gets C_b^{\ell} + (1-W_{a,b})$\;
        
    }

    Let $A_{\ell+1}$ be the $\lceil n_\ell/2\rceil$ arms in $A_\ell$
    with largest counts $C_{(\cdot)}^{(\ell)}$\;
}

\Return the unique arm in $A_{L+1}$\;

\end{algorithm}
\end{figure}

Consider  \texttt{Multi-Resolution-Duel} presented in Algorithm \ref{alg:sign}.
The simple observation that underpins our algorithm design is that best-arm identification
only requires recovering the \emph{ordering} of arms, rather than
accurately estimating their terminal rewards. At resolution $k_i$,
\texttt{Multi-Resolution-Duel} compares two arms using the empirical
averages of their most recent $k_i$ observations.  Increasing $k_i$
 reduces statistical noise, but it
also incorporates progressively older data. Such smoothing may substantially bias the
estimated magnitude of the target-time gap, yet still \emph{preserve its
sign}. This makes sign identification potentially a much easier
than terminal reward estimation, especially under non-stationarity.

Motivated by this observation, \texttt{Multi-Resolution-Duel} scans
dyadic resolutions from the most recent, least-smoothed estimate to
progressively more averaged estimates, and stops as soon as one scale
provides statistically reliable evidence for an ordering.  In
particular, Line~5 declares a sign only when
$|\widehat d_{a,b}(k_i)|>2q_i(\delta)$, where $q_i(\delta)$ quantifies
the uncertainty of the empirical gap at that resolution.  Thus the
algorithm uses additional averaging only when needed to overcome
noise, while conservatively avoiding the usage of data 
that are generated away from terminal time once
the sign is already clear. 
This design reflects a natural inductive bias that observations
closer to the target time are more informative about the terminal
best arm. 

However, it is possible that for strongly adversarial 
environments, the sign-resolution obtained via Line~6 can be wrong. We note that in such a situation, all 
the previous resolutions did not provide good statistical signal regarding the sign of the ordering between arms. 
So recovering the correct terminal sign is impossible without structural assumptions on the drift. This 
naturally imposes a constraint on the degree of non-stationarity of the environment where meaningful detection of sign is possible. 
The complexity measure presented 
in Definition \ref{def:complexity} will formalize the problem class where non-trivial 
simple regret guarantees can be made.

If no scale provides sufficient evidence (i.e, do not pass the condition in Line~5),
the comparison is left unresolved and assigned the neutral score
$1/2$.  All pairwise tests
reuse the same arm-level observations, so this comparison
structure does not incur a quadratic sampling cost.

The resulting pairwise signs are aggregated by
\texttt{SignCount-SH}.  This algorithm retains the stagewise halving
and equal per-epoch-budget allocation structure of classical Sequential
Halving~\citep{seqhalving2013}, but departs from it in how surviving
arms are ranked. Rather than ordering arms by empirical reward
estimates, it ranks them by accumulated pairwise sign evidence.  This
departure is precisely what allows the procedure to exploit temporal
scales that may be unsuitable for accurate reward estimation but are
still informative about the sign of terminal ordering. 

\subsection{Analysis of Simple Regret}
In this section, we analyse the simple regret (i.e, $\mu_{i^*}(1) - \mu_{\hat i}(1)$) of 
Algorithm~\ref{alg:signcount-sh} and provide nearly matching minimax lowerbounds.
Throughout the analysis, we will be referring to several quantities defined in Algorithms \ref{alg:sign} and \ref{alg:signcount-sh}. 
We start by  defining a natural population level quantity that will become a central object in our passage towards a complexity measure.

\begin{definition} \label{def:resolving-depth}
Let $s_{a,b} = \text{sign}(\mu_a(1) - \mu_b(1))$, which assumes the value $+1$ for 
positive arguments and $-1$ otherwise, and let $\bar d_{a,b}(k_j) = 1/k_j \sum_{t=1}^{k_j} (\mu_a(t) - \mu_b(t))$. Let 
$\Gamma_{a,b}(j) = s_{a,b} \bar d_{a,b}(k_j)$.
The quantity $\Gamma_{a,b}(j)$ captures how well the terminal ordering of arms $a$ and $b$ aligns with the smoothed history at a prefix length $k_j$. Define:
\begin{align}
\tau_{a,b}^{(\delta)} = \inf \left\{ k_j : \begin{aligned}
&\Gamma_{a,b}(i) > -q_i(\delta) \quad \forall i < j, \\
&\Gamma_{a,b}(j) > 3q_j(\delta)
\end{aligned} \right\}.
\end{align}

If no such scale exists, we take $\tau_{a,b}^{(\delta)} = \infty$. The quantity $\tau_{a,b}^{(\delta)}$ will be referred as the resolving depth for arm pair $(a,b)$ (at the confidence $\delta)$.
\end{definition}

We now explain the intuition behind $\tau_{a,b}^\delta$.
Consider the averaging estimator $\hat d_{a,b}(k_j)$ defined 
in Algorithm \ref{alg:sign}. At scale $j$, the noise level of this 
estimator is $\sigma/\sqrt{k_j}$. Hence variance of the estimator 
decays with scale $j$. However, larger smoothing at high scales can 
potentially disrupt the alignment of the mean difference with the terminal ordering. 
The quantity $\tau_{a,b}^{(\delta)}$ is the depth ($k_j$) corresponding to the first 
scale $j$, where there alignment signal is statistically significant so that the 
\texttt{Multi-Resolution-Duel} will trigger the correct sign by at-most the depth 
$k_j$. Further, at scales earlier than $j$, the alignment is not too weak so that 
\texttt{Multi-Resolution-Duel} will not produce a wrong sign output in case it is 
stopped earlier than depth $k_j$. Note that $\tau_{a,b}^{(\delta)}$ can be finite 
even when the alignment is oriented 
in the opposite direction for intermediate timestamps as long as a later timestamp 
recovers it correctly.

The following lemma makes these ideas precise.
\begin{restatable}{lemma}{lemcomp} \label{lem:comp}
Consider a time $t \ge \tau_{a,b}^{(\delta)}$ and any pair of arms $(a,b)$. With probability at-least $1-\delta$, \texttt{Multi-Resolution-Duel} (Algorithm \ref{alg:sign}) would output $W_{a,b} = s_{a,b}$.
\end{restatable}

Next, we define a ranking certificate.
For target accuracy $\epsilon$, define the $\epsilon$-good and $\epsilon$-bad arms as below.
\begin{align}
\mathcal{G}_\epsilon = \{a : \Delta_a \leq \epsilon\}, \quad M_\epsilon = |\mathcal{G}_\epsilon|, \quad \mathcal{B}_\epsilon = \{a : \Delta_a > \epsilon\}.
\end{align}

\begin{definition} \label{def:ranking-certificate}

Fix a good arm $g \in \mathcal{G}_\epsilon$ and a bad arm $a \in \mathcal{B}_\epsilon$, 
so that $\mu_g(1) > \mu_a(1)$. 
For a third arm $b$, define
\begin{align}
\chi_{g,a;b}^{(\delta)} = \begin{cases}
\tau_{g,b}^{(\delta)} & \text{if } \mu_b(1) \le \mu_a(1), \\
\tau_{b,a}^{(\delta)} & \text{if } \mu_b(1) \ge \mu_g(1), \\
\min\{\tau_{g,b}^{(\delta)}, \tau_{b,a}^{(\delta)}\} & \text{if } \mu_a(1) < \mu_b(1) < \mu_g(1).
\end{cases}
\end{align}
That is, $\chi_{g,a;b}^{(\delta)}$ is the smallest resolving depth among the 
comparisons $g > b$ and $b > a$ that are correct at the target time; 
since $\mu_g(1) > \mu_a(1)$, at least one of them always is.
Let $\rho_{g,a}^{(\delta)} = \max \left\{ \tau_{g,a}^{(\delta)}, \, \max_{b \neq g,a} \chi_{g,a;b}^{(\delta)} \right\}$.
\end{definition}
The interpretation is that by depth $ t \ge \rho_{g,a}^{(\delta)}$ we have enough statistical signal to conclude the following:
a) $g > a$ is certified by Algorithm \ref{alg:sign}; and b) for every third arm $b$, either $g > b$ is certified or $b > a$ is certified.
The condition (b) will be useful in proving the sign-count ordering $C_g^\ell > C_a^\ell$ for an adequately large epoch $\ell$ 
(see Lemma \ref{lem:rank}).
Next we turn the ranking certificate into a complexity measure for identifying best arm under non-stationarity.

\begin{definition} \label{def:complexity}
For a fixed good arm $g \in G_\epsilon$, sort the bad arms as:
\begin{align}
    \rho^{(\delta)}_{g,[1]} \ge \ldots \ge \rho^{(\delta)}_{g,[K - |G_\epsilon|]}.
\end{align}
Let $\theta$ denote the parameter that describes a bandit instance. Define the complexity measure
\begin{align}
    H_{\text{NS}}^{(\delta)}(\theta, \epsilon) = \min_{g \in \cG_\epsilon} \max_{1 \le m \le K - |G_\epsilon|} (|G_\epsilon| + m) \rho^{(\delta)}_{g,[m]}, \label{eq:ns}
\end{align}
and $H_{\text{NS}}^{(\delta)}(\theta, \epsilon)$ is taken to be zero if $|G_\epsilon| = K$.
\end{definition}

The quantity in Eq.\eqref{eq:ns}, is expressed in terms of an order statistic. While this form is intended to be a generalization to the well-established $H_2$ style complexity in stationary BAI, one can define an equivalent representation to gain some intuition. 
Let us first fix a depth $t$. We remind the reader that $t$ is the temporal distance 
from the target time $1$ in an arm's reward stream (see Fig.\ref{fig:setting}). Let $N_g^{(\delta)}(t) = |\{a \in B_\epsilon : \rho^{(\delta)}_{g,a} \ge t \}|$ be 
the number of bad arms  that requires atleast $t$ samples to correctly certify their sign-count ordering relative to $g$. 
These are the relevant 
hard contenders to arm $g$, from the bad arm set, at time $t$.

Ignoring ties for a moment, at $t = \rho^{(\delta)}_{g,[m]}$ there are exactly $m$ bad arms with resolution depth 
(to resolve means to correctly certify the sign-count ordering wrt $g$) at-least $t$. Further due to Lemma \ref{lem:rank}, the $m^{\text{th}}$ 
bad arm gets resolved at depth $t$.
Thus $N_g^{(\delta)}(t) = m$ when $t \in (\rho^{(\delta)}_{g,[m+1]}, \rho^{(\delta)}_{g,[m]}])$. 
Consequently, we have the equivalent representation
\begin{align}
     H_{\text{NS}}^{(\delta)}(\theta, \epsilon)
     &= \min_{g \in \cG_\epsilon} \max_{t \in \{\rho^{(\delta)}_{g,a} : a \in \cB_\epsilon\}} (|G_\epsilon| + N_g^{(\delta)}(t)) t
     = \min_{g \in \cG_\epsilon} \sup_{t \ge 0, N_g^{(\delta)}(t) \ge 1 } (|G_\epsilon| + N_g^{(\delta)}(t)) t.
\end{align}
The restriction $ N_g^{(\delta)}(t) \ge 1$ is there because beyond a depth with $N_g^{(\delta)}(t) = 0$, there are no bad arms to differentiate from $\epsilon$-good arms and the simple regret is guaranteed to be within $\epsilon$. We note that $N_g^{(\delta)}(t)$ is a non-increasing function of $t$. If $H_{\text{NS}}^{(\delta)}(\theta, \epsilon) \le C$, then one obtains the envelope $N_g^{(\delta)}(t) \le C/t - |G_\epsilon|$ for some anchor $g \in G_\epsilon$. Faster the decay of $N_g^{(\delta)}(t)$ is, faster the bad arms becomes resolvable against that good arm and hence leading to lower statistical difficulty for BAI.

We are now ready to upper bound the simple regret of Algorithm \ref{alg:signcount-sh} in terms of the quantity $H_{\text{NS}}^{(\delta)}$.

\begin{restatable}{theorem}{thmmain} \label{thm:main}
Suppose the budget $B \ge 4 \log_2 K \cdot H_{\text{NS}}^{(\delta)}(\theta, \epsilon)$. Then with probability at-least $1-\delta$, 
Algorithm \ref{alg:signcount-sh} terminates with an arm $\hat i$ that is $\epsilon$-optimal. 
i.e, $\Delta_{\hat i} = \mu_1(1) - \mu_{\hat i}(1) \le \epsilon$.
\end{restatable}
\begin{proof}[Proof sketch]
The proof tracks an $\epsilon$-good anchor arm $g^\star$ attaining the minimum in Eq.\eqref{eq:ns}.
We split the analysis into two cases: a) an early stage where epochs satisfy
$|A_\ell| > 2|\cG_\epsilon|$ and b) a complementary late stage. Consider an epoch $\ell$ 
in the early stage with $g^* \in A_\ell$. For the sake of 
contradiction assume that $g^* \notin A_{\ell+1}$. Then we argue that there 
are at-least $m$ bad arms that empirically outrank the arm $g^*$ in terms of their 
signcount scores for an $m$ that is sufficiently large. The large enough $m$ 
and the minimum budget constraint ensures that 
the magnitude of the quantity $\rho_{g^*, [m]}$ is at-most the depth $T_\ell$ defined 
in Algorithm \ref{alg:signcount-sh}. 
This implies that there can be at-most $m-1$ bad arms whose ordering can remain unresolved  
against the arm $g^*$ by the end of epoch $\ell$, and hence can outrank $g^*$ 
empirically with high probability. This yields a contradiction to the fact that 
there must be at-least $m$ bad arms that must outrank $g^*$ to eliminate it from $A_{\ell+1}$. 
This proves the survival of 
$g^*$ into the next epoch. Once the active set becomes small enough 
in the late stage, $T_\ell$ becomes large enough, which alongside the budget constraint 
ensures that either $g^\star$ survives or every surviving arm is
$\epsilon$-optimal. The full proof is given in the appendix.
\end{proof}

\paragraph{A natural class with finite $H_{\text{NS}}^{(\delta)}$.}
Since $\rho^{(\delta)}_{g,a}$ only involves pairs with unequal terminal means,
$H_{\text{NS}}^{(\delta)}$ is finite whenever $\tau^{(\delta)}_{a,b}<\infty$ for every
such pair. A simple sufficient condition can be obtained by controlling the bias of
the prefix averages $\bar d_{a,b}(k_j)$ (Definition~\ref{def:resolving-depth}).
Let
\begin{align}
    b_{a,b}(k) = \max_{1\le m\le k}\frac{1}{m}\sum_{t=1}^{m}
    \left|\Delta_{a,b}(t)-\Delta_{a,b}(1)\right|,
\end{align}
which is non-decreasing in $k$ and satisfies
$|\bar d_{a,b}(k_j)-\Delta_{a,b}(1)|\le b_{a,b}(k_j)$, so that
$\Gamma_{a,b}(j)\ge|\Delta_{a,b}(1)|-b_{a,b}(k_j)$. As
$q_j(\delta)=\widetilde O(\sigma k_j^{-1/2})$, it follows that
$\tau^{(\delta)}_{a,b}<\infty$ whenever
\begin{align}
    |\Delta_{a,b}(1)| > \min_{j}\left\{b_{a,b}(k_j)+3q_j(\delta)\right\},
    \label{eq:finite-complexity-condition}
\end{align}
where the monotonicity of $b_{a,b}$ also guarantees
$\Gamma_{a,b}(i)>-q_i(\delta)$ at all earlier scales $i$. Intuitively, every
pair must admit some temporal window in which the terminal gap dominates the
best attainable bias-variance tradeoff. This can be satisfied in gap trajectories that 
satisfy some mild regularity conditions. 
For example, if the gap is locally
Lipschitz up to a pair-dependent changepoint $k_0$, i.e.,
$|\Delta_{a,b}(t)-\Delta_{a,b}(1)|\le L_{a,b}(t-1)$ for $t\le k_0$, then
$b_{a,b}(k)\le L_{a,b}(k-1)/2$ for $k\le k_0$, and it suffices that
$|\Delta_{a,b}(1)|>L_{a,b}(k_j-1)/2+3q_j(\delta)$ for some $k_j\le k_0$.
Gaps that switch value finitely many times are the special case
$L_{a,b}=0$, with $k_0$ the length of the final segment (the one containing
the target time); the condition then reduces to
$|\Delta_{a,b}(1)|>3q_j(\delta)$ for some $k_j\le k_0$, i.e., the final
segment must be sufficiently long. Algorithm~\ref{alg:signcount-sh} needs to
know neither $L_{a,b}$, $k_0$ (which may differ across pairs), nor the
switching points. We emphasize that Condition~\eqref{eq:finite-complexity-condition}
is sufficient but not necessary.

\begin{remark}
It should be noted that $\epsilon$ in the theorem is merely an analysis parameter and the algorithm do not use it as a hyperparamater.
Setting $ \epsilon < \Delta_2$ provides guarantee for the probability of identifying the best arm.
\end{remark}

We recover the familiar $H_2$ type guarantee for BAI in stationary case upto logarithmic terms as an immediate corollary.

\begin{corollary}[Recovery of stationary guarantee]
\label{cor:stationary-fixed-confidence}
Let $H_2(\theta) = \max_{2\le i\le K}\frac{i}{\Delta_i^2}$. It can be shown that
\begin{align}
H_{\text{NS}}^{(\delta)}(\theta, 0)
&\lesssim
    K
    +
    \sigma^2 H_2(\theta)
    \left[
        \log\!\left(\frac{eK}{\delta}\right)
        +
        \log\log\!\left(
            e^e+\frac{\sigma^2}{\Delta_2^2}
        \right)
    \right].
\end{align}
Thus due to Theorem \ref{thm:main},
$B \gtrsim \log K
\left(
K + \sigma^2 H_2(\theta)\,\operatorname{polylog}(K, 1/\delta)
\right)$
implies $\Pr_\theta(\widehat a\neq1) \le \delta$.
\end{corollary}
The additive $K$ is present even in the noiseless
limit $\sigma\to0$ as every arm must be observed at least once. 
Classical fixed-budget Sequential Halving guarantees are often
presented as exponential error bounds of the form
$\Pr(\widehat a\neq1) \le \exp\!\left(-c\frac{B}{H_2(\theta)\,\operatorname{polylog}(K)}\right)$.
This can be inverted to provide the stationary guarantee similar to Corollary
\ref{cor:stationary-fixed-confidence} for any $\delta$. However, we remark that 
Corollary \ref{cor:stationary-fixed-confidence} is applicable for only one prespecified 
value of $\delta$ since it is an input parameter to Algorithm \ref{alg:signcount-sh}. Thus 
the classical exponential tail bound from \citet{seqhalving2013} is stronger. It remains 
as an open question if such uniform tail bounds are possible in the non-stationary setting. 
We provide an instructive example in Appendix \ref{app:hns-magnitude} 
comparing the magnitude of $H_{\text{NS}}^{(\delta)}(\theta, 0)$ with $H_2(\theta)$ in 
distinct non-stationary environments.
Next, we proceed to construct a lowerbound showing that the
budget condition in Theorem \ref{thm:main} is
near minimax optimal.

\begin{restatable}{theorem}{thmlb}[Finite-confidence minimax lower bound]
\label{thm:delta-minimax-lower-bound}
Assume Gaussian noise with variance $\sigma^2$, $K\ge8$,
$\delta\in(0,1/4]$, and $0<\epsilon\le\sigma/8$. For $h>0$, define 
$\Theta_h^{(\delta,\epsilon)} := \left\{\theta:H_{\mathrm{NS}}^{(\delta)}(\theta,\epsilon)\le h\right\}$, 
and let $\Pi_B$ denote the class of adaptive fixed-budget policies
using at most $B$ pulls. 
For $\pi\in\Pi_B$, let $\widehat i$ denote its recommended arm. 
Define the simple regret as
$r_B:=\mu_1(1)-\mu_{\widehat i}(1)$.
There exist universal constants $c,C>0$
such that for every
\begin{align}
   h &\ge C \frac{K\sigma^2}{4\epsilon^2}
   \left[
   \log(eK/\delta)
   +\log\log(e^e+\sigma^2/4\epsilon^2)
   \right],
   \label{eq:delta-lb-h-range}\\
   \text{if } B &\le c\,h
   \frac{\log(1/\delta)}
   {\log(eK/\delta)+\log\log(e^e+h/K)},
   \label{eq:delta-lb-main-budget}
\end{align}
then, for every $\pi\in\Pi_B$, 
$\sup_{\theta\in\Theta_h^{(\delta,\epsilon)}} \mathbb P_\theta^\pi(r_B>\epsilon) >\delta$.
Moreover, the hard instance can be chosen to satisfy
$H_{\mathrm{NS}}^{(\delta)}(\theta,\epsilon)\ge c\,h$.
\end{restatable}

\begin{remark}[Finite-confidence near-minimaxity]
\label{cor:delta-near-minimax}
Fix $\epsilon,\delta$ and an admissible $h$ as in
Theorem~\ref{thm:delta-minimax-lower-bound}. Over
$\Theta_h^{(\delta,\epsilon)}$, no policy can guarantee
$\sup_{\theta\in\Theta_h^{(\delta,\epsilon)}}
\mathbb P_\theta^\pi(r_B>\epsilon)\le\delta$ when
$B\lesssim h\log(1/\delta)/
[\log(eK/\delta)+\log\log(e^e+h/K)]$, whereas
Theorem~\ref{thm:main} shows that \texttt{SignCount-SH} provides
this guarantee when $B\gtrsim h\log K$. Thus,
\texttt{SignCount-SH} is finite-confidence near-minimax over
$\Theta_h^{(\delta,\epsilon)}$, up to poly-logarithmic factors in $K$
and $1/\delta$ and a mild doubly logarithmic factor in $h$.
\end{remark}

\section{Experimental Results}
\label{sec:experiments}

We compare against three fixed-budget BAI baselines and one ablation of our
method. \emph{Vanilla-SH} is the original Sequential Halving algorithm of
\citet{seqhalving2013}. \emph{Successive Rejects} follows
\citet{audibert2010best}. We also evaluate \emph{P1-RAGE} and 
\emph{Adjacent-BAI}, obtained by specializing the non-stationary linear
bandit method of \citet{xiong2024robustness} and \citet{maynardzhang2026complexity} 
respectively to the standard-basis arm
set. Finally,
\emph{Full-prefix SH} is an ablation: it uses exactly the same
Sequential Halving allocation and cumulative observations as
\texttt{SignCount-SH}, but replaces multiresolution sign based duel with 
full-prefix empirical mean based duel. It therefore isolates the effect of 
Algorithm \ref{alg:sign}. 

\begin{wrapfigure}{r}{0.52\textwidth}
    \centering
    \vspace{-0.5\baselineskip}
    \includegraphics[
        width=0.50\textwidth
    ]{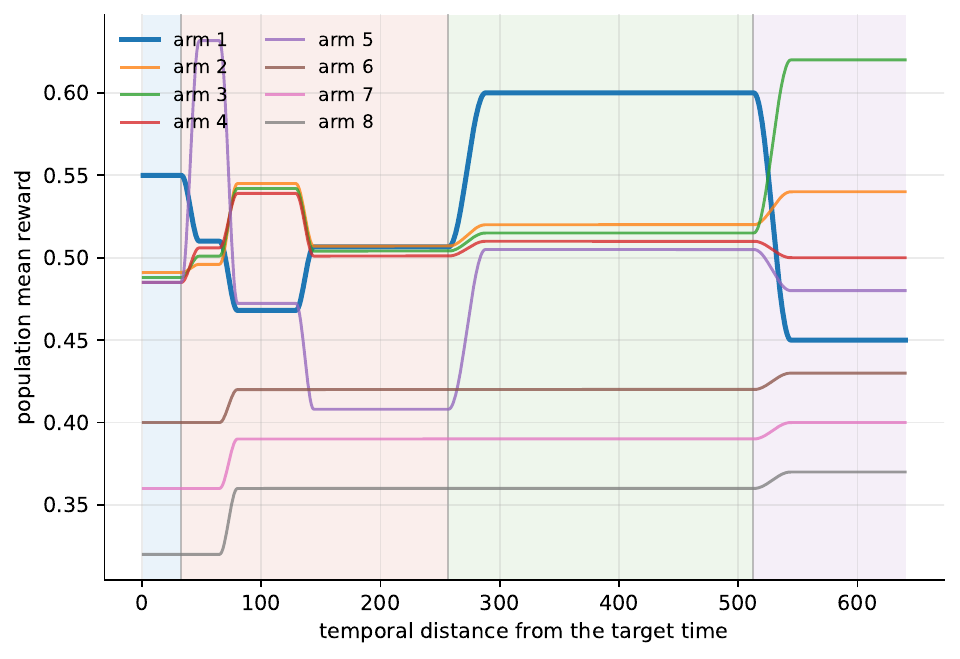}
    \caption{\emph{Reward trajectories for instance used in simulation.}}
    \label{fig:simulation-instances}
    \vspace{-0.5\baselineskip}
\end{wrapfigure}

In the implementation of our method, we remark that at 
Line~17 of Algorithm \ref{alg:signcount-sh}, there may be 
multiple arms with same sign-count scores $C_{a}^\ell$. To break ties
we adopt a simple optimism in the face of uncertainity principle: we optimistically 
treat the reward process of such tied arms as stationary and use the rule 
of the stationary
baseline Vanilla-SH to estimate their rewards. 
This entails using only the observations accumulated in the current epoch
to compute empirical means. Ties are then broken with priority 
induced by those empirical means.

\begin{figure}[b]
    \centering
    \includegraphics[width=0.90\linewidth]{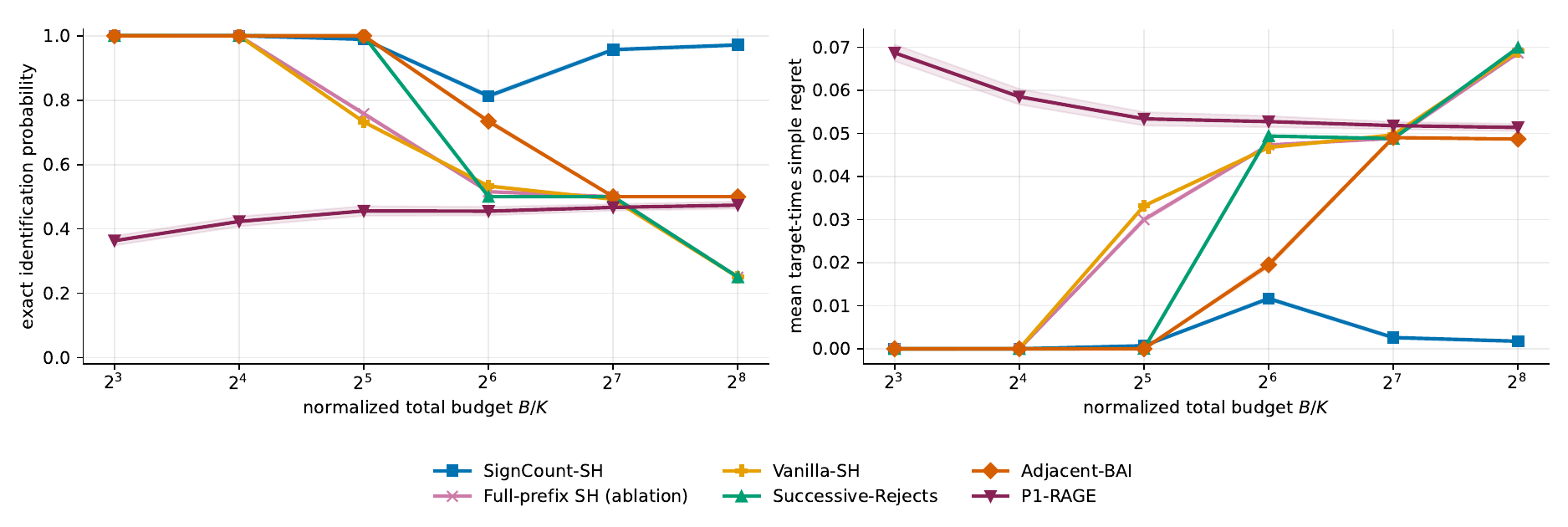}
    \caption{\emph{Average target-time best-arm identification probability (left) and mean
    target-time simple regret (right) against normalized budget at
    $\sigma=0.02, \: \delta=0.05$. Shaded bands are 95\% confidence intervals over $1{,}000$
    runs and $4$ target times. Numerical values of the
    metrics are shown in Tables \ref{tab:simulation-identification-budget} and \ref{tab:simulation-regret-budget}.} }
    \label{fig:simulation-budget}
\end{figure}

\subsection{Simulation Experiments}
\label{sec:simulation-results}

\paragraph{Setup and Metrics.}
We consider the reward trajectory shown in Fig.\ref{fig:simulation-instances}, which
comprises of four distinct regimes, shaded in different colors (see Appendix
\ref{app:sim} for the exact equations).
Observations are obtained by adding independent Gaussian noise to the reward 
trajectory. Unless otherwise stated, we use $\sigma=0.02$ and the confidence parameter 
$\delta=0.05$ throughout. We consider 4 target times, $\{1, 49, 289, 545 \}$,
 planted near the 
start of each regime. For a BAI run for the target time $t_0$, observations from times 
$t \ge t_0$ are supplied to the algorithms.
We 
report the mean target-time best arm identification probability 
as well as the mean simple regret in Fig.\ref{fig:simulation-budget} 
averaged across the target times and 1000 independent runs as a 
function of normalized budget $B/K$.

We can see from Fig.\ref{fig:simulation-budget} that at smaller values of budget 
where most of the data is from distribution similar to that at target-time, 
all methods perform favorably owing to the stationarity of the data distribution. 
As budget increases, more biased data enters the algorithms causing the performance 
of stationary baselines to fall. On the other hand, 
\texttt{SignCount-SH} is relatively more robust towards this bias as it maintains 
better performance even at large budgets while also having competitive performance at small budgets. 
This is made possible thanks to the adaptive selection of data by 
Algorithm \ref{alg:sign} 
which resolves pairwise duels at the dyadic depth that is closest to the target time 
where a statistically relevant sign certificate is obtainable. 
We provide evidence for this phenomenon of adaptive data selection 
in Appendix \ref{app:final-pair-history}. We refer the reader to 
Appendix \ref{app:sim} for ablations wrt the noise level and other numerical 
results.

\subsection{Real Data Experiments: NYC Yellow-Taxi Pickup Zone Recommendation}
\label{sec:nyc-taxi-results}

\begin{wrapfigure}{r}{0.52\textwidth}
    \centering
    \vspace{-0.8\baselineskip}
    \includegraphics[width=\linewidth]{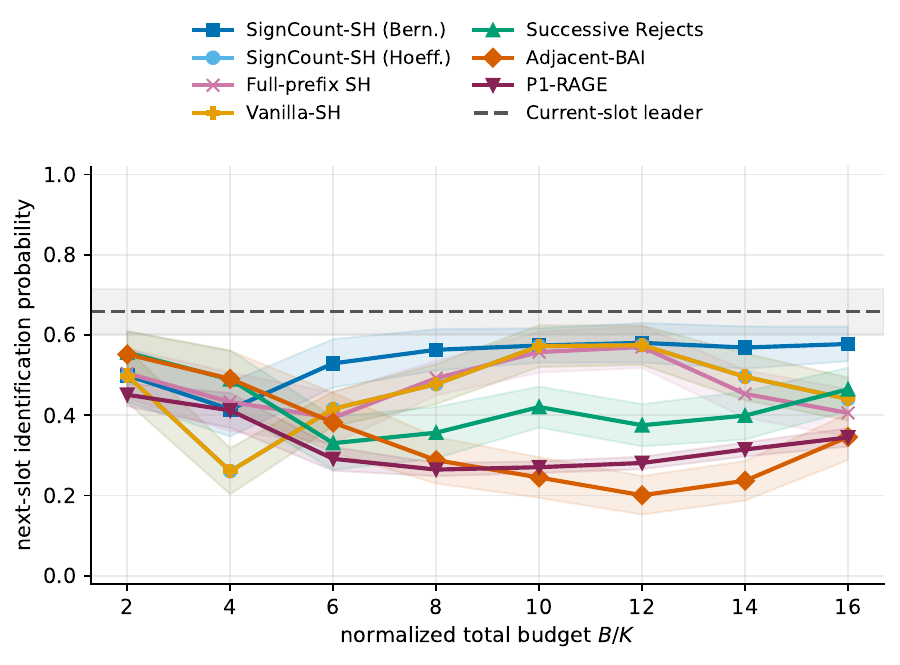}
    \caption{\emph{Mean probability of recommending best arm for the next time slot.
    Bands are pointwise 95\% 
    confidence intervals over 17 weekly averages, 
    and 50 random trip-subsampling runs.
     The dashed ``Current-slot leader'' is an
    oracle follow-the-leader strategy that recommends the
    population maximizer of reward at $t$ for $t+1$.
    Numerical values are reported in Table \ref{tab:nyc-taxi-identification}.}}
    \label{fig:nyc-taxi-k4-test}
    \vspace{-0.5\baselineskip}
\end{wrapfigure}

\paragraph{Dataset and Setup.}
For experiments on a real dataset, we consider the public 2024 New York City
TLC yellow-taxi data, which consists of 12 monthly trip files containing pickup
timestamps and taxi-zone identifiers \citep{nyctlc2024}. Pickup zones are arms,
and we divide time into non-overlapping 90-minute slots. The population-level
reward of an arm in a slot is the fraction of all trips in that slot whose
pickup occurred in the corresponding zone. An observation of an arm is
generated by drawing a uniform random subsample of trips from the relevant slot
and returning the fraction whose pickup occurred in that arm's zone. This is an
unbiased noisy estimate of the arm's population-level reward. Each such batch
estimate counts as one observation toward the budget, irrespective of the
number of trips in the subsample. Due to the non-stationary nature of taxi demand, the (population-level) reward of each
arm changes throughout the day (see
Fig.~\ref{fig:nyc-taxi-k4-instance}).

Suppose we are at the end of a 90-minute slot $t$. Once observations through
slot $t$ are available, that slot has already ended, so identifying its best arm
is retrospective and cannot guide an action within the same slot. The earliest
actionable decision is therefore a recommendation for slot $t+1$. Accordingly,
we place every BAI method in the same follow-the-leader (FTL) wrapper: it
identifies the best pickup zone at $t$ from the noisy observations defined above
and recommends that zone for $t+1$. For each target slot, a method may request
at most $B$ observations in total.

The best zone at $t+1$ may differ from the current best zone in highly
non-stationary environments. If such switches occur frequently, no algorithm
can reliably predict the next best zone in a minimax sense
\citep{besbes2015non}. Indeed, in the NYC trip data, the current best zone
persists to the next slot approximately $65\%$ of the time. We emphasize that
the purpose of this experiment is not to construct the optimal next-slot
forecaster, but to compare the downstream performance of different BAI methods
under the same actionable wrapper on a real-world dataset. Since the resulting
performance metrics combine identification error at $t$ with changes in the arm
ordering between $t$ and $t+1$, we separately report a leakage-safe,
current-slot BAI evaluation in Appendix~\ref{app:current}.

Our setting differs from the usual forecasting setting in two respects:
(a) each target-slot decision is subject to a fixed observation budget, and
(b) we seek to control the pointwise misidentification probability and
pointwise simple regret, rather than cumulative forecasting regret.

We fix four pickup zones---Midtown Center, Upper East Side North,
Upper East Side South, and Midtown East---as arms. The morning 90-minute slots
starting at 09:00, 10:30, and 12:00 are used as target slots for which we seek
to recommend the best pickup zone. We consider weekdays from September through
December 2024, leading to a total of 255 target slots. The fixed pickup zones
and time slots are decided via a chronological design-validation split as follows. 
January--April data are used to select the four zones with the largest mean
pickup shares. May--August data are used to select the slot duration such that 
sufficiently many trips are available for stable reward estimates 
while retaining meaningful temporal variation. 
Thus, neither choice uses outcomes from the temporally subsequent
September--December test period where the results are reported.

\paragraph{Variants of Algorithm \ref{alg:signcount-sh}} In the real-world data,
we find that the 
threshold $q_i(\delta)$ used in Line~3 of Algorithm \ref{alg:sign} is often too conservative 
leading to unresolved duel outcomes (ie $W=1/2$). 
To mitigate this issue, we design a Bernstein based 
threshold that takes into account the empirical variance of the observed rewards 
(see Appendix \ref{app:sign-bernstein}).
Variant of Algorithm \ref{alg:signcount-sh} that uses this threshold in the sub-routine 
\texttt{Multi-Resolution-Duel} is 
labeled as \texttt{SignCount-SH (Bernstein)}, while the original unmodified algorithm 
is termed as \texttt{SignCount-SH (Hoeffding)}. We remark that establishing the near-minimax optimality of
\texttt{SignCount-SH (Hoeffding)} is the main scope of this paper. Analogous
simple-regret guarantees for \texttt{SignCount-SH (Bernstein)} can be obtained
by adapting our analysis using Bernstein concentration.

\begin{table}[H]
\caption{\emph{Mean probability of recommending best arm at next timeslot with 95\% 
confidence intervals.}}
\label{tab:nyc-taxi-identification}
\centering
\resizebox{\linewidth}{!}{%
\begin{tabular}{lccccc}
\toprule
Method & $B/K=2$ & $B/K=4$ & $B/K=6$ & $B/K=8$ & $B/K=16$ \\
\midrule
SignCount-SH (Bernstein)
& $0.500\,[0.434,0.566]$ & $0.399\,[0.333,0.466]$
& $\mathbf{0.522\,[0.461,0.582]}$ & $\mathbf{0.558\,[0.508,0.608]}$
& $\mathbf{0.573\,[0.532,0.615]}$ \\
SignCount-SH (Hoeffding)
& $0.499\,[0.433,0.565]$ & $0.261\,[0.203,0.318]$
& $0.416\,[0.373,0.460]$ & $0.478\,[0.428,0.528]$
& $0.441\,[0.387,0.494]$ \\
Full-prefix SH
& $0.504\,[0.442,0.567]$ & $0.433\,[0.360,0.506]$
& $0.393\,[0.330,0.457]$ & $0.493\,[0.449,0.536]$
& $0.406\,[0.347,0.465]$ \\
Vanilla-SH
& $0.499\,[0.433,0.565]$ & $0.261\,[0.203,0.318]$
& $0.416\,[0.373,0.460]$ & $0.478\,[0.428,0.528]$
& $0.441\,[0.387,0.494]$ \\
Successive Rejects
& $\mathbf{0.556\,[0.502,0.610]}$ & $0.489\,[0.417,0.562]$
& $0.331\,[0.264,0.397]$ & $0.357\,[0.292,0.421]$
& $0.465\,[0.411,0.519]$ \\
Adjacent-BAI
& $0.552\,[0.495,0.609]$ & $\mathbf{0.491\,[0.421,0.561]}$
& $0.382\,[0.307,0.456]$ & $0.288\,[0.230,0.346]$
& $0.346\,[0.288,0.404]$ \\
P1-RAGE
& $0.451\,[0.423,0.480]$ & $0.412\,[0.369,0.456]$
& $0.292\,[0.262,0.321]$ & $0.265\,[0.248,0.281]$
& $0.345\,[0.322,0.368]$ \\
\bottomrule
\end{tabular}}
\end{table}

\paragraph{Results and Interpretation.} We plot the mean identification probability
in Fig.\ref{fig:nyc-taxi-k4-test}
(results on regret is deferred to Appendix \ref{app:add} due to space constraints),
averaged over the target slots described above.
The dashed line in Fig.\ref{fig:nyc-taxi-k4-test} denotes the
average performance of an oracle-FTL that recommends the current slot's population-level 
best arm (approximated by using all the trip data available at the slot) 
to the next slot. We see that 
\texttt{SignCount-SH (Bernstein)} attains superior performance especially 
with larger budgets where more data can be misleading due to drift. 
Further its performance is comparable to the oracle-FTL baseline. 
In contrast, \texttt{SignCount-SH (Hoeffding)}
didn't resolve any signtests in the multi-resolution duel due to its conservative
threshold, falling back to the
performance of the vanilla-SH baseline via the tie breaking rule. We see that 
stationary baselines attain
suboptimal performance especially under larger budgets, due to the bias caused 
by data from older history. We also report the mean fraction of history 
used by Algorithm \ref{alg:sign} in Appendix \ref{app:final-pair-history}, 
demonstrating its 
adaptive usage of historical data when resolving the signs. 
We use a subsample size of $\min\{4000, N_s/2\}$ trips, 
where $N_s$ is the total number of trips available at a timeslot $s$, to compute the 
observed reward at that slot for a specific arm. Reducing the 
sample size can increase the noise in the observed rewards making the identification 
task more challenging. Ablations on the sample-size are reported 
in Appendix \ref{app:sample-size}. We see that the performance of all 
algorithms deteriorates with 
reduced sample size while \texttt{SignCount-SH (Bernstein)} exhibits a more graceful 
deterioration. 

We note that 
performance of any algorithm is strongly 
dependent on how challenging 
the underlying non-stationarity of rewards and their mutual 
gaps are. To test this, we report ablations 
on an evening timespan in Appendix \ref{app:ns-ablation} where the persistence of
best arm across time slots is weaker and the average gap 
between arms are smaller in comparison to the morning timespan. The relative gains 
of the proposed methods over the stationary baselines are diminished in this 
more challenging environment.

\section{Conclusion}\label{sec:conclusion}
We presented a novel framework for fixed-budget best-arm identification in
non-stationary environments, where the objective is to identify the best arm
at a prescribed target time. We proposed \texttt{SignCount-SH}, which requires
no apriori knowledge of the drift, and established a confidence-dependent
simple-regret guarantee. We also proved that, over instances with confidence-dependent complexity at
most $h$, any algorithm returns an $\epsilon$-optimal arm with
probability at least $1-\delta$ requires a budget scaling linearly with $h$ up
to logarithmic factors, matching the sufficient budget scaling of
\texttt{SignCount-SH}. Synthetic and real-data experiments
demonstrate both the benefits of adapting the amount of historical data used
and the regimes in which the target-time ordering cannot be reliably resolved.

Developing sharper adaptive instance-dependent algorithms, proving guarantees that hold
simultaneously for all confidence levels without fixing $\delta$ in advance,
and extensions to structured arms and broader real-world settings are
promising directions for future work.

\subsection*{AI use statement}

In this work, we used generative AI tools for polishing some parts of the writing, 
assisting with the lower bound proof, developing the code 
for experiments and finding related work. 
LLM-generated materials were verified and tested for correctness. 
We take responsibility for the final content of this work,
including text, claims or artifacts produced with the aid of generative AI.

\bibliography{tf,yx}
\bibliographystyle{iclr2027_conference}

\newpage
\appendix

\section{Further motivating examples} \label{app:practical-motivation}
In addition to the example of biomedical study mentioned in the introduction, we
highlight few more scenarios where our proposed setting is meaningful.
Our framework arises when the expected performance of an arm changes
over time, but the scientific or operational objective concerns its performance
at a particular decision time. The framework admits two complementary
interpretations. In a retrospective setting, the candidate arms have already
generated historical artifacts, such as biological samples or manufactured
units, but their rewards remain unknown until a costly measurement is performed.
The learner begins with observations closest to the decision time and moves
backward into history only when additional information is needed. In a
prospective setting, the target is performance at a fixed initial time and the
budget is instead consumed by deploying candidate arms. Clearly inferior arms
can then be discontinued, while only promising arms continue to receive
resources. In either interpretation, observations farther from the target time
may reduce statistical uncertainty but can introduce bias because they are
generated under different conditions. The learner must therefore balance
temporal relevance against variance reduction while allocating a fixed budget
adaptively.

\paragraph{Prospective selection of a treatment protocol for a recurring
seasonal contamination event.}
Consider a reservoir that experiences a similar contamination pulse near the
start of each spring runoff season. During winter, animal waste, decaying
organic matter, and other contaminants accumulate in the surrounding watershed.
The first sustained snowmelt or heavy spring rainfall then washes a mixture of microorganisms, suspended sediment, and organic matter into the
reservoir. Because the watershed, land use, and seasonal trigger are broadly
similar from year to year, the initial contamination state is approximately
recurrent, although not identical. The facility uses the current year's event
to identify which of \(K\) fixed-duration treatment protocols should be deployed
rapidly when a comparable event begins the following year.

The facility cannot test all protocols with arbitrarily many simultaneous
replications. Each experiment consumes contaminated water, treatment chemicals,
reactor capacity, technician time, and measurement resources. It therefore
evaluates all protocols in an initial batch, eliminates clearly inferior ones,
and uses the remaining budget to test only the surviving protocols in later
batches.

The setting is non-stationary because the untreated water collected this year evolves while the
batches are conducted. Microbial concentrations and species proportions may
change, cells may enter different physiological states, suspended particles may
settle, and nutrients or dissolved oxygen may be depleted. Later tests are
therefore not exact replications of tests started at the beginning of the
seasonal event. They are still useful when this drift is gradual, but they
provide increasingly biased information about initial-time effectiveness.
Observed outcomes are also noisy because water portions are not perfectly
homogeneous and because treatment response, finite-volume sampling, detection
limits, and laboratory measurements all introduce variability.

A stationary best-arm identification method would treat all observations as
samples from a fixed reward distribution. With equal sampling across times, it
would estimate each protocol's average effectiveness over the sampled portion
of the evolving event, rather than its effectiveness at the initial state.
Moreover, because successive elimination algorithms for BAI allocates many of the remaining tests
to surviving protocols in later batches, their estimates may be weighted even
more heavily toward later conditions. The resulting ranking can therefore
differ from the ranking at event onset. The non-stationary BAI formulation instead
uses later tests to reduce variance while controlling for the bias caused by
temporal drift.

\paragraph{Automated trading-policy selection.}
Another retrospective application arises in automated trading. Consider a
system with \(K\) approved short-horizon policies, each specifying a different
rule for when and how aggressively to trade. Their relative performance may
change as the level of market activity and the difficulty of completing trades
evolve. At a recalibration time, the system must select one policy for the next
short operating period. Recent historical intervals---short segments of
recorded prices and completed trades---are available, but evaluating
a candidate policy on one such interval may require a detailed simulation of
the actions it would have taken and the resulting profit or loss. This is fundamentally
an off-policy evaluation problem as the interaction of a policy with the market
environment can change some states of the market while the logged data in the
interval is produced by some roll-in policy. Since these
evaluations can be computationally expensive, only a limited number can be
performed.

The system may therefore evaluate all policies on the most recent intervals,
eliminate clearly inferior candidates, and use progressively older intervals
to refine the estimates of the surviving policies. The selected policy is
deployed for a short period during which the current trading conditions are
expected to remain sufficiently similar, after which the procedure is repeated.
Prior work has shown that adapting automated trading strategies under changing
market conditions can be formulated as a non-stationary bandit problem and has
proposed evaluating alternative strategy parameters in a simulator driven by
recent market data \citep{liu2023nonstationary}. Our formulation differs by
considering a finite candidate set, a fixed evaluation budget,
temporally ordered historical observations, and a terminal best-policy
identification objective.

\section{Related Work}
\label{app:related}

The distinction between our setting and prior work is easiest to state along
three axes: the quantity to be identified, the way observations are revealed,
and the assumed temporal structure. We seek the arm with the largest mean at a
fixed target time. Pulling an arm reveals its next target-indexed observation,
and all arms compete for one fixed pull budget. The mean trajectories away from
the target may be non-monotone and may reverse their relative ordering. These
features separate our problem from several closely related literatures.

\paragraph{Stationary best-arm identification.}
Classical stochastic BAI assumes that every pull of arm $a$ is an independent
sample from one fixed distribution with mean $\mu_a$. Early work established
fixed-confidence procedures and sample-complexity lower bounds
\citep{evendar2002pac,mannor2004sample}. The complementary fixed-budget
formulation, initiated by \citet{bubeck2009pure}, allocates a prescribed number
of pulls and minimizes the probability of recommending a suboptimal arm.
Successive Rejects
\citep{audibert2010best} and Sequential Halving
\citep{seqhalving2013,zhao23sg} are canonical elimination procedures for this problem;
instance-dependent lower bounds and complexity characterizations are developed,
for example, by \citet{kaufmann2016complexity}. Our allocation rule inherits
the halving structure of Sequential Halving, but the statistical comparison is
different. Averaging all observations of an arm is valid in the stationary
model because every observation has the same mean. Here observations farther
from the target can carry a different, or even opposite, pairwise ordering.
Consequently, classical inverse-gap complexities are replaced by resolving and
ranking depths that depend on the complete history of pairwise mean gaps.

\paragraph{Stationary linear and structured BAI.}
When arms share a known feature representation, linear BAI can exploit that
geometry through optimal experimental design. The fixed-confidence literature
develops static and adaptive allocations, transductive designs, and
instance-optimal procedures
\citep{soare2014linear,tao2018linear,xu2018adaptive,fiez2019sequential,
degenne2020gamification,jedra2020optimal}. Closely related work studies Gaussian
width, high-dimensional, and kernel-aware design criteria
\citep{katzsamuels2020empirical,camilleri2021highdim,allenzhu2017design}.
Fixed-budget variants and related correlated-arm selection methods use, among
other tools, Bayesian models, $XY$-designs, and $G$-optimal allocations
\citep{hoffman2014correlation,alieva2021robust,azizi2022structured,
yangtan2022minimax}. These works are relevant to how a sampling budget should be
distributed across statistically coupled arms. They nevertheless assume that
one stationary parameter determines all sampled rewards. Our difficulty is
orthogonal: even in the unstructured multi-armed specialization, successive
pulls of an arm come from different positions in a prespecified temporal stream,
and the desired arm is defined by its mean at the target position rather than by
a stationary parameter.

\paragraph{Non-stationary linear BAI with a horizon-average target.}
Robust BAI with arbitrary, potentially adversarial reward sequences was studied
for multi-armed bandits by \citet{abbasiyadkori2018both}. The closest
fixed-budget non-stationary linear BAI formulations are those of
\citet{xiong2024robustness} and \citet{maynardzhang2026complexity}. These methods
allow an unpredictable sequence of parameters $\theta_1,\ldots,\theta_B$.
Let $\mathcal X\subset\mathbb R^d$ denote the arm set, where
$x\in\mathcal X$ is an arm's feature vector. At round $t$, arm $x$ yields
$Y_t(x)=x^\top\theta_t+\eta_t$, where
$\mathbb E[\eta_t\mid\theta_{1:B}]=0$. Consequently, these methods seek
\begin{align*}
 x^{\mathrm{avg}}
 &\in \argmax_{x\in\mathcal X}
 \frac{1}{B}\sum_{t=1}^B
 \mathbb E\!\left[Y_t(x)\mid\theta_{1:B}\right] \\
 &= \argmax_{x\in\mathcal X}
 x^\top\left(\frac{1}{B}\sum_{t=1}^B\theta_t\right),
\end{align*}
the arm with the largest expected reward averaged over the interaction horizon. 
P1-RAGE \citep{xiong2024robustness} combines robust
exploration with adaptive linear designs, while Adjacent-BAI
\citep{maynardzhang2026complexity} characterizes how the geometry of a linear arm
set can improve the error exponent. Our objective is different: the desired arm
maximizes $\mu_a(1)$ at one prespecified target time, not its mean over the
interaction horizon. Moreover, our temporal index is arm-specific and ordered
by distance from the target: allocating another pull to arm $a$ reveals the next
observation in that arm's stream. Thus an allocation changes how far into each
arm's history the learner looks. A method that consistently estimates a
horizon-average reward can therefore be inconsistent for the target-time
ordering. We include both methods as experimental baselines precisely because
they are robust non-stationary BAI procedures with a different estimand.

\paragraph{Target-time selection under temporal distribution shift.}
Related statistical-learning work adapts how much recent history is used to
estimate the current distribution's mean when the drift magnitude is unknown
\citep{mazzetto2023}, while \citet{baby2025adaptive} obtain pointwise
final-time estimation guarantees using a wavelet denoising estimator.
\citet{han2024} study model assessment and selection for the current data
distribution using samples from the current and historical epochs. Together,
these methods address the same fundamental bias--variance tension: incorporating
more history reduces sampling noise but can increase temporal mismatch. Their
feedback models, however, differ from ours. The estimation works observe one
temporal data stream, and in model selection the loss of every fixed candidate
can be evaluated on a labeled example. Thus historical data provide
full-information estimates or comparisons, with no shared bandit budget to
allocate among candidates. In our problem, an arm's reward is revealed only
when that arm is pulled. The learner must therefore solve both an exploration
problem---which arms should receive the remaining pulls---and an estimation
problem---which temporal resolution should be used to compare the surviving
arms. Our sign-count construction addresses these two decisions jointly and
its complexity accounts for arm elimination as well as temporal resolution.

\paragraph{Resource-dependent and rested-arm identification.}
Non-stochastic BAI for hyperparameter optimization also exposes an ordered
sequence of losses as additional resources are assigned to a candidate
\citep{jamieson2016nonstochastic}; Hyperband combines this idea with successive
halving across resource levels \citep{li2018hyperband}. Related stochastic
rested-bandit models treat arms as learning processes whose expected performance
changes with their own number of pulls \citep{cella2021best,mussi2024rising}.
These formulations are
similar in that observations from one arm need not be identically distributed
and elimination can save resources. Their targets and structural assumptions
are nevertheless different. They typically identify the best limiting model
or the best arm after training, and exploit deterministic convergence envelopes
or monotone, concave improvement with pull count. In our setting the target
mean $\mu_a(1)$ is fixed before sampling, a pull only reveals another
pre-existing target-indexed observation, and the trajectory away from the
target need not be monotone. In particular, multiple historical ranking
reversals are allowed as long as a suitable target-aligned resolving scale
exists.

\paragraph{Online non-stationary bandits.}
Another large body of literature studies online reward maximization when the best arm
changes during interaction. In the multi-armed setting, this literature includes
discounted and sliding-window methods for switching rewards
\citep{garivier2011switching}, variation-budget methods
\citep{besbes2014stochastic}, and ADSWITCH, which achieves near-optimal dynamic
regret without knowing the number of abrupt distribution changes
\citep{auer2019MAB}. Related parameter-free adaptation extends to contextual
bandits \citep{luo2019nonstationary_contextual}. The MASTER reduction of
\citet{wei2021blackbox} also specializes directly to multi-armed bandits by
using UCB1 as its base learner; it adapts without prior knowledge to either the
number or the total magnitude of changes. Beyond bandits, analogous ideas appear
in non-stationary reinforcement learning through sliding-window optimism and
restarted model-free algorithms
\citep{cheung2020nonstationary,mao2021nearoptimal}. The performance criterion in
these lines of work is cumulative or dynamic regret: rewards collected while
learning are part of the objective, and the learner must repeatedly track good
actions or policies. Our problem is pure exploration. Intermediate rewards have
value only as information, and performance is assessed by one recommendation
for a fixed target time. This change in objective is consequential: older data
are often discarded in online tracking, whereas in target-time BAI they can be
essential for distinguishing close arms when their historical pairwise ordering
remains aligned with the target. The main question is therefore not how rapidly
to forget the past, but how much target-aligned history is statistically useful
for each comparison under a fixed global budget. Also related, but tangential,
is selective sampling for online BAI, which decides when streaming observations
should be queried \citep{camilleri2021selective}; it does not address temporal
resolution for a prespecified target-time mean.

\section{Interpreting the Magnitude of $H_{\text{NS}}^{(\delta)}$}
\label{app:hns-magnitude}

A deterministic one-jump family of instances is instructive for
understanding the magnitude of the complexity measure
$H_{\text{NS}}^{(\delta)}$ (Definition~\ref{def:complexity}). We use the
notation of Definition~\ref{def:resolving-depth}, and recall that the
time index $t$ is the temporal distance from the target time $t=1$
(Fig.~\ref{fig:setting}).

\paragraph{Setup.}
For clarity, we set $\epsilon=0$, which corresponds to exact best-arm identification.
Suppose that the target-time best arm is unique, so that
$0=\Delta_1<\Delta_2\le\ldots\le\Delta_K$ and $\cG_0=\{1\}$, and let
$H_2(\theta)=\max_{2\le i\le K} i/\Delta_i^2$ be the stationary complexity
of Corollary~\ref{cor:stationary-fixed-confidence}. Consider piecewise
constant mean trajectories with a single changepoint at a dyadic depth
$T_0$ and a common scaling factor $\gamma\in\mathbb R$:
\begin{align}
    \mu_a(t) =
    \begin{cases}
        \mu_a(1), & 1\le t\le T_0,\\
        \gamma\,\mu_a(1), & t>T_0,
    \end{cases}
    \qquad a\in[K].
    \label{eq:one-jump-family}
\end{align}
Thus the most recent $T_0$ observations follow the target-time means,
while older observations follow a rescaled copy of them. The pairwise
gaps are $\Delta_{a,b}(t)=\Delta_{a,b}(1)$ for $t\le T_0$ and
$\Delta_{a,b}(t)=\gamma\Delta_{a,b}(1)$ for $t>T_0$. For any pair with
$\mu_a(1)\neq\mu_b(1)$, the alignment signal of
Definition~\ref{def:resolving-depth} is therefore
\begin{align}
    \Gamma_{a,b}(j) =
    \begin{cases}
        |\Delta_{a,b}(1)|, & k_j\le T_0,\\[2pt]
        |\Delta_{a,b}(1)|\left(\gamma+(1-\gamma)\dfrac{T_0}{k_j}\right),
        & k_j>T_0.
    \end{cases}
    \label{eq:one-jump-signal}
\end{align}

\paragraph{Resulting scale of the complexity.}
Below, $\lesssim$ hides universal constants and the logarithmic factors
of Corollary~\ref{cor:stationary-fixed-confidence}.

\begin{proposition}
\label{prop:one-jump-complexity}
For the one-jump family~\eqref{eq:one-jump-family}, the following hold.
\begin{enumerate}
    \item \emph{$\gamma=1$ (stationary):}
    $H_{\text{NS}}^{(\delta)}(\theta,0)\lesssim K+\sigma^2H_2(\theta)$.
    \item \emph{$\gamma>1$ (history preserves and amplifies the gaps):}
    $K+\sigma^2H_2(\theta)/\gamma^2
    \lesssim H_{\text{NS}}^{(\delta)}(\theta,0)
    \lesssim K+\sigma^2H_2(\theta)$.
    \item \emph{$0<\gamma<1$ (history preserves but attenuates the gaps):}
    $K+\sigma^2H_2(\theta)
    \lesssim H_{\text{NS}}^{(\delta)}(\theta,0)
    \lesssim K+\sigma^2H_2(\theta)/\gamma^2$.
    \item \emph{$\gamma\le0$ (history erases ($\gamma=0$) or reverses
    ($\gamma<0$) the target ordering):} let $\bar H$ and
    $\bar\rho^{(\delta)}_{1,a}$ denote the complexity and ranking
    certificates of the stationary instance $\mu_a(t)\equiv\mu_a(1)$.
    If $\max_{a\neq1}\bar\rho^{(\delta)}_{1,a}\le T_0$, then
    $H_{\text{NS}}^{(\delta)}(\theta,0)=\bar H$; otherwise
    $H_{\text{NS}}^{(\delta)}(\theta,0)=\infty$.
\end{enumerate}
\end{proposition}

\begin{proof}
By Definitions~\ref{def:resolving-depth}--\ref{def:complexity},
$H_{\text{NS}}^{(\delta)}(\theta,0)$ depends on the instance only through
the terminal ordering, which fixes $\cG_0=\{1\}$ and which case
applies in $\chi^{(\delta)}_{g,a;b}$, and through the signals
$\Gamma_{a,b}(\cdot)$. Moreover, for $k_j>T_0$ the factor in
Equation~\eqref{eq:one-jump-signal} is the convex combination
$\gamma(1-T_0/k_j)+T_0/k_j$ of $\gamma$ and $1$. Hence, for $\gamma>0$,
\begin{align}
    \min\{1,\gamma\}\,|\Delta_{a,b}(1)|
    \le\Gamma_{a,b}(j)\le
    \max\{1,\gamma\}\,|\Delta_{a,b}(1)|
    \qquad\text{for all } j.
    \label{eq:one-jump-sandwich}
\end{align}
Items~1--3 follow from Equation~\eqref{eq:one-jump-sandwich} and the two
bounds below, applied with $(c,C)=(1,1)$, $(1,\gamma)$ and $(\gamma,1)$,
respectively. Item~4 is proved separately as below.

\emph{Upper bound: if $\Gamma_{a,b}(j)\ge c|\Delta_{a,b}(1)|$ for all
pairs and scales, with $c>0$, then
$H_{\text{NS}}^{(\delta)}(\theta,0)\lesssim K+\sigma^2H_2(\theta)/c^2$.}
If $\Gamma'_{a,b}(j)\ge\Gamma_{a,b}(j)$ for all $j$, then every scale
satisfying both conditions of Definition~\ref{def:resolving-depth} under
$\Gamma$ also satisfies them under $\Gamma'$, so
${\tau'}^{(\delta)}_{a,b}\le\tau^{(\delta)}_{a,b}$. Since minima, maxima
and order statistics are non-decreasing in their arguments,
$\rho^{(\delta)}_{g,a}$ and $H_{\text{NS}}^{(\delta)}$ are non-decreasing
in the resolving depths. It therefore suffices to bound
$H_{\text{NS}}^{(\delta)}$ for constant signals
$\Gamma_{a,b}(j)=c|\Delta_{a,b}(1)|$, which are exactly those of the
stationary instance with means $c\mu_a(1)$. That instance has the same
terminal ordering and gaps $c\Delta_a$, so
Corollary~\ref{cor:stationary-fixed-confidence} gives the bound
$K+\sigma^2H_2(\theta)/c^2$, up to its logarithmic factors (with
$\Delta_2$ replaced by $c\Delta_2$).

\emph{Lower bound: if $\Gamma_{a,b}(j)\le C|\Delta_{a,b}(1)|$ for all
pairs and scales, then
$H_{\text{NS}}^{(\delta)}(\theta,0)\gtrsim K+\sigma^2H_2(\theta)/C^2$.}
At the resolving scale of a pair, Definition~\ref{def:resolving-depth}
requires $C|\Delta_{a,b}(1)|\ge\Gamma_{a,b}(j)>3q_j(\delta)$. Using
$q_j(\delta)$ from Algorithm~\ref{alg:sign} and
$\log(\pi^2K(j+1)^2/(3\delta))\ge\log(\pi^2/3)\ge1$, this forces
$k_j>72\sigma^2/(C\Delta_{a,b}(1))^2$. As also $k_j\ge1$, every bad arm
$a\neq1$ satisfies
\[
    \rho^{(\delta)}_{1,a}\ge\tau^{(\delta)}_{1,a}
    \ge\max\left\{1,\frac{72\sigma^2}{C^2\Delta_a^2}\right\}.
\]
Since $\Delta_2\le\ldots\le\Delta_K$, the $m$-th largest of these lower
bounds is attained at $a=m+1$. Hence, with $\cG_0=\{1\}$ and
$i=m+1$,
\[
    H_{\text{NS}}^{(\delta)}(\theta,0)
    =\max_{1\le m\le K-1}(1+m)\rho^{(\delta)}_{1,[m]}
    \ge\max_{2\le i\le K} i\max\left\{1,\frac{72\sigma^2}{C^2\Delta_i^2}\right\}
    \ge\frac12\left(K+\frac{72\sigma^2H_2(\theta)}{C^2}\right),
\]
where the last step takes $i=K$ in the first term and uses
$\max\{x,y\}\ge(x+y)/2$.

\emph{Item~4 ($\gamma\le0$).} Let $T_0=k_{j_0}$. For $k_j\le T_0$,
$\Gamma_{a,b}(j)$ coincides with its stationary value $|\Delta_{a,b}(1)|$.
For $k_j\ge T_0$, Equation~\eqref{eq:one-jump-signal} and the expression
for $q_j(\delta)$ in Algorithm~\ref{alg:sign} give
\[
    \frac{\Gamma_{a,b}(j)}{q_j(\delta)}
    =\frac{|\Delta_{a,b}(1)|}
    {2\sigma\sqrt{2\log(\pi^2K(j+1)^2/(3\delta))}}
    \left(\gamma\sqrt{k_j}+(1-\gamma)\frac{T_0}{\sqrt{k_j}}\right).
\]
For $\gamma\le0$, the bracket is decreasing in $k_j$, and the
logarithm is increasing in $j$, so the ratio is decreasing in $j\ge j_0$.
Suppose a pair is not resolved at any scale $k_j\le T_0$. Either the
condition $\Gamma_{a,b}(i)>-q_i(\delta)$ fails at some $i<j_0$, and
then it fails for every later scale, or
$\Gamma_{a,b}(j_0)\le3q_{j_0}(\delta)$, and then
$\Gamma_{a,b}(j)<3q_j(\delta)$ for all $j>j_0$. In both cases
$\tau^{(\delta)}_{a,b}=\infty$. Otherwise, the conditions of
Definition~\ref{def:resolving-depth} up to the resolving scale are
identical to those of the stationary instance. Writing
$\phi(x)=x$ if $x\le T_0$ and $\phi(x)=\infty$ otherwise, we obtain
$\tau^{(\delta)}_{a,b}=\phi(\bar\tau^{(\delta)}_{a,b})$, where
$\bar\tau^{(\delta)}_{a,b}$ is the stationary resolving depth. Because
$\phi$ is non-decreasing, it commutes with the minima and maxima in
Definition~\ref{def:ranking-certificate}, so
$\rho^{(\delta)}_{1,a}=\phi(\bar\rho^{(\delta)}_{1,a})$. If all
$\bar\rho^{(\delta)}_{1,a}\le T_0$, the certificates, and hence
$H_{\text{NS}}^{(\delta)}(\theta,0)$, coincide with their stationary
values. Otherwise some $\rho^{(\delta)}_{1,a}=\infty$, which enters the
maximum in Definition~\ref{def:complexity}, and
$H_{\text{NS}}^{(\delta)}(\theta,0)=\infty$.
\end{proof}

The case $\gamma\le0$ is an instance of the finitely-many-switches class
discussed after Theorem~\ref{thm:main}, with a final segment of length
$T_0$: Condition~\eqref{eq:finite-complexity-condition} then requires
$|\Delta_{a,b}(1)|>3q_j(\delta)$ for some $k_j\le T_0$. It also
illustrates the impossibility noted in the discussion of
Algorithm~\ref{alg:sign}: when the window $t\le T_0$ is too short to
resolve a comparison and older observations erase or reverse it, the
history carries no usable information about the terminal sign.

Overall, this example shows how $H_{\text{NS}}^{(\delta)}$ reflects
whether historical observations strengthen, weaken, erase, or contradict
the target-time ordering, relative to the evidence needed to resolve it.

\section{Omitted Proofs} \label{app:proofs}
\subsection{Upperbound Analysis of Simple Regret}
For the sake of simplicity in presentation, 
we assume that $K$ is a power of $2$ and $B$ is a multiple of $K \log_2K$. Extension 
to the general case is straight-forward. 
We start by conditioning on a (fictitious) good event.
\begin{restatable}{lemma}{lemgood}[Global Good Event $\cE_\delta$] \label{lem:good}
 Let $\bar \mu_a(k_j) = 1/k_j \sum_{r=1}^{k_j} \mu_a(r)$. Consider the event $\cE_\delta$ where $(|\hat \mu(k_j) - \bar \mu(k_j))| \le q_j(\delta)/2$ for all arms $a$ and scales $j$. This event obeys $P(\cE_\delta) \ge 1-\delta$. Further, under $\cE_\delta$, it holds that 
 \begin{align}
    |\hat \mu_a(k_j) - \hat \mu_b(k_j) - (\bar \mu_a(k_j) - \bar \mu_b(k_j))|
    &\le q_j(\delta), \forall a,b,j
\end{align}
\end{restatable}

\begin{remark}
We note that the event $\cE_\delta$ is a fictitious event as in the observations needed to compute  quantities such as $\hat \mu_a(k_j)$ may not even be requested by the best arm identification algorithm. The only purpose of this good event is to condition the randomness in observations so that the analysis of algorithm can be done through deterministic arguments thereof.    
\end{remark}

\begin{proof}
Consider a fixed arm $a$ and fixed dyadic scale $j$. Let $\bar \mu_a(k_j) = 1/k_j \sum_{r=1}^{k_j} \mu_a(r)$. We have from sub-gaussian concentration that
\begin{align}
    P\left(|\hat \mu_a(k_j) - \bar \mu_a(k_j))| \ge q_j(\delta)/2\right) \le \frac{6\delta}{\pi^2 K (j+1)^2}
\end{align}

Now taking union bound over all arms $a$ and scales $j$ yields that $P(\cE_\delta) \ge 1-\delta$. The second statment of the lemma is immediate from applying triangle inequality.

\end{proof}

\lemcomp*
\begin{proof}
We take the case $\mu_a(1) > \mu_b(1)$. The alternate is similar.

Let $k_j = \lfloor \log_2 t \rfloor$.Consider an earlier scale $i < j$. We have
\begin{align}
    \hat d_{a,b}(k_i)
    &= \Gamma_{a,b}(i) + \hat d_{a,b}(k_i) - \bar d_{a,b}(k_i)\\
    > -2q_i(\delta),
\end{align}
with probability at-least $1-\delta$ due to Lemma \ref{lem:good}. Thus if \texttt{Multi-Resolution-Duel} stops at scale $i$, then it must have $\hat d_{a,b}(k_i) > 2q_i(\delta)$ and would output $W_{a,b}=1$ correctly.

On the other hand, suppose \texttt{Multi-Resolution-Duel} stops at scale $j$. Then we must have
\begin{align}
     \hat d_{a,b}(k_j)
     &= \Gamma_{a,b}(j) + \hat d_{a,b}(k_j) - \bar d_{a,b}(k_j)\\
     &> 2q_j(\delta),
\end{align}
with probability at-least $1-\delta$. This would again result in $W_{a,b} = 1$ which is the correct sign direction.
\end{proof}

\begin{lemma}[Ranking Certificate] \label{lem:rank}
Suppose we are the end of an epoch $\ell$ in Algorithm \ref{alg:signcount-sh}. Consider the case where a good arm $g \in \cG_\epsilon$ and a bad arm $a \in \cB_\epsilon$ are both in the active set $A_\ell$. If $T_\ell \ge \rho_{g,a}^{(\delta)}$, then $C_g^\ell > C_a^\ell$ with probability at-least $1-\delta$.
\end{lemma}
\begin{proof}
 We have
 \begin{align}
     C_g^\ell - C_a^\ell
     &= (W_{g,a}^\ell - W_{a,g}^\ell )  + \sum_{b \in A^\ell \setminus \{g,a \} (W_{g,b}^\ell - W_{a,b}^\ell )}\\
     &= 1 + \sum_{b \in A^\ell \setminus \{g,a \}} (W_{g,b}^\ell - W_{a,b}^\ell ),
 \end{align}
 with probability at-least $1-\delta$, due to Lemma \ref{lem:comp} and by the fact that $T_\ell \ge \rho_{g,a}^{(\delta)}$. Since $T_\ell \ge \chi_{g,a;b}^{(\delta)}$, for any third arm $b$, then either one of the following hold empirically with probability at-least $1-\delta$ due to Lemma \ref{lem:comp}. (i) $W^\ell_{g,b} = 1$ or (ii) $W^\ell_{b,a} = 1$. In either case we can see that $W^\ell_{g,b} - W^\ell_{a,b} \ge 0 $. 

Thus we conclude that $C_g^\ell > C_a^\ell$ with high probability.
 
\end{proof}

\thmmain*
\begin{proof}
Let $g^* \in \cG_\epsilon$ be the good arm that attains the minimum in Eq.\eqref{eq:ns}. Consider an epoch $\ell$ where $|A_\ell| > 2|\cG_\epsilon|$. Throughout the proof we condition on the good event $\cE_\delta$ which happens with probability at-least $1-\delta$ by Lemma \ref{lem:good}.

Let $g^* \in A_\ell$. For the sake of contradiction, suppose that
$g^* \notin A_{\ell+1}$. Then the $|A_\ell|/2$ arms selected into
$A_{\ell+1}$ must each have sign-count score at least
$C^\ell_{g^*}$, where equality may occur due to tie-breaking.
Among them, at most $|\cG_\epsilon|-1$ can be good arms. Hence
$A_{\ell+1}$ contains at least
\[
m=\frac{|A_\ell|}{2}-|\cG_\epsilon|+1
\]
arms from $\cB_\epsilon$ whose sign-count scores are at least
$C^\ell_{g^*}$.

From Eq.\eqref{eq:ns}, we have
\begin{align}
    H_{\text{NS}}^{(\delta)}(\theta, \epsilon)
    \ge (|\cG_\epsilon| + m) \rho^{(\delta)}_{g^*,[m]}.
\end{align}
Consequently
\begin{align}
     \rho^{(\delta)}_{g^*,[m]}
     &\le \frac{H_{\text{NS}}^{(\delta)}(\theta, \epsilon)}{|A_\ell|/2 + 1}\\
     &\le \frac{2H_{\text{NS}}^{(\delta)}(\theta, \epsilon)}{|A_\ell|}\\
     &\le \frac{2\log_2K \cdot H_{\text{NS}}^{(\delta)}(\theta, \epsilon) \cdot T_\ell}{B}\\
     &\le T_\ell.
\end{align}

Hence by Lemma \ref{lem:rank}, at-most $m-1$ bad arms can outrank $g^*$ in terms of the sign counts. This is a contradiction. Applying the argument inductively yields that if  $|A_\ell| > 2|\cG_\epsilon|$, then $g^* \in A_{\ell+1}$. 

Now consider an epoch where $|A_\ell| \le 2 |\cG_\epsilon|$. We have
\begin{align}
    \rho^{(\delta)}_{g^*,[1]}
    &\le \frac{H_{\text{NS}}^{(\delta)}(\theta, \epsilon)}{|\cG_\epsilon| + 1}\\
    &\le \frac{2 H_{\text{NS}}^{(\delta)}(\theta, \epsilon)}{|A_\ell|}\\
    &\le \frac{4 \log_2 K \cdot H_{\text{NS}}^{(\delta)}(\theta, \epsilon) \cdot T_\ell}{B}\\
    &\le T_\ell. \label{eq:upb}
\end{align}

This relation when combined with Lemma \ref{lem:rank} implies that 
$C_{g^*}^\ell > C_{a}^{\ell}$ for every $a \in \cB_\epsilon \cap A^\ell$, regardless 
of how ties are broken.
Thus no bad arm can remain unresolved against $g^*$ at depth $T_\ell$. Then there can 
be two scenarios. Either $g^* \in A_{\ell+1}$ in which case the inductive argument 
moves forward. In the scenario where $g^* \notin A_{\ell+1}$, we can say that 
no arms in $\cB_\epsilon$ must be present in $A_\ell+1$. In this situation, 
$A_{\ell+1} \subseteq \cG_\epsilon$ at which point the algorithm will 
eventually terminate with an arm that is $\epsilon$-good.
\end{proof}

Next, we prove Corollary \ref{cor:stationary-fixed-confidence}. We restate it in a 
more convenient form.

\begin{lemma}[Fixed-confidence stationary recovery]
\label{lem:stationary-fixed-confidence}
Suppose that the mean trajectories are stationary, i.e $\mu_a(s)= \mu_a, \forall a\in[K],\; s\ge 1$, 
and assume that the best arm is unique. Without loss of generality,
let arm $1$ be optimal and $0 = \Delta_1 < \Delta_2 \le \ldots \le \Delta_K$.
Let $H_2(\theta) = \max_{2\le i\le K}\frac{i}{\Delta_i^2}$.

Consider exact best-arm identification, i.e., $\epsilon=0$. There
exists a universal constant $C>0$ such that, for every
$\delta\in(0,1)$,
\begin{align}
    B
    &\ge
    C\log K
    \left(
    K
    +
    \sigma^2 H_2(\theta)
    \left[
        \log\!\left(\frac{eK}{\delta}\right)
        +
        \log\log\!\left(
            e^e+\frac{\sigma^2}{\Delta_2^2}
        \right)
    \right]
    \right)
    \label{eq:stationary-fixed-confidence-budget}
\end{align}
implies
\begin{align}
    \Pr_\theta(\widehat a\neq1)
    &\le
    \delta.
    \label{eq:stationary-fixed-confidence-error}
\end{align}

\end{lemma}

\begin{proof}
Under stationarity, for every pair $a,b$ and every dyadic window
$k_j=2^j$,
\begin{align}
    \overline d_{a,b}(k_j)
    &=
    \mu_a-\mu_b.
    \label{eq:stationary-prefix-gap-fixed-confidence}
\end{align}
Hence the signed population prefix signal is independent of the
window size:
\begin{align}
    \Gamma_{a,b}(j)
    &=
    s_{a,b}\overline d_{a,b}(k_j)
    \nonumber\\
    &=
    |\mu_a-\mu_b|.
    \label{eq:stationary-signed-gap-fixed-confidence}
\end{align}
In particular, the condition preventing a statistically significant
wrong-sign decision at earlier scales is automatically satisfied.

Let
\begin{align}
    \Delta_{a,b}
    &:=
    |\mu_a-\mu_b|.
\end{align}
The pair is therefore resolved once
\begin{align}
    \Delta_{a,b}
    &>
    3q_j(\delta),
    \label{eq:stationary-pair-resolution-fixed-confidence}
\end{align}
where
\begin{align}
    q_j(\delta)
    &=
    2\sigma
    \sqrt{
        \frac{2}{k_j}
        \log\!\left(
            \frac{\pi^2K(j+1)^2}{3\delta}
        \right)
    }.
    \label{eq:qj-stationary-fixed-confidence}
\end{align}

Combining
\eqref{eq:stationary-pair-resolution-fixed-confidence} and
\eqref{eq:qj-stationary-fixed-confidence}, a pair $(a,b)$ is
resolved at scale $k_j=2^j$ whenever
\begin{align}
    k_j
    &>
    72
    \frac{\sigma^2}{\Delta_{a,b}^2}
    \left[
        \log\!\left(
            \frac{\pi^2K}{3\delta}
        \right)
        +
        2\log(j+1)
    \right].
    \label{eq:stationary-resolution-exact}
\end{align}
We now exhibit a dyadic scale satisfying
\eqref{eq:stationary-resolution-exact}.

For this argument only, write
\begin{align}
    x
    &:=
    \frac{\sigma^2}{\Delta_{a,b}^2},
    &
    L
    &:=
    \log\!\left(\frac{eK}{\delta}\right)
    +
    \log\log(e^e+x).
    \label{eq:stationary-x-L}
\end{align}
Let $j^\star$ be the first dyadic index such that
\begin{align}
    k_{j^\star}
    &\ge
    \max\{1,512xL\}.
    \label{eq:stationary-candidate-scale}
\end{align}

We first consider the nontrivial case $512xL\ge1$. By the choice of
$j^\star$ and dyadic rounding,
\begin{align}
    512xL
    &\le
    k_{j^\star}
    <
    1024xL.
    \label{eq:stationary-dyadic-rounding}
\end{align}
Since
\begin{align}
    \log\!\left(
        \frac{\pi^2K}{3\delta}
    \right)
    &\le
    2\log\!\left(
        \frac{eK}{\delta}
    \right)
    \nonumber\\
    &\le
    2L,
    \label{eq:stationary-first-log-bound}
\end{align}
it remains to control $\log(j^\star+1)$.

Since $k_{j^\star}=2^{j^\star}$,
\begin{align}
    j^\star+1
    &\le
    \frac{
        \log(e k_{j^\star})
    }{
        \log 2
    }.
\end{align}
Therefore,
\begin{align}
    \log(j^\star+1)
    &\le
    \log\!\left(\frac{1}{\log 2}\right)
    +
    \log\log(e k_{j^\star}).
    \label{eq:stationary-jstar-bound}
\end{align}
Using \eqref{eq:stationary-dyadic-rounding},
\begin{align}
    \log(e k_{j^\star})
    &<
    \log(1024e xL)
    \nonumber\\
    &=
    \log(1024e)
    +
    \log x
    +
    \log L.
    \label{eq:stationary-log-k-bound}
\end{align}
By the definition of $L$,
\begin{align}
    \log x
    &\le
    \log(e^e+x)
    \nonumber\\
    &=
    \exp\!\left(
        \log\log(e^e+x)
    \right)
    \nonumber\\
    &\le
    e^L.
    \label{eq:stationary-log-x-bound}
\end{align}
Moreover, $L\ge2$, and hence
\begin{align}
    \log L
    &\le
    L
    \le
    e^L.
\end{align}
Since $\log(1024e)<1.1e^L$ for $L\ge2$,
\eqref{eq:stationary-log-k-bound} gives
\begin{align}
    \log(e k_{j^\star})
    &<
    3.1e^L.
\end{align}
Taking logarithms once more,
\begin{align}
    \log\log(e k_{j^\star})
    &<
    L+\log(3.1)
    \nonumber\\
    &<
    1.6L,
    \label{eq:stationary-loglog-k-bound}
\end{align}
where the last inequality again uses $L\ge2$.
Substituting into \eqref{eq:stationary-jstar-bound} gives
\begin{align}
    \log(j^\star+1)
    &<
    1.8L.
    \label{eq:stationary-jstar-final-bound}
\end{align}

Combining
\eqref{eq:stationary-first-log-bound} and
\eqref{eq:stationary-jstar-final-bound},
\begin{align}
    72x
    \left[
        \log\!\left(
            \frac{\pi^2K}{3\delta}
        \right)
        +
        2\log(j^\star+1)
    \right]
    &<
    72x(2L+3.6L)
    \nonumber\\
    &<
    404xL
    \nonumber\\
    &<
    512xL
    \nonumber\\
    &\le
    k_{j^\star}.
    \label{eq:stationary-resolution-verified}
\end{align}
Thus $k_{j^\star}$ satisfies
\eqref{eq:stationary-resolution-exact}, and the pair is resolved by
this scale.

If $512xL<1$, then $j^\star=0$ and $k_{j^\star}=1$. In this case,
\begin{align}
    72x
    \log\!\left(
        \frac{\pi^2K}{3\delta}
    \right)
    &\le
    144x
    \log\!\left(
        \frac{eK}{\delta}
    \right)
    \nonumber\\
    &\le
    144xL
    \nonumber\\
    &<
    \frac{144}{512}
    <
    1,
\end{align}
so the pair is already resolved at the first scale.

We have therefore shown that
\begin{align}
    \tau_{a,b}^{(\delta)}
    &\le
    1024
    \left[
        1
        \vee
        \left\{
            \frac{\sigma^2}{\Delta_{a,b}^2}
            \left[
                \log\!\left(
                    \frac{eK}{\delta}
                \right)
                +
                \log\log\!\left(
                    e^e+
                    \frac{\sigma^2}{\Delta_{a,b}^2}
                \right)
            \right]
        \right\}
    \right].
    \label{eq:stationary-pair-depth-fixed-confidence}
\end{align}

Using $1\vee y\le1+y$, this gives, for a universal constant $C$,
\begin{align}
    \tau_{a,b}^{(\delta)}
    &\le
    C
    \left(
    1
    +
    \frac{\sigma^2}{\Delta_{a,b}^2}
    \left[
        \log\!\left(
            \frac{eK}{\delta}
        \right)
        +
        \log\log\!\left(
            e^e+
            \frac{\sigma^2}{\Delta_{a,b}^2}
        \right)
    \right]
    \right).
    \label{eq:stationary-pair-depth-nontrivial}
\end{align}
The leading constant term must be retained throughout: since dyadic scales
satisfy $k_j\ge1$, we have $\tau_{a,b}^{(\delta)}\ge1$ however large
$\Delta_{a,b}$ is, and after taking order statistics in
Definition \ref{def:complexity} this contributes the additive $K$ appearing in
\eqref{eq:stationary-HNS-H2-fixed-confidence}. See the discussion
following Corollary~\ref{cor:stationary-fixed-confidence}.

We next bound the ranking depth of a suboptimal arm $a\ge2$. Recall
that
\begin{align}
    \rho_{1,a}^{(\delta)}
    &=
    \max\left\{
        \tau_{1,a}^{(\delta)},
        \max_{b\neq1,a}
        \chi_{1,a;b}^{(\delta)}
    \right\}.
    \label{eq:stationary-rho-fixed-confidence}
\end{align}
For every third arm $b$, either $\mu_b\le\mu_a$, in which case
\begin{align}
    \mu_1-\mu_b
    &\ge
    \Delta_a,
\end{align}
or $\mu_b>\mu_a$, in which case
\begin{align}
    \Delta_a
    &=
    (\mu_1-\mu_b)+(\mu_b-\mu_a).
\end{align}
Therefore, in the latter case,
\begin{align}
    \max\left\{
        \mu_1-\mu_b,\,
        \mu_b-\mu_a
    \right\}
    &\ge
    \frac{\Delta_a}{2}.
    \label{eq:stationary-half-gap-fixed-confidence}
\end{align}
Thus, for every third arm $b$, at least one of the pairwise
comparisons entering $\chi_{1,a;b}^{(\delta)}$ has gap at least
$\Delta_a/2$. Applying
\eqref{eq:stationary-pair-depth-fixed-confidence} to that comparison
gives
\begin{align}
    \rho_{1,a}^{(\delta)}
    &\le
    C
    \left(
    1
    +
    \frac{\sigma^2}{\Delta_a^2}
    \left[
        \log\!\left(\frac{eK}{\delta}\right)
        +
        \log\log\!\left(
            e^e+
            \frac{\sigma^2}{\Delta_a^2}
        \right)
    \right]
    \right).
    \label{eq:stationary-ranking-depth-fixed-confidence}
\end{align}

For exact best-arm identification,
\begin{align}
    \mathcal G_0
    &=
    \{1\},
    &
    M_0
    &:=
    |\cG_0|
    =
    1.
\end{align}
Therefore,
\begin{align}
    H_{\mathrm{NS}}^{(\delta)}(\theta,0)
    &=
    \max_{1\le m\le K-1}
    (m+1)\rho_{1,[m]}^{(\delta)}.
    \label{eq:stationary-HNS-fixed-confidence}
\end{align}
Since the gaps are ordered as
\begin{align}
    \Delta_2
    &\le
    \Delta_3
    \le
    \cdots
    \le
    \Delta_K,
\end{align}
the $m$-th largest ranking depth $\rho_{1,[m]}^{(\delta)}$ is attained at the
$m$-th smallest gap, namely $\Delta_{m+1}$. Hence
\eqref{eq:stationary-ranking-depth-fixed-confidence} yields
\begin{align}
    H_{\mathrm{NS}}^{(\delta)}(\theta,0)
    &\le
    C
    \max_{1\le m\le K-1}
    (m+1)
    \left(
    1
    +
    \frac{\sigma^2}{\Delta_{m+1}^2}
    \left[
        \log\!\left(\frac{eK}{\delta}\right)
        +
        \log\log\!\left(
            e^e+
            \frac{\sigma^2}{\Delta_{m+1}^2}
        \right)
    \right]
    \right)
    \nonumber\\
    &\le
    C
    \max_{1\le m\le K-1}(m+1)
    +
    C\sigma^2
    \max_{2\le i\le K}
    \frac{i}{\Delta_i^2}
    \left[
        \log\!\left(\frac{eK}{\delta}\right)
        +
        \log\log\!\left(
            e^e+
            \frac{\sigma^2}{\Delta_i^2}
        \right)
    \right]
    \nonumber\\
    &\le
    CK
    +
    C\sigma^2 H_2(\theta)
    \left[
        \log\!\left(\frac{eK}{\delta}\right)
        +
        \log\log\!\left(
            e^e+
            \frac{\sigma^2}{\Delta_2^2}
        \right)
    \right],
    \label{eq:stationary-HNS-H2-fixed-confidence}
\end{align}
where the second inequality splits the maximum of a sum into the sum of
maxima, and the third uses $\max_{1\le m\le K-1}(m+1)=K$ together with the
monotonicity of $\log\log(e^e+\sigma^2/\Delta_i^2)$ in $\Delta_i$. The
additive $CK$ is
present even as $\sigma\to0$, and it is dominated by the second term whenever
$\Delta_K^2\le\sigma^2\log(eK/\delta)$.

Finally, the general upper bound for Sign-Count Sequential Halving from Theorem \ref{thm:main}
states that
\begin{align}
    B
    &\ge
    C
    H_{\mathrm{NS}}^{(\delta)}(\theta,0)
    \log K
    \label{eq:stationary-use-general-upper}
\end{align}
implies
\begin{align}
    \Pr_\theta(\widehat a\neq1)
    &\le
    \delta.
\end{align}
Combining
\eqref{eq:stationary-HNS-H2-fixed-confidence} and
\eqref{eq:stationary-use-general-upper} proves
\eqref{eq:stationary-fixed-confidence-budget}--%
\eqref{eq:stationary-fixed-confidence-error}.

\end{proof}

\subsection{Lower bound Analysis}
\paragraph{Intuition for the lower bound.}
The hard family is constructed so that identifying the terminally
best arm requires accumulating evidence over many observations.
Under instance $\theta_i$, arm $i$ has terminal mean $2\epsilon$,
whereas all other arms have terminal mean zero. However, we restrict
$\epsilon \lesssim \sigma$ to place ourselves in the statistically 
non-trivial regime. Consequently, the single terminal observation is not
enough to reveal the best arm reliably: relative to the all-zero
null instance, it contributes only
\begin{align}
    \frac{(2\epsilon)^2}{2\sigma^2}
    =
    \frac{2\epsilon^2}{\sigma^2}
\end{align}
units of KL information, which is bounded by a constant. After this
terminal observation, the special arm differs from the null only
through the smaller persistent mean $\eta$. Each additional
observation of that arm contributes only
\begin{align}
    \frac{\eta^2}{2\sigma^2}
\end{align}
units of KL information. Thus, distinguishing the special arm with
high confidence requires repeatedly sampling it and accumulating
these small information gains.

To formalize this difficulty, consider first the null instance in
which all arms have mean zero. An arbitrary algorithm need not treat
the arms symmetrically: it may sample or recommend some arms much
more often than others. Nevertheless, fewer than half of the arms
can receive more than $2B/K$ expected samples, and fewer than half
can be recommended with probability greater than $2/K$. Hence by pigeonhole principle, there
exists an arm $i^\star$ that is neither heavily sampled nor heavily
favored under the null:
\begin{align}
    \mathbb E_0^\pi[N_{i^\star}]
    &\le
    \frac{2B}{K},
    &
    \mathbb P_0^\pi(\widehat a=i^\star)
    &\le
    \frac{2}{K}.
\end{align}
We then consider the alternative instance $\theta_{i^\star}$ in
which precisely this arm is the terminally best arm.

If the algorithm is to achieve failure probability at most
$\delta$ on $\theta_{i^\star}$, its probability of recommending
$i^\star$ must increase from at most $2/K$ under the null to at
least $1-\delta$ under the alternative. Such a large change in
behavior requires the two transcript distributions to have KL
divergence of order at least $\log(1/\delta)$. On the other hand,
because $i^\star$ receives at most $2B/K$ expected observations
under the null, the total KL divergence is at most of order
\begin{align}
    \frac{\epsilon^2}{\sigma^2}
    +
    \frac{B\eta^2}{K\sigma^2}.
\end{align}
The first term is only a constant, while the second term is the
information accumulated from repeatedly observing the weak
persistent signal $\eta$. Therefore, if
\begin{align}
    B
    \ll
    K\frac{\sigma^2}{\eta^2}
    \log\!\left(\frac{1}{\delta}\right),
\end{align}
the observations do not contain enough information to change the
algorithm's behavior from rarely selecting $i^\star$ under the null
to selecting it with probability at least $1-\delta$ under the
alternative. Hence some member of the hard family must have
$\epsilon$-simple-regret failure probability larger than $\delta$.

Finally, the parameter $\eta$ controls both this
information-theoretic difficulty and the confidence-dependent
ranking complexity $H_{\mathrm{NS}}^{(\delta)}$. By choosing
$\eta$ appropriately, the hard family can be placed at any
admissible complexity level, allowing the information lower bound
to be expressed directly in terms of the same
$H_{\mathrm{NS}}^{(\delta)}$ that appears in the upper bound for
Sign-Count Sequential Halving.

\paragraph{Finite-confidence minimax lower bound.}
We next establish a lower bound directly in terms of the same
confidence-dependent complexity
$H_{\mathrm{NS}}^{(\delta)}(\theta,\epsilon)$ that appears in the
upper bound. Thus $\epsilon$ and $\delta$ are fixed in advance, and
we ask how large the budget must be for any algorithm to guarantee
\begin{align}
    \mathbb P_\theta^\pi
    \left(
        r_B>\epsilon
    \right)
    &\le
    \delta
\end{align}
uniformly over instances of a given
$H_{\mathrm{NS}}^{(\delta)}$ complexity.

Since Gaussian noise with variance $\sigma^2$ is a subclass of the
$\sigma$-sub-Gaussian model, it is sufficient for the lower bound to
consider Gaussian observations.

\paragraph{Hard family.}
Assume $K\ge8$, $\delta\in(0,1/4]$, and
\begin{align}
    0<\epsilon
    &\le
    \frac{\sigma}{8}.
    \label{eq:delta-lb-epsilon-range}
\end{align}
Fix a parameter
\begin{align}
    0<\eta
    &\le
    2\epsilon.
    \label{eq:delta-lb-eta-range}
\end{align}
For every $i\in[K]$, define an instance $\theta_i$ by
\begin{align}
    \mu_i(1)
    &:=
    2\epsilon,
    &
    \mu_i(s)
    &:=
    \eta,
    \qquad s\ge2,
    \label{eq:delta-lb-special-arm}
\\
    \mu_a(s)
    &:=
    0,
    \qquad
    a\neq i,\;s\ge1.
    \label{eq:delta-lb-other-arms}
\end{align}
Thus arm $i$ is the unique $\epsilon$-good arm under $\theta_i$.
In particular,
\begin{align}
    \widehat a\neq i
    \quad\Longleftrightarrow\quad
    r_B
    =
    2\epsilon
    >
    \epsilon.
    \label{eq:delta-lb-error-equivalence}
\end{align}

\begin{lemma}[Pairwise resolution depth of the hard family]
\label{lem:delta-lb-pair-depth}
Under the hard instance $\theta_i$, for every $a\neq i$,
\begin{align}
    \tau_{i,a}^{(\delta)}
    &=
    \Theta\!\left(
        \frac{\sigma^2}{\eta^2}
        \left[
            \log\!\left(
                \frac{eK}{\delta}
            \right)
            +
            \log\log\!\left(
                e^e+\frac{\sigma^2}{\eta^2}
            \right)
        \right]
    \right).
    \label{eq:delta-lb-pair-depth}
\end{align}
The constants in the $\Theta(\cdot)$ notation are universal.
\end{lemma}

\begin{proof}
For every $a\neq i$ and every prefix length $k$,
\begin{align}
    \overline d_{i,a}(k)
    &=
    \eta
    +
    \frac{2\epsilon-\eta}{k}.
    \label{eq:delta-lb-prefix-gap}
\end{align}
This quantity is positive at every scale. Hence the condition in the
definition of $\tau_{i,a}^{(\delta)}$ that prevents an earlier
wrong-sign resolution is automatically satisfied. Therefore
$\tau_{i,a}^{(\delta)}$ is the first dyadic scale $k_j=2^j$ such
that
\begin{align}
    \overline d_{i,a}(k_j)
    &>
    3q_j(\delta),
    \label{eq:delta-lb-resolution-condition}
\end{align}
where
\begin{align}
    q_j(\delta)
    &=
    2\sigma
    \sqrt{
        \frac{2}{k_j}
        \log\!\left(
            \frac{\pi^2K(j+1)^2}{3\delta}
        \right)
    }.
    \label{eq:delta-lb-qj}
\end{align}

For this proof only, write
\begin{align}
    x
    &:=
    \frac{\sigma^2}{\eta^2},
    &
    L
    &:=
    \log\!\left(
        \frac{eK}{\delta}
    \right)
    +
    \log\log(e^e+x).
    \label{eq:delta-lb-x-L}
\end{align}
Since $\eta\le2\epsilon\le\sigma/4$, we have
\begin{align}
    x
    &\ge
    16.
    \label{eq:delta-lb-x-lower}
\end{align}

We first derive a necessary condition for resolution. From
$K\ge8$ and $\delta\le1/4$, the logarithm in
\eqref{eq:delta-lb-qj} is larger than one, and hence
\begin{align}
    q_j(\delta)
    &\ge
    \frac{\sigma}{\sqrt{k_j}}
    \ge
    \frac{\sigma}{k_j}.
    \label{eq:delta-lb-q-basic-lower}
\end{align}
Using $2\epsilon\le\sigma/4$,
\begin{align}
    \frac{2\epsilon-\eta}{k_j}
    &\le
    \frac{\sigma}{4k_j}
    \le
    \frac{q_j(\delta)}{4}.
    \label{eq:delta-lb-terminal-spike}
\end{align}
Therefore, if \eqref{eq:delta-lb-resolution-condition} holds, then
\begin{align}
    3q_j(\delta)
    &<
    \eta+\frac{2\epsilon-\eta}{k_j}
    \nonumber\\
    &\le
    \eta+\frac{q_j(\delta)}{4},
\end{align}
which implies
\begin{align}
    q_j(\delta)
    &<
    \frac{4}{11}\eta.
    \label{eq:delta-lb-q-necessary}
\end{align}

By \eqref{eq:delta-lb-qj}, condition
\eqref{eq:delta-lb-q-necessary} implies
\begin{align}
    k_j
    &>
    \frac{121}{2}
    x
    \left[
        \log\!\left(
            \frac{\pi^2K}{3\delta}
        \right)
        +
        2\log(j+1)
    \right].
    \label{eq:delta-lb-k-necessary}
\end{align}
Since
\begin{align}
    \log\!\left(
        \frac{\pi^2K}{3\delta}
    \right)
    &\ge
    \log\!\left(
        \frac{eK}{\delta}
    \right),
\end{align}
\eqref{eq:delta-lb-k-necessary} implies $k_j>x$, and therefore
\begin{align}
    j+1
    &\ge
    \log_2 x+1.
\end{align}
For $x\ge16$,
\begin{align}
    \log\log(e^e+x)
    &\le
    \log\log(2x)
    \nonumber\\
    &\le
    2\log(\log_2x+1)
    \nonumber\\
    &\le
    2\log(j+1).
    \label{eq:delta-lb-loglog-lower}
\end{align}
Here the second inequality follows from the elementary relation
\begin{align}
    \log(2x)
    &\le
    (\log_2x+1)^2,
    \qquad x\ge16.
\end{align}
Consequently, the bracket in
\eqref{eq:delta-lb-k-necessary} is at least $L$, and hence every
resolving scale must satisfy
\begin{align}
    k_j
    &>
    60xL.
    \label{eq:delta-lb-tau-lower}
\end{align}

We next exhibit a scale at which resolution must occur. Let
$j^\star$ be the first dyadic index such that
\begin{align}
    k_{j^\star}
    &\ge
    512xL.
    \label{eq:delta-lb-candidate-scale}
\end{align}
By dyadic rounding,
\begin{align}
    k_{j^\star}
    &<
    1024xL.
    \label{eq:delta-lb-candidate-rounding}
\end{align}

We show that $q_{j^\star}(\delta)<\eta/3$. First,
\begin{align}
    \log\!\left(
        \frac{\pi^2K}{3\delta}
    \right)
    &\le
    \log\!\left(
        \frac{eK}{\delta}
    \right)+1
    \nonumber\\
    &\le
    \frac{5}{4}L,
    \label{eq:delta-lb-first-log-upper}
\end{align}
where the final inequality uses
$L\ge\log(32e)>4$.

Moreover, since
$k_{j^\star}<1024xL$,
\begin{align}
    j^\star+1
    &<
    \log_2(2048xL).
\end{align}
By the definition of $L$,
\begin{align}
    \log x
    &\le
    e^L,
    &
    \log L
    &\le
    e^L.
\end{align}
Since $L>4$, we also have $\log 2048\le e^L$. Thus
\begin{align}
    \log(2048xL)
    &\le
    3e^L.
\end{align}
It follows that
\begin{align}
    \log(j^\star+1)
    &<
    \log\log(2048xL)-\log\log2
    \nonumber\\
    &\le
    L+\log3-\log\log2
    \nonumber\\
    &\le
    \frac{4}{3}L.
    \label{eq:delta-lb-j-upper}
\end{align}
Combining
\eqref{eq:delta-lb-first-log-upper} and
\eqref{eq:delta-lb-j-upper},
\begin{align}
    \log\!\left(
        \frac{\pi^2K}{3\delta}
    \right)
    +
    2\log(j^\star+1)
    &<
    4L.
    \label{eq:delta-lb-bracket-upper}
\end{align}

Hence
\begin{align}
    72x
    \left[
        \log\!\left(
            \frac{\pi^2K}{3\delta}
        \right)
        +
        2\log(j^\star+1)
    \right]
    &<
    288xL
    \nonumber\\
    &<
    k_{j^\star}.
    \label{eq:delta-lb-q-one-third}
\end{align}
By \eqref{eq:delta-lb-qj}, this is exactly sufficient to guarantee
\begin{align}
    q_{j^\star}(\delta)
    &<
    \frac{\eta}{3}.
\end{align}
Since
\begin{align}
    \overline d_{i,a}(k_{j^\star})
    &\ge
    \eta
    >
    3q_{j^\star}(\delta),
\end{align}
the pair is resolved by scale $k_{j^\star}$. Therefore
\begin{align}
    \tau_{i,a}^{(\delta)}
    &<
    1024xL.
    \label{eq:delta-lb-tau-upper}
\end{align}

Combining
\eqref{eq:delta-lb-tau-lower} and
\eqref{eq:delta-lb-tau-upper} proves
\eqref{eq:delta-lb-pair-depth}.
\end{proof}

\begin{lemma}[Confidence-dependent complexity of the hard family]
\label{lem:delta-lb-hard-complexity}
For every hard instance $\theta_i$,
\begin{align}
    H_{\mathrm{NS}}^{(\delta)}(\theta_i,\epsilon)
    &=
    \Theta\!\left(
        K\frac{\sigma^2}{\eta^2}
        \left[
            \log\!\left(
                \frac{eK}{\delta}
            \right)
            +
            \log\log\!\left(
                e^e+\frac{\sigma^2}{\eta^2}
            \right)
        \right]
    \right).
    \label{eq:delta-lb-hard-complexity}
\end{align}
\end{lemma}

\begin{proof}
Under $\theta_i$, arm $i$ is the unique $\epsilon$-good arm, so
\begin{align}
    M_\epsilon
    &=
    1.
\end{align}

By Lemma~\ref{lem:delta-lb-pair-depth}, every comparison between
$i$ and an arm $a\neq i$ has the same resolution depth, up to
universal constants.

In fact, for every bad arm $a\neq i$ and every third arm
$b\notin\{i,a\}$, we have
\begin{align}
    \mu_i(1)
    &>
    \mu_b(1)
    =
    \mu_a(1).
\end{align}
Thus the comparison $i>b$ is the eligible comparison appearing in
$\chi_{i,a;b}^{(\delta)}$, and hence
\begin{align}
    \chi_{i,a;b}^{(\delta)}
    &=
    \tau_{i,b}^{(\delta)}.
\end{align}
All comparisons $i>b$ have the same population prefix trajectory.
Therefore
\begin{align}
    \rho_{i,a}^{(\delta)}
    &=
    \Theta\!\left(
        \frac{\sigma^2}{\eta^2}
        \left[
            \log\!\left(
                \frac{eK}{\delta}
            \right)
            +
            \log\log\!\left(
                e^e+\frac{\sigma^2}{\eta^2}
            \right)
        \right]
    \right),
    \qquad a\neq i.
    \label{eq:delta-lb-hard-rho}
\end{align}

All $K-1$ bad arms therefore have the same ranking depth up to
universal constants. Since $M_\epsilon=1$,
\begin{align}
    H_{\mathrm{NS}}^{(\delta)}(\theta_i,\epsilon)
    &=
    \max_{1\le m\le K-1}
    (m+1)\rho_{i,[m]}^{(\delta)}
    \nonumber\\
    &=
    \Theta\!\left(
        K\frac{\sigma^2}{\eta^2}
        \left[
            \log\!\left(
                \frac{eK}{\delta}
            \right)
            +
            \log\log\!\left(
                e^e+\frac{\sigma^2}{\eta^2}
            \right)
        \right]
    \right),
\end{align}
as claimed.
\end{proof}

\begin{lemma}[Binary separation required for $\delta$-correctness]
\label{lem:delta-lb-binary-kl}
Let $\delta\in(0,1/4]$. If
\begin{align}
    p
    &\le
    \frac{1}{4},
    &
    q
    &\ge
    1-\delta,
\end{align}
then
\begin{align}
    \operatorname{kl}(p,q)
    &\ge
    \frac{1}{4}
    \log\!\left(
        \frac{1}{\delta}
    \right),
    \label{eq:delta-lb-binary-kl}
\end{align}
where $\operatorname{kl}$ denotes the binary relative entropy.
\end{lemma}

\begin{proof}
Since $q\ge1-\delta\ge3/4>p$, binary relative entropy is increasing
in its second argument, and hence
\begin{align}
    \operatorname{kl}(p,q)
    &\ge
    \operatorname{kl}(p,1-\delta).
\end{align}
Expanding,
\begin{align}
    \operatorname{kl}(p,1-\delta)
    &=
    (1-p)\log\!\left(
        \frac{1}{\delta}
    \right)
    -
    h(p)
    -
    p\log(1-\delta),
\end{align}
where $h(p)$ is the binary entropy. Since
$p\le1/4$, $h(p)\le\log2$, and
$-p\log(1-\delta)\ge0$,
\begin{align}
    \operatorname{kl}(p,1-\delta)
    &\ge
    \frac{3}{4}
    \log\!\left(
        \frac{1}{\delta}
    \right)
    -
    \log2.
\end{align}
Finally, $\delta\le1/4$ implies
$\log(1/\delta)\ge2\log2$, and therefore
\begin{align}
    \operatorname{kl}(p,q)
    &\ge
    \frac{1}{4}
    \log\!\left(
        \frac{1}{\delta}
    \right).
\end{align}
\end{proof}

\begin{lemma}[Finite-confidence information lower bound]
\label{lem:delta-lb-information}
For every possibly adaptive fixed-budget policy $\pi$, if
\begin{align}
    B
    &\le
    \frac{1}{8}
    K\frac{\sigma^2}{\eta^2}
    \log\!\left(
        \frac{1}{\delta}
    \right),
    \label{eq:delta-lb-information-budget}
\end{align}
then there exists an index $i\in[K]$ such that
\begin{align}
    \mathbb P_i^\pi
    \left(
        r_B>\epsilon
    \right)
    &>
    \delta.
    \label{eq:delta-lb-information-result}
\end{align}
Here $\mathbb P_i^\pi$ denotes the probability law of the complete
interaction transcript generated when policy $\pi$ is run on
$\theta_i$.
\end{lemma}

\begin{proof}
Suppose, toward a contradiction, that
\begin{align}
    \mathbb P_i^\pi
    \left(
        r_B>\epsilon
    \right)
    &\le
    \delta,
    \qquad
    \forall i\in[K].
    \label{eq:delta-lb-assume-correct}
\end{align}
By \eqref{eq:delta-lb-error-equivalence}, this implies
\begin{align}
    \mathbb P_i^\pi
    \left(
        \widehat a=i
    \right)
    &\ge
    1-\delta,
    \qquad
    \forall i\in[K].
    \label{eq:delta-lb-uniform-success}
\end{align}

Introduce the null instance $\theta_0$, under which every arm has
mean zero at every time. Let $\mathbb P_0^\pi$ denote its transcript
law, $\mathbb E_0^\pi$ the corresponding expectation, and $N_i$ the
number of observations obtained from arm $i$.

Since the policy uses at most $B$ observations,
\begin{align}
    \sum_{i=1}^K
    \mathbb E_0^\pi[N_i]
    &\le
    B.
    \label{eq:delta-lb-total-samples}
\end{align}
Also,
\begin{align}
    \sum_{i=1}^K
    \mathbb P_0^\pi(\widehat a=i)
    &=
    1.
    \label{eq:delta-lb-total-output}
\end{align}
Therefore there exists strictly fewer than $K/2$ arms where $E_0^\pi[N_i] \ge 2B/K$. Similarly there exists strictly fewer than $K/2$ arms where $\mathbb P_0^\pi(\widehat a=i) \ge 2/K$. Consequently, by pigeonhole principle, there exists an index $i^\star$ such that
\begin{align}
    \mathbb E_0^\pi[N_{i^\star}]
    &\le
    \frac{2B}{K},
    &
    \mathbb P_0^\pi(\widehat a=i^\star)
    &\le
    \frac{2}{K}.
    \label{eq:delta-lb-hard-index}
\end{align}
Fix this index for the remainder of the proof.

The null instance and $\theta_{i^\star}$ differ only in observations
from arm $i^\star$. The first observation from that arm has mean
shift $2\epsilon$, whereas every subsequent observation has mean
shift $\eta$. By the chain rule for KL divergence and the Gaussian
KL formula,
\begin{align}
    \mathrm{KL}
    \left(
        \mathbb P_0^\pi
        \,\Vert\,
        \mathbb P_{i^\star}^\pi
    \right)
    &=
    \frac{1}{2\sigma^2}
    \mathbb E_0^\pi
    \left[
        (2\epsilon)^2
        \mathbf 1\{N_{i^\star}\ge1\}
        +
        \eta^2(N_{i^\star}-1)_+
    \right]
    \nonumber\\
    &\le
    \frac{2\epsilon^2}{\sigma^2}
    +
    \frac{\eta^2}{2\sigma^2}
    \mathbb E_0^\pi[N_{i^\star}]
    \nonumber\\
    &\le
    \frac{2\epsilon^2}{\sigma^2}
    +
    \frac{B\eta^2}{K\sigma^2}.
    \label{eq:delta-lb-kl-upper}
\end{align}

Now consider the event
\begin{align}
    E
    &:=
    \{\widehat a=i^\star\}.
\end{align}
By \eqref{eq:delta-lb-hard-index} and
\eqref{eq:delta-lb-uniform-success},
\begin{align}
    \mathbb P_0^\pi(E)
    &\le
    \frac{2}{K}
    \le
    \frac{1}{4},
\\
    \mathbb P_{i^\star}^\pi(E)
    &\ge
    1-\delta.
\end{align}
The data-processing inequality for KL divergence and
Lemma~\ref{lem:delta-lb-binary-kl} therefore imply
\begin{align}
    \mathrm{KL}
    \left(
        \mathbb P_0^\pi
        \,\Vert\,
        \mathbb P_{i^\star}^\pi
    \right)
    &\ge
    \frac{1}{4}
    \log\!\left(
        \frac{1}{\delta}
    \right).
    \label{eq:delta-lb-kl-lower}
\end{align}

On the other hand,
$\epsilon\le\sigma/8$ implies
\begin{align}
    \frac{2\epsilon^2}{\sigma^2}
    &\le
    \frac{1}{32}.
\end{align}
Under \eqref{eq:delta-lb-information-budget},
\eqref{eq:delta-lb-kl-upper} gives
\begin{align}
    \mathrm{KL}
    \left(
        \mathbb P_0^\pi
        \,\Vert\,
        \mathbb P_{i^\star}^\pi
    \right)
    &\le
    \frac{1}{32}
    +
    \frac{1}{8}
    \log\!\left(
        \frac{1}{\delta}
    \right)
    \nonumber\\
    &<
    \frac{1}{4}
    \log\!\left(
        \frac{1}{\delta}
    \right),
    \label{eq:delta-lb-kl-contradiction}
\end{align}
where the final inequality follows from $\delta\le1/4$.
This contradicts \eqref{eq:delta-lb-kl-lower}.

Hence the policy cannot satisfy
\eqref{eq:delta-lb-assume-correct} on every member of the hard
family. Therefore there exists an $i$ satisfying
\eqref{eq:delta-lb-information-result}.
\end{proof}

\thmlb*
\begin{proof}
For the hard family above, define
\begin{align}
    F(\eta)
    &:=
    K\frac{\sigma^2}{\eta^2}
    \left[
        \log\!\left(
            \frac{eK}{\delta}
        \right)
        +
        \log\log\!\left(
            e^e+\frac{\sigma^2}{\eta^2}
        \right)
    \right].
    \label{eq:delta-lb-F}
\end{align}

The function $F(\eta)$ is continuous and strictly increases as
$\eta$ decreases, with
\begin{align}
    F(\eta)
    &\longrightarrow
    \infty
    \qquad
    \text{as }\eta\downarrow0.
\end{align}
The lower bound on $h$ in
\eqref{eq:delta-lb-h-range} therefore ensures that we may choose
some
\begin{align}
    0<\eta
    &\le
    2\epsilon
\end{align}
such that
\begin{align}
    F(\eta)
    &=
    \frac{h}{C_0},
    \label{eq:delta-lb-tune-eta}
\end{align}
where $C_0$ is a sufficiently large fixed universal constant.

By Lemma~\ref{lem:delta-lb-hard-complexity}, $C_0$ can be chosen so
that every member $\theta_i$ of this hard family satisfies
\begin{align}
    c_0h
    &\le
    H_{\mathrm{NS}}^{(\delta)}(\theta_i,\epsilon)
    \le
    h
    \label{eq:delta-lb-hard-comparable-h}
\end{align}
for a universal $c_0>0$.

It remains to show that the budget condition
\eqref{eq:delta-lb-main-budget} is small enough to invoke
Lemma~\ref{lem:delta-lb-information}. Let
\begin{align}
    x
    &:=
    \frac{\sigma^2}{\eta^2}.
\end{align}
Equation \eqref{eq:delta-lb-tune-eta} gives
\begin{align}
    \frac{h}{C_0K}
    &=
    x
    \left[
        \log\!\left(
            \frac{eK}{\delta}
        \right)
        +
        \log\log(e^e+x)
    \right].
    \label{eq:delta-lb-h-eta-relation}
\end{align}
In particular,
\begin{align}
    \frac{h}{K}
    &\ge
    x.
\end{align}
Hence
\begin{align}
    \log\!\left(
        \frac{eK}{\delta}
    \right)
    +
    \log\log\!\left(
        e^e+\frac{h}{K}
    \right)
    &\ge
    \log\!\left(
        \frac{eK}{\delta}
    \right)
    +
    \log\log(e^e+x).
    \label{eq:delta-lb-denominator-comparison}
\end{align}
Combining
\eqref{eq:delta-lb-h-eta-relation} and
\eqref{eq:delta-lb-denominator-comparison},
\begin{align}
    \frac{
        h
    }{
        \log(eK/\delta)
        +
        \log\log\!\left(
            e^e+\frac{h}{K}
        \right)
    }
    &\le
    C_0Kx
    \nonumber\\
    &=
    C_0
    K\frac{\sigma^2}{\eta^2}.
    \label{eq:delta-lb-convert-budget}
\end{align}
Therefore, by choosing the universal constant $c$ in
\eqref{eq:delta-lb-main-budget} small enough,
that budget condition implies
\begin{align}
    B
    &\le
    \frac{1}{8}
    K\frac{\sigma^2}{\eta^2}
    \log\!\left(
        \frac{1}{\delta}
    \right).
\end{align}
Lemma~\ref{lem:delta-lb-information} then guarantees that for at
least one member $\theta_i$ of this hard family,
\begin{align}
    \mathbb P_i^\pi
    \left(
        r_B>\epsilon
    \right)
    &>
    \delta.
\end{align}
By \eqref{eq:delta-lb-hard-comparable-h}, this instance also has
$H_{\mathrm{NS}}^{(\delta)}(\theta_i,\epsilon)$ of order $h$,
which proves the theorem.
\end{proof}

\section{Additional Simulation Results} \label{app:sim}
\paragraph{Functional form for rewards in Fig.\ref{fig:simulation-instances}. } Here, 
we describe the details for the reward trajectories and noise used in the simulation.
We use $K=8$ arms with streams of length $T=640$ and independent Gaussian
noise. Unless it is being varied, the noise standard deviation is
$\sigma=0.02$, the smallest terminal gap is $\Delta_{\min}=0.059$, and the
confidence input to \texttt{SignCount-SH} is $\delta=0.05$. We vary the
normalized budget over
\begin{align}
    B/K \in \{8,16,32,64,128,256\},
\end{align}
and, at $B/K=128$, vary
\begin{align}
    \sigma \in \{0.01,0.015,0.02,0.025,0.03,0.04\}.
\end{align}
The simulated mean trajectories are specified exactly as follows. Define six
regime vectors
\begin{align}
    \boldsymbol v^{(0)}&=(0.55,0.491,0.488,0.485,0.485,0.40,0.36,0.32),\\
    \boldsymbol v^{(1)}&=(0.51,0.496,0.501,0.506,0.6316666667,0.40,0.36,0.32),\\
    \boldsymbol v^{(2)}&=(0.468,0.545,0.542,0.539,0.4723333333,0.42,0.39,0.36),\\
    \boldsymbol v^{(3)}&=(0.5065,0.507,0.504,0.501,0.4080777778,0.42,0.39,0.36),\\
    \boldsymbol v^{(4)}&=(0.60,0.52,0.515,0.51,0.505,0.42,0.39,0.36),\\
    \boldsymbol v^{(5)}&=(0.45,0.54,0.62,0.50,0.48,0.43,0.40,0.37).
\end{align}
For integers $u<v$, let
\begin{align}
    c_{u,v}(s):=\frac12-\frac12
    \cos\!\left(\frac{\pi(s-u)}{v-u}\right),\qquad u\leq s\leq v,
\end{align}
and write
\begin{align}
\boldsymbol\mu(s)=
\begin{cases}
\boldsymbol v^{(0)}, & 1\leq s\leq32,\\
(1-c_{33,48}(s))\boldsymbol v^{(0)}+c_{33,48}(s)\boldsymbol v^{(1)},
    &33\leq s\leq48,\\
\boldsymbol v^{(1)}, &49\leq s\leq64,\\
(1-c_{65,80}(s))\boldsymbol v^{(1)}+c_{65,80}(s)\boldsymbol v^{(2)},
    &65\leq s\leq80,\\
\boldsymbol v^{(2)}, &81\leq s\leq128,\\
(1-c_{129,144}(s))\boldsymbol v^{(2)}+c_{129,144}(s)\boldsymbol v^{(3)},
    &129\leq s\leq144,\\
\boldsymbol v^{(3)}, &145\leq s\leq256,\\
(1-c_{257,288}(s))\boldsymbol v^{(3)}+c_{257,288}(s)\boldsymbol v^{(4)},
    &257\leq s\leq288,\\
\boldsymbol v^{(4)}, &289\leq s\leq512,\\
(1-c_{513,544}(s))\boldsymbol v^{(4)}+c_{513,544}(s)\boldsymbol v^{(5)},
    &513\leq s\leq544,\\
\boldsymbol v^{(5)}, &545\leq s\leq640.
\end{cases}
\label{eq:simulation-recurring-trajectory}
\end{align}
The observed reward of arm $i$ at time $s$
is
\begin{align}
    Y_{i,s} &= \mu_i(s)+\xi_{i,s},
    \qquad \xi_{i,s}\stackrel{\mathrm{i.i.d.}}{\sim}\mathcal N(0,\sigma^2).
\end{align}

The 4 target times considered in the experiment are $\{1, 49, 289, 545 \}$.

\paragraph{Regime orderings.}
Recall the different regimes shaded in Fig.\ref{fig:simulation-instances}. 
Away from the smooth transitions, the four qualitative portions of the
trajectory have the following arm orderings, from largest to smallest mean.
The regime 1 plateau has
$1\succ2\succ3\succ4\succ5\succ6\succ7\succ8$.  Within the
contender-dominated regime 2, the three successive plateaus have
$5\succ1\succ4\succ3\succ2\succ6\succ7\succ8$,
$2\succ3\succ4\succ5\succ1\succ6\succ7\succ8$, and the weaker reversal
$2\succ1\succ3\succ4\succ6\succ5\succ7\succ8$.  The sustained return of
arm 1 restores
$1\succ2\succ3\succ4\succ5\succ6\succ7\succ8$ in regime 3, whereas regime 4 
has $3\succ2\succ4\succ5\succ1\succ6\succ7\succ8$.  The cosine transitions
interpolate continuously between these plateau orderings.

Numerical values for the plot in Fig.\ref{fig:simulation-budget} are reported in 
Tables \ref{tab:simulation-identification-budget} and \ref{tab:simulation-regret-budget}.
\begin{table}[H]
\centering
\small
\caption{\emph{Average target-time best-arm identification probability 
against normalized budget at
    $\sigma=0.02, \: \delta=0.05$. Shaded bands are 95\% confidence intervals over $1{,}000$
    runs and $4$ target times.}}
\label{tab:simulation-identification-budget}
\resizebox{\linewidth}{!}{%
\begin{tabular}{lccccc}
\toprule
Method & $B/K=16$ & $B/K=32$ & $B/K=64$ & $B/K=128$ & $B/K=256$ \\
\midrule
\texttt{SignCount-SH}
& $\mathbf{1.0000}\,[1.0000,1.0000]$
& $0.9890\,[0.9858,0.9922]$
& $\mathbf{0.8128}\,[0.8060,0.8195]$
& $\mathbf{0.9570}\,[0.9512,0.9629]$
& $\mathbf{0.9715}\,[0.9666,0.9764]$ \\
Full-prefix SH
& $\mathbf{1.0000}\,[1.0000,1.0000]$
& $0.7580\,[0.7523,0.7637]$
& $0.5155\,[0.5118,0.5192]$
& $0.5000\,[0.5000,0.5000]$
& $0.2500\,[0.2500,0.2500]$ \\
Vanilla-SH
& $0.9998\,[0.9993,1.0000]$
& $0.7323\,[0.7283,0.7362]$
& $0.5330\,[0.5278,0.5382]$
& $0.4920\,[0.4893,0.4947]$
& $0.2500\,[0.2500,0.2500]$ \\
Successive Rejects
& $\mathbf{1.0000}\,[1.0000,1.0000]$
& $0.9995\,[0.9988,1.0000]$
& $0.5000\,[0.5000,0.5000]$
& $0.5000\,[0.5000,0.5000]$
& $0.2503\,[0.2498,0.2507]$ \\
Adjacent-BAI
& $\mathbf{1.0000}\,[1.0000,1.0000]$
& $\mathbf{1.0000}\,[1.0000,1.0000]$
& $0.7343\,[0.7274,0.7411]$
& $0.5000\,[0.5000,0.5000]$
& $0.5000\,[0.5000,0.5000]$ \\
P1-RAGE
& $0.4230\,[0.4076,0.4384]$
& $0.4558\,[0.4409,0.4706]$
& $0.4550\,[0.4418,0.4682]$
& $0.4668\,[0.4567,0.4768]$
& $0.4738\,[0.4627,0.4848]$ \\
\bottomrule
\end{tabular}%
}
\end{table}

\begin{table}[H]
\centering
\small
\caption{\emph{Mean
    target-time simple regret against normalized budget at
    $\sigma=0.02, \: \delta=0.05$. Shaded bands are 95\% confidence intervals over $1{,}000$
    runs and $4$ target times.}}
\label{tab:simulation-regret-budget}
\resizebox{\linewidth}{!}{%
\begin{tabular}{lccccc}
\toprule
Method & $B/K=16$ & $B/K=32$ & $B/K=64$ & $B/K=128$ & $B/K=256$ \\
\midrule
\texttt{SignCount-SH}
& $\mathbf{0.00000}\,[0.00000,0.00000]$
& $0.00072\,[0.00051,0.00092]$
& $\mathbf{0.01166}\,[0.01124,0.01208]$
& $\mathbf{0.00261}\,[0.00225,0.00296]$
& $\mathbf{0.00176}\,[0.00146,0.00206]$ \\
Full-prefix SH
& $\mathbf{0.00000}\,[0.00000,0.00000]$
& $0.02998\,[0.02937,0.03059]$
& $0.04731\,[0.04706,0.04755]$
& $0.04883\,[0.04880,0.04887]$
& $0.06864\,[0.06859,0.06869]$ \\
Vanilla-SH
& $0.00003\,[0.00000,0.00009]$
& $0.03317\,[0.03291,0.03344]$
& $0.04673\,[0.04639,0.04708]$
& $0.04963\,[0.04940,0.04987]$
& $0.06907\,[0.06903,0.06910]$ \\
Successive Rejects
& $\mathbf{0.00000}\,[0.00000,0.00000]$
& $0.00003\,[0.00000,0.00008]$
& $0.04938\,[0.04932,0.04943]$
& $0.04879\,[0.04875,0.04883]$
& $0.06990\,[0.06986,0.06994]$ \\
Adjacent-BAI
& $\mathbf{0.00000}\,[0.00000,0.00000]$
& $\mathbf{0.00000}\,[0.00000,0.00000]$
& $0.01949\,[0.01873,0.02025]$
& $0.04902\,[0.04895,0.04908]$
& $0.04867\,[0.04864,0.04870]$ \\
P1-RAGE
& $0.05851\,[0.05670,0.06032]$
& $0.05337\,[0.05181,0.05494]$
& $0.05273\,[0.05145,0.05402]$
& $0.05180\,[0.05095,0.05265]$
& $0.05137\,[0.05051,0.05222]$ \\
\bottomrule
\end{tabular}%
}
\end{table}

\paragraph{Ablation on noise level.}
\begin{figure}[t]
    \centering
    \includegraphics[width=\linewidth]{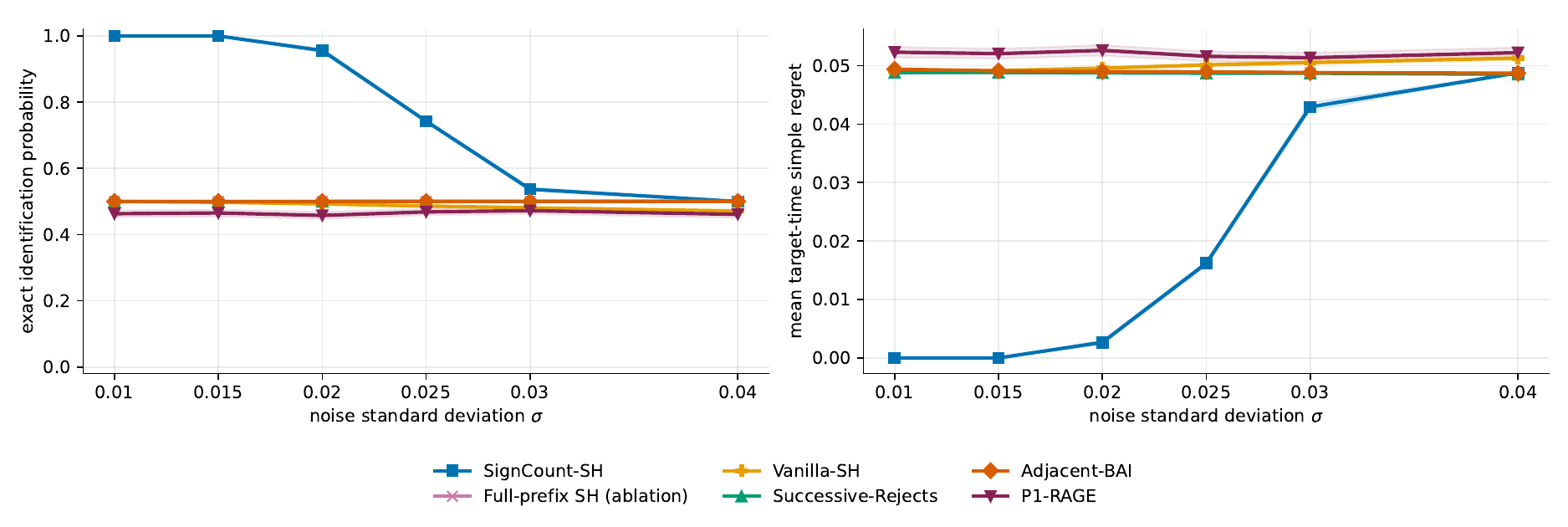}
    \caption{\emph{Exact best-arm identification probability (left) and mean simple
    regret (right) as the noise standard deviation $\sigma$ varies at
    $B/K=128$. Shaded bands
    are 95\% confidence intervals over 1000 runs and 4 target times.}}
    \label{fig:simulation-noise}
\end{figure}

We now investigate how the performance of different BAI methods deteriorate 
as a function of the noise level of the observed rewards. 
Fig. \ref{fig:simulation-noise} plots the performance metrics 
as a function of the noise level. We can see that the performance of 
\texttt{SignCount-SH} degrades with increasing noise level as expected.

\section{Variance-Adaptive Version of \texttt{SignCount-SH}}
\label{app:sign-bernstein}

In this section we specify how a Bersntein version of \texttt{SignCount-SH} can be defined.
For a fixed window $s$, let
\[
    X_{a,s,1},\ldots,X_{a,s,m_s}\in\{0,1\}
\]
be the pickup-zone indicators used to estimate the reward of arm
$a$. Define the sampled share of arm $a$ in window $s$ as
\[
    \widehat p_{a,s}
    :=
    \frac{1}{m_s}
    \sum_{u=1}^{m_s}X_{a,s,u}.
\]
This serves as the observation $Y_{a,s}$ in
Algorithm~\ref{alg:sign}, so that $\widehat\mu_a(k_i)$ and
$\widehat d_{a,b}(k_i)$ are computed exactly as in
Algorithm~\ref{alg:sign}. Writing $p_{a,s}:=\mathbb{E}[X_{a,s,u}]$,
independent Bernoulli sampling gives
$\operatorname{Var}(\widehat p_{a,s})=p_{a,s}(1-p_{a,s})/m_s$, and
$\widehat p_{a,s}(1-\widehat p_{a,s})/(m_s-1)$ is an unbiased
estimator of this variance.

At dyadic resolution $k_i=2^i$, $i=0,\ldots,j$ with
$j=\lfloor\log_2 n\rfloor$, we therefore estimate the variance of the
empirical prefix gap $\widehat d_{a,b}(k_i)$ by
\begin{align}
    \widehat V_{a,b}(k_i)
    =
    \frac{1}{k_i^2}
    \sum_{s=1}^{k_i}
    \left[
        \frac{\widehat p_{a,s}(1-\widehat p_{a,s})}{m_s-1}
        +
        \frac{\widehat p_{b,s}(1-\widehat p_{b,s})}{m_s-1}
    \right].
    \label{eq:taxi-bernstein-variance}
\end{align}
Writing $\lambda=\log\bigl(3K(j+1)/\delta\bigr)$, the test
$|\widehat d_{a,b}(k_i)|>2q_i(\delta)$ in Line~5 of
Algorithm~\ref{alg:sign} is replaced by
\begin{align}
    \left|\widehat d_{a,b}(k_i)\right|
    >
    r_{a,b}(k_i)
    :=
    \sqrt{2\widehat V_{a,b}(k_i)\lambda}
    +
    \frac{7\lambda}{3k_i\min_{s\le k_i}m_s},
    \label{eq:taxi-bernstein-threshold}
\end{align}
i.e., the pair votes only when Equation~\eqref{eq:taxi-bernstein-threshold} holds.
The first term of $r_{a,b}(k_i)$ is the variance-dependent Bernstein
term, and the second is the lower-order term; the factor
$\min_{s\le k_i}m_s$ arises from the largest weight of any individual
observation in the prefix.

For comparison, the Hoeffding version uses the original
\textsc{Multi-Resolution-Duel} rule (Algorithm~\ref{alg:sign}) with
$\sigma$ replaced by the conservative resolution-specific proxy
$\sigma_{k_i}=1/\bigl(2\sqrt{\min_{s\le k_i}m_s}\bigr)$ in $q_i(\delta)$.
The allocation, sign-count ranking, and tie-break are identical in the
two versions, so their difference isolates the comparison boundary.

\section{Final-pair sign-resolution depth}
\label{app:final-pair-history}

We inspect the depths selected by Algorithm \ref{alg:sign} to empiricially certify 
its adaptive selection of historical data. For this, we consider the last epoch 
where there are only two arms remaining. The largest historical stream will be 
observed for the two surviving arms in the final epoch.

We look at the depth selected by the sign-resolution test before 
resolving the comparison among the finalists. Let $d_B$ be the number 
of pulls accumulated by each
finalist under budget $B$, and let $\widehat k$ be the first dyadic
prefix at which algorithm stops and output a $W_{a,b}\neq 1/2$. We record
\begin{align}
U_B:=
 \begin{cases}
  \widehat k/d_B, & \ W_{a,b}\neq 1/2,\\
  1, & W_{a,b} = 1/2,
 \end{cases}
 \qquad
 Q_B:=\mathbf 1\{W_{a,b}\neq 1/2\}.
 \label{eq:final-pair-history-use}
\end{align}
Thus $U_B$ is the fraction of allocated finalist history indicated by the 
sign-resolution test. If the test never resolves, we assign $U_B=1$. 
The statistic $Q_B$ records 
how often the sign test resolves the final pair.

\begin{figure}[H]
    \centering
    \includegraphics[width=\linewidth]{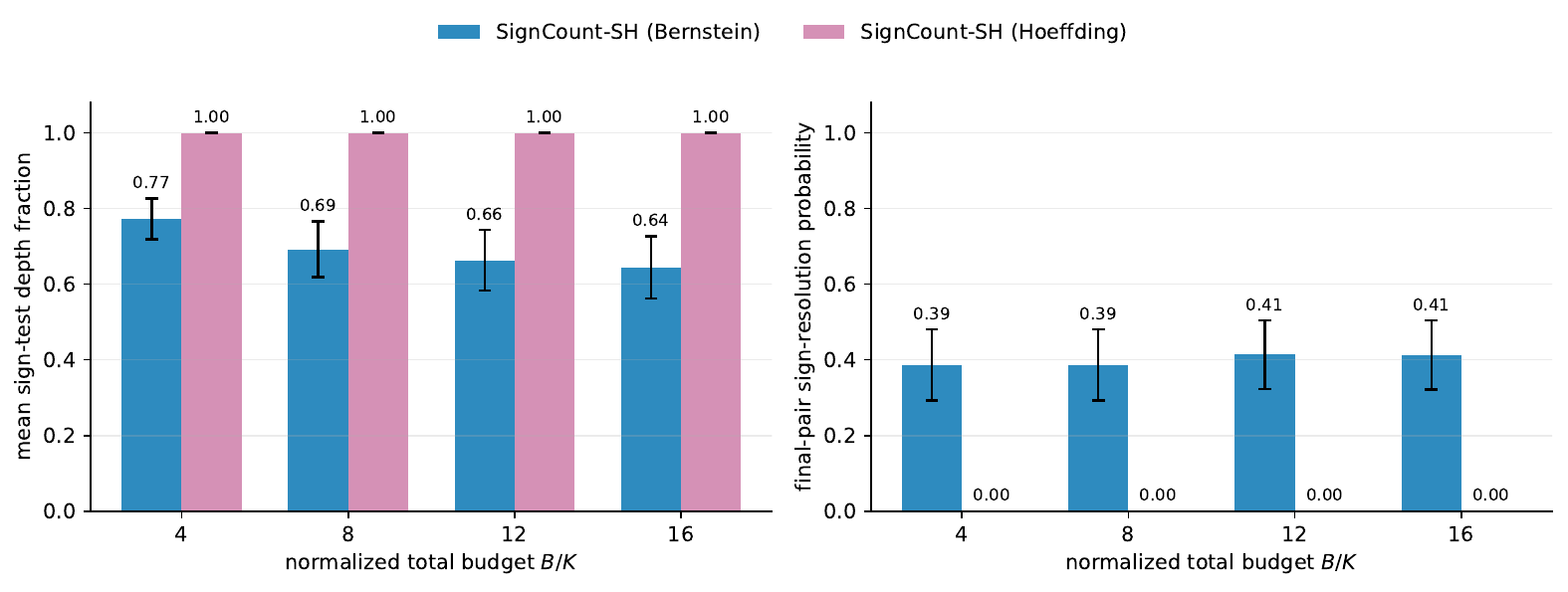}
    \caption{\emph{Final-pair sign-resolution depth in the NYC taxi experiment. The
    left panel reports $U_B$, the mean sign-test depth fraction: the first
    resolving prefix divided by the finalist's allocated depth, with an
    unresolved comparison assigned fraction one. The stage-local tie-breaking
    fallback is excluded. The right panel reports $Q_B$, the probability that
    the sign test itself resolves the last pair. Error bars are pointwise 95\%
    confidence intervals over 17 weekly averages.}}
    \label{fig:taxi-final-pair-history}
\end{figure}

\paragraph{NYC taxi experiment.}
For $B/K\in\{4,8,12,16\}$, the final-epoch allocations are respectively
$d_B\in\{6,12,18,24\}$.  Fig.\ref{fig:taxi-final-pair-history} displays the mean 
value of these statistics (the numbers in the plots describe the mean value). We 
find that Bernstein variant of Algorithm \ref{alg:sign} 
(\texttt{SignCount-SH (Bernstein)}) indeed adapts to 
non-stationarity by selecting relevant portion of the historical data when resolving 
signs. Further in about 40\% of the target slots, the sign test successfully fires 
leading to a value of $W \neq 1/2$. Hence the algorithm do not always resort back to 
tie breaking rules.

In contrast, the hoeffding version shows no adaptivity to historical data due to its 
conservatively large thresholds. Hence \texttt{SignCount-SH (Hoeffding)} simply falls 
back to Vanilla-SH via the tie-breaking rule.

\paragraph{Simulation experiment.}
We repeat the audit for the Hoeffding SignCount-SH method on the 
simulation instance at $\sigma=0.02$. 
\begin{figure}[H]
    \centering
    \includegraphics[width=\linewidth]{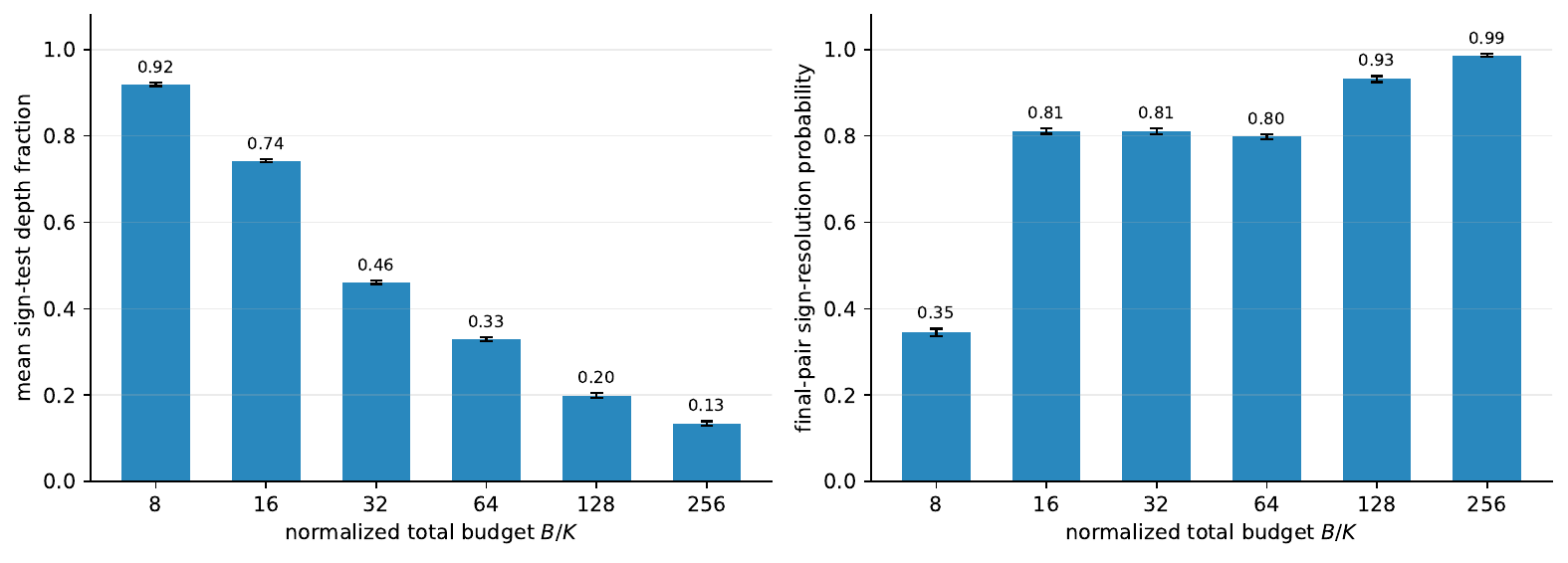}
    \caption{\emph{Final-pair sign-resolution depth for Hoeffding SignCount-SH on the
    gradual-crossing simulation at $\sigma=0.02$.  The Y axis are $U_B$
    (left) and $Q_B$ (right).  Error bars are pointwise 95\%
    intervals over 1,000 independent simulation replicates and 4 target times}}
    \label{fig:simulation-final-pair-history}
\end{figure}

Fig.\ref{fig:simulation-final-pair-history} 
demonstrates that the sign test increasingly resolves the final
comparison without consuming the full allocated history.
As $B/K$ increases from $8$ to $256$, the mean depth fraction
$U_B$ decreases from $0.919$ to $0.134$, while the resolution
probability $Q_B$ increases from $0.345$ to $0.987$.
Thus, the decline in $U_B$ is not caused by more abstentions:
the test resolves more frequently while using a smaller fraction
of the available history.
This behavior reflects adaptation across target times, with easier
target-indexed streams resolving at shallow scales and the more
difficult target-$1$ stream becoming resolvable only at larger
budgets.

\section{Additional Details and Results Continued from Section \ref{sec:nyc-taxi-results}}
\label{app:add}

In this section, we provide the omitted tables and figures from 
Section \ref{sec:nyc-taxi-results} due to space constraints.
We use a subsample size of $\min\{4000, N_s/2\}$ trips, 
where $N_s$ is the total number of trips available at a timeslot $s$, to compute the 
unbiased estimate of the rewards at that slot for a specific arm.

\begin{figure}[H]
    \centering
    \includegraphics[width=0.82\linewidth]{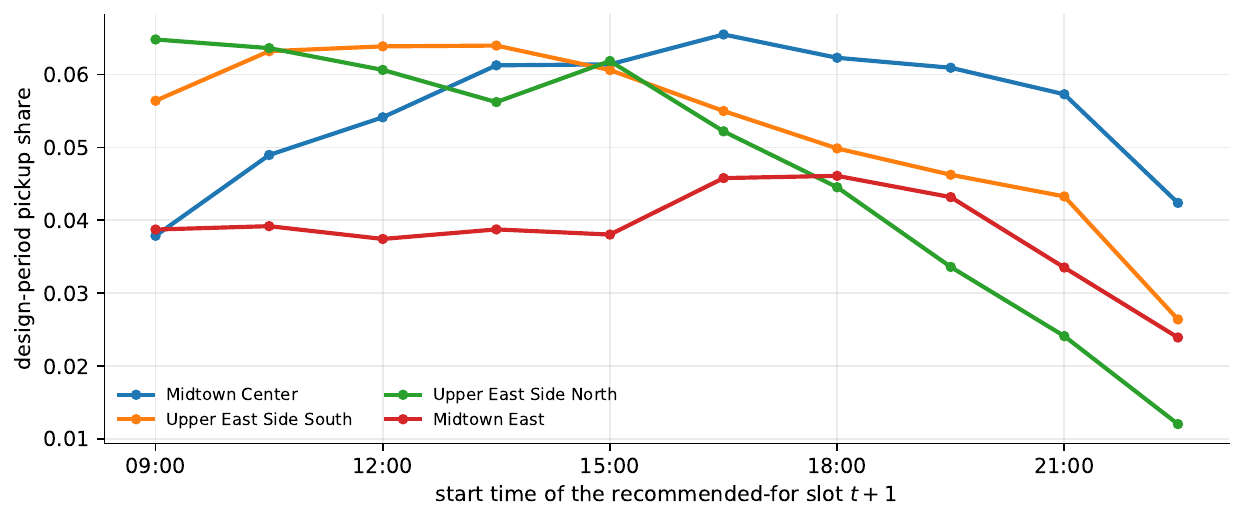}
    \caption{\emph{Probability of pickup across 90-minute timeslots. The probabilities
    show non-stationary behavior causing the best pickup zone to change across time.}}
    \label{fig:nyc-taxi-k4-instance}
\end{figure}

\begin{figure}[H]
    \centering
    \includegraphics[width=0.8\linewidth]{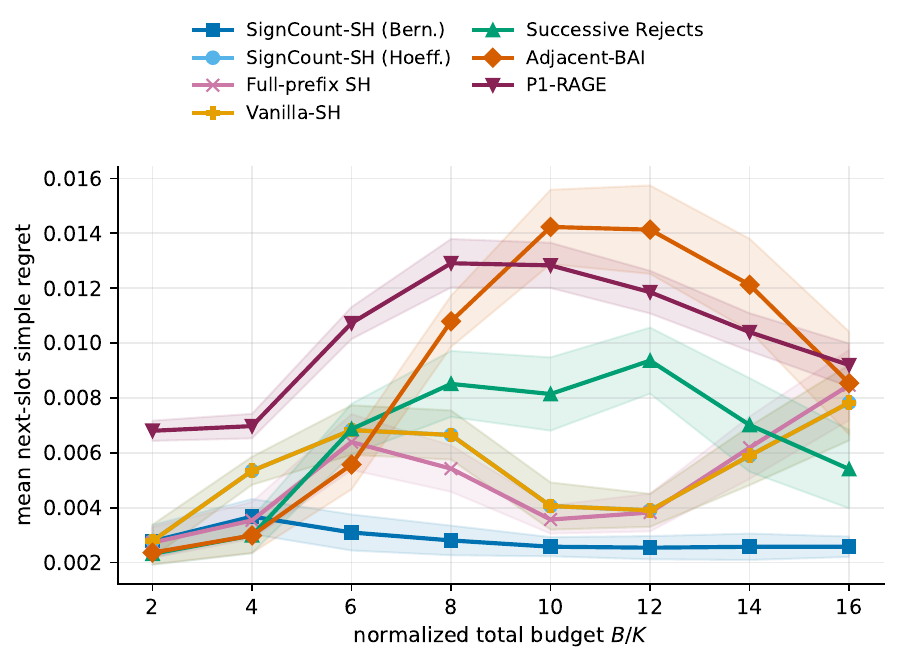}
    \caption{\emph{Average one-step regret for recommending best arm for the next time slot.
    Bands are 95\% confidence intervals.}}
    \label{fig:nyc-taxi-k4-test-regret}
\end{figure}

\begin{table}[H]
\caption{\emph{Mean one-step simple regret with 95\% 
confidence intervals.}}
\label{tab:nyc-taxi-regret}
\centering
\resizebox{\linewidth}{!}{%
\begin{tabular}{lccccc}
\toprule
Method & $B/K=2$ & $B/K=4$ & $B/K=6$ & $B/K=8$ & $B/K=16$ \\
\midrule
SignCount-SH (Bernstein)
& $0.00278\,[0.00219,0.00337]$ & $0.00383\,[0.00320,0.00445]$
& $\mathbf{0.00322\,[0.00254,0.00390]}$ & $\mathbf{0.00292\,[0.00235,0.00348]}$
& $\mathbf{0.00266\,[0.00227,0.00305]}$ \\
SignCount-SH (Hoeffding)
& $0.00279\,[0.00219,0.00338]$ & $0.00535\,[0.00483,0.00586]$
& $0.00683\,[0.00592,0.00773]$ & $0.00665\,[0.00576,0.00754]$
& $0.00783\,[0.00645,0.00920]$ \\
Full-prefix SH
& $0.00273\,[0.00217,0.00329]$ & $0.00354\,[0.00286,0.00421]$
& $0.00639\,[0.00537,0.00741]$ & $0.00542\,[0.00458,0.00627]$
& $0.00847\,[0.00719,0.00974]$ \\
Vanilla-SH
& $0.00279\,[0.00220,0.00338]$ & $0.00535\,[0.00483,0.00586]$
& $0.00683\,[0.00592,0.00773]$ & $0.00665\,[0.00576,0.00754]$
& $0.00783\,[0.00645,0.00920]$ \\
Successive Rejects
& $\mathbf{0.00232\,[0.00192,0.00272]}$ & $0.00299\,[0.00234,0.00364]$
& $0.00686\,[0.00594,0.00779]$ & $0.00851\,[0.00731,0.00971]$
& $0.00540\,[0.00398,0.00683]$ \\
Adjacent-BAI
& $0.00236\,[0.00194,0.00279]$ & $\mathbf{0.00299\,[0.00235,0.00363]}$
& $0.00557\,[0.00467,0.00648]$ & $0.01079\,[0.00986,0.01172]$
& $0.00854\,[0.00666,0.01041]$ \\
P1-RAGE
& $0.00680\,[0.00643,0.00717]$ & $0.00697\,[0.00653,0.00742]$
& $0.01073\,[0.01014,0.01131]$ & $0.01291\,[0.01202,0.01379]$
& $0.00920\,[0.00841,0.00998]$ \\
\bottomrule
\end{tabular}}
\end{table}

\section{Ablation on Sample Noise in NYC Taxi-Trip Dataset}
\label{app:sample-size}

\begin{figure}[H]
    \centering
    \includegraphics[width=\linewidth]{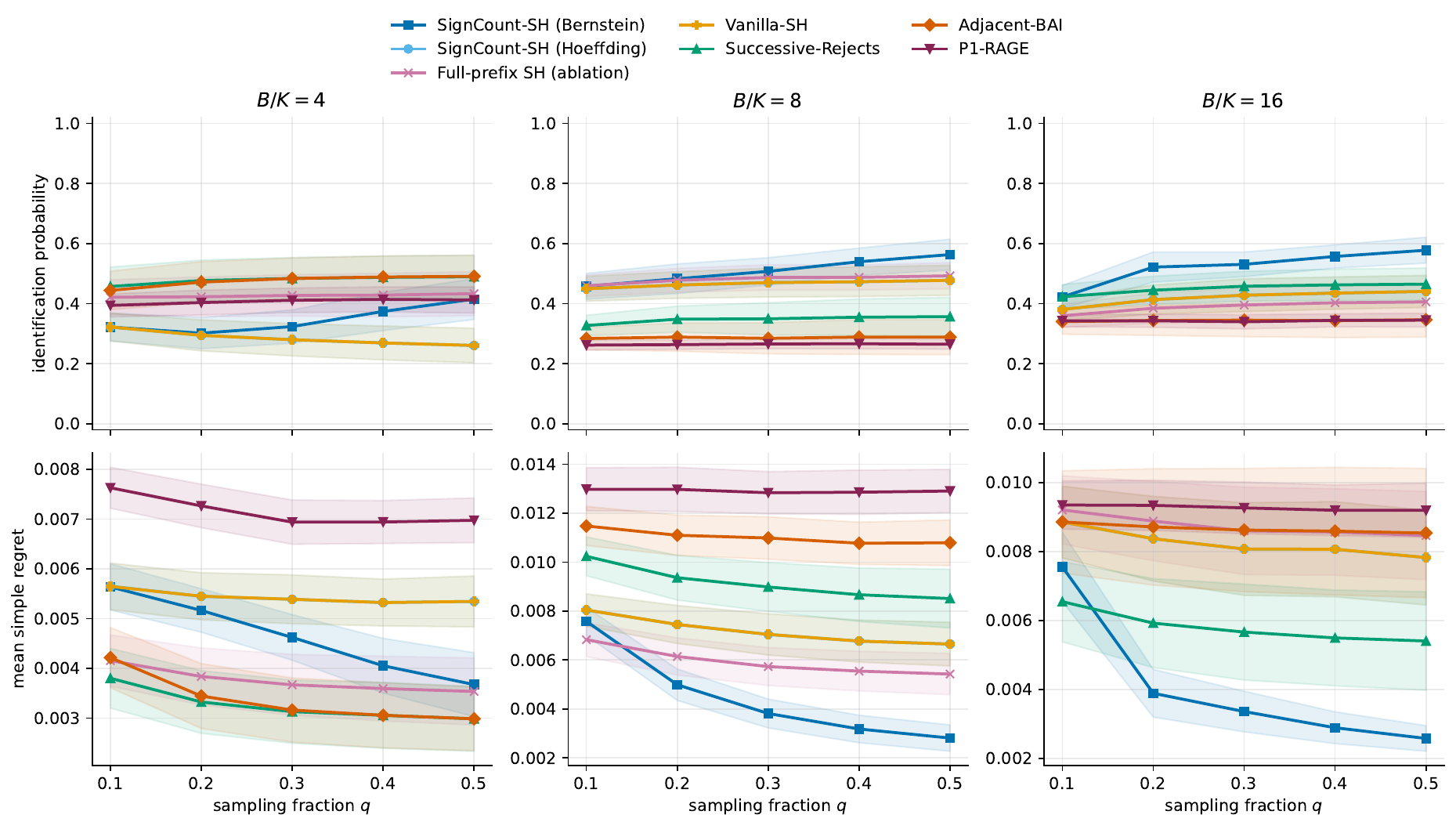}
    \caption{\emph{Mean probability of recommending best arm at next timeslot 
    (top) and simple
    regret (bottom) as the sampling fraction $q$ varies in
    $m_s(q)=\min\{4000,\lfloor qN_s\rfloor\}$. $m_s$ trips are used to construct 
    noisy reward observations that is revealed to BAI algorithms. Smaller 
    values of $q$ lead to 
    more noise in observations.}}
    \label{fig:nyc-taxi-batch-size}
\end{figure}

We use a subsample size of $\min\{4000, N_s/2\}$ trips, 
where $N_s$ is the total number of trips available at a timeslot $s$, to compute the 
unbiased estimate of the rewards at that slot for a specific arm. Reducing the 
sample size can increase the noise in the observed rewards making the identification 
task more challenging. Ablations by setting the sample size to 
$\min\{4000, qN_s\}$ for various sampling fractions $q$ is displayed in 
Fig.\ref{fig:nyc-taxi-batch-size}. Performance of all algorithms deteriorates with 
reduced sample size while \texttt{SignCount-SH (Bernstein)} exhibits a more graceful 
deterioration. 

\begin{table}[H]
\caption{Morning mean next-slot best arm identification probability under the
reward-query batch-size sweep with 95\% confidence intervals.}
\label{tab:nyc-taxi-batch-size-identification}
\centering
\resizebox{\linewidth}{!}{%
\begin{tabular}{llccccc}
\toprule
$B/K$ & Method & $q=0.10$ & $q=0.20$ & $q=0.30$ & $q=0.40$ & $q=0.50$ \\
\midrule
\multirow{7}{*}{$4$}
& SignCount-SH (Bernstein) & $0.322\,[0.275,0.369]$ & $0.302\,[0.250,0.354]$ & $0.324\,[0.268,0.379]$ & $0.374\,[0.310,0.438]$ & $0.415\,[0.347,0.483]$ \\
& SignCount-SH (Hoeffding) & $0.322\,[0.276,0.368]$ & $0.294\,[0.243,0.346]$ & $0.280\,[0.226,0.334]$ & $0.269\,[0.213,0.325]$ & $0.261\,[0.203,0.318]$ \\
& Full-prefix SH & $0.421\,[0.363,0.480]$ & $0.423\,[0.357,0.489]$ & $0.427\,[0.359,0.496]$ & $0.428\,[0.356,0.501]$ & $0.433\,[0.360,0.506]$ \\
& Vanilla-SH & $0.322\,[0.276,0.369]$ & $0.294\,[0.243,0.346]$ & $0.280\,[0.226,0.334]$ & $0.269\,[0.213,0.325]$ & $0.261\,[0.203,0.318]$ \\
& Successive Rejects & $\mathbf{0.457\,[0.393,0.522]}$ & $\mathbf{0.477\,[0.409,0.545]}$ & $\mathbf{0.484\,[0.414,0.553]}$ & $0.487\,[0.416,0.559]$ & $0.489\,[0.417,0.562]$ \\
& Adjacent-BAI & $0.444\,[0.380,0.508]$ & $0.472\,[0.403,0.540]$ & $0.484\,[0.415,0.552]$ & $\mathbf{0.489\,[0.419,0.559]}$ & $\mathbf{0.491\,[0.421,0.561]}$ \\
& P1-RAGE & $0.394\,[0.355,0.433]$ & $0.403\,[0.362,0.445]$ & $0.411\,[0.370,0.452]$ & $0.414\,[0.372,0.456]$ & $0.412\,[0.369,0.456]$ \\
\midrule
\multirow{7}{*}{$8$}
& SignCount-SH (Bernstein) & $0.458\,[0.415,0.501]$ & $\mathbf{0.483\,[0.433,0.532]}$ & $\mathbf{0.507\,[0.462,0.553]}$ & $\mathbf{0.539\,[0.494,0.585]}$ & $\mathbf{0.563\,[0.512,0.615]}$ \\
& SignCount-SH (Hoeffding) & $0.449\,[0.408,0.491]$ & $0.462\,[0.418,0.506]$ & $0.470\,[0.422,0.518]$ & $0.473\,[0.423,0.522]$ & $0.478\,[0.428,0.528]$ \\
& Full-prefix SH & $\mathbf{0.460\,[0.424,0.495]}$ & $0.478\,[0.438,0.517]$ & $0.487\,[0.445,0.529]$ & $0.487\,[0.445,0.529]$ & $0.493\,[0.449,0.536]$ \\
& Vanilla-SH & $0.450\,[0.408,0.491]$ & $0.462\,[0.418,0.506]$ & $0.470\,[0.422,0.518]$ & $0.473\,[0.423,0.522]$ & $0.478\,[0.428,0.528]$ \\
& Successive Rejects & $0.327\,[0.293,0.361]$ & $0.348\,[0.304,0.392]$ & $0.349\,[0.296,0.403]$ & $0.355\,[0.294,0.415]$ & $0.357\,[0.292,0.421]$ \\
& Adjacent-BAI & $0.284\,[0.247,0.321]$ & $0.289\,[0.241,0.336]$ & $0.284\,[0.233,0.336]$ & $0.289\,[0.231,0.347]$ & $0.288\,[0.230,0.346]$ \\
& P1-RAGE & $0.262\,[0.245,0.279]$ & $0.263\,[0.248,0.279]$ & $0.266\,[0.249,0.282]$ & $0.266\,[0.249,0.283]$ & $0.265\,[0.248,0.281]$ \\
\midrule
\multirow{7}{*}{$16$}
& SignCount-SH (Bernstein) & $0.422\,[0.384,0.460]$ & $\mathbf{0.522\,[0.471,0.572]}$ & $\mathbf{0.531\,[0.490,0.572]}$ & $\mathbf{0.557\,[0.518,0.596]}$ & $\mathbf{0.578\,[0.535,0.621]}$ \\
& SignCount-SH (Hoeffding) & $0.380\,[0.343,0.418]$ & $0.413\,[0.365,0.462]$ & $0.428\,[0.373,0.483]$ & $0.435\,[0.381,0.489]$ & $0.441\,[0.387,0.494]$ \\
& Full-prefix SH & $0.359\,[0.320,0.398]$ & $0.385\,[0.334,0.435]$ & $0.395\,[0.339,0.452]$ & $0.403\,[0.345,0.460]$ & $0.406\,[0.347,0.465]$ \\
& Vanilla-SH & $0.380\,[0.343,0.418]$ & $0.413\,[0.365,0.462]$ & $0.428\,[0.373,0.483]$ & $0.435\,[0.381,0.489]$ & $0.441\,[0.387,0.494]$ \\
& Successive Rejects & $\mathbf{0.423\,[0.383,0.464]}$ & $0.445\,[0.398,0.491]$ & $0.458\,[0.408,0.508]$ & $0.462\,[0.410,0.515]$ & $0.465\,[0.411,0.519]$ \\
& Adjacent-BAI & $0.340\,[0.298,0.383]$ & $0.344\,[0.294,0.394]$ & $0.345\,[0.290,0.400]$ & $0.343\,[0.287,0.400]$ & $0.346\,[0.288,0.404]$ \\
& P1-RAGE & $0.343\,[0.323,0.363]$ & $0.343\,[0.321,0.365]$ & $0.339\,[0.316,0.363]$ & $0.344\,[0.322,0.366]$ & $0.345\,[0.322,0.368]$ \\
\bottomrule
\end{tabular}}
\end{table}

\begin{table}[H]
\caption{Morning mean next-slot simple regret under the
reward-query batch-size sweep with 95\% confidence intervals.}
\label{tab:nyc-taxi-batch-size-regret}
\centering
\resizebox{\linewidth}{!}{%
\begin{tabular}{llccccc}
\toprule
$B/K$ & Method & $q=0.10$ & $q=0.20$ & $q=0.30$ & $q=0.40$ & $q=0.50$ \\
\midrule
\multirow{7}{*}{$4$}
& SignCount-SH (Bernstein) & $0.00564\,[0.00517,0.00610]$ & $0.00516\,[0.00473,0.00560]$ & $0.00462\,[0.00416,0.00508]$ & $0.00405\,[0.00350,0.00460]$ & $0.00368\,[0.00303,0.00432]$ \\
& SignCount-SH (Hoeffding) & $0.00565\,[0.00518,0.00612]$ & $0.00545\,[0.00497,0.00592]$ & $0.00539\,[0.00490,0.00588]$ & $0.00532\,[0.00485,0.00579]$ & $0.00535\,[0.00483,0.00586]$ \\
& Full-prefix SH & $0.00416\,[0.00364,0.00467]$ & $0.00384\,[0.00327,0.00441]$ & $0.00367\,[0.00306,0.00428]$ & $0.00360\,[0.00295,0.00425]$ & $0.00354\,[0.00286,0.00421]$ \\
& Vanilla-SH & $0.00565\,[0.00518,0.00611]$ & $0.00545\,[0.00498,0.00592]$ & $0.00539\,[0.00490,0.00588]$ & $0.00532\,[0.00485,0.00579]$ & $0.00535\,[0.00483,0.00586]$ \\
& Successive Rejects & $\mathbf{0.00380\,[0.00320,0.00440]}$ & $\mathbf{0.00333\,[0.00270,0.00396]}$ & $\mathbf{0.00313\,[0.00250,0.00377]}$ & $\mathbf{0.00306\,[0.00240,0.00372]}$ & $0.00299\,[0.00234,0.00364]$ \\
& Adjacent-BAI & $0.00422\,[0.00361,0.00482]$ & $0.00345\,[0.00279,0.00410]$ & $0.00316\,[0.00252,0.00381]$ & $0.00306\,[0.00240,0.00371]$ & $\mathbf{0.00299\,[0.00235,0.00363]}$ \\
& P1-RAGE & $0.00763\,[0.00722,0.00804]$ & $0.00726\,[0.00682,0.00770]$ & $0.00694\,[0.00649,0.00738]$ & $0.00694\,[0.00651,0.00737]$ & $0.00697\,[0.00653,0.00742]$ \\
\midrule
\multirow{7}{*}{$8$}
& SignCount-SH (Bernstein) & $0.00758\,[0.00700,0.00816]$ & $\mathbf{0.00499\,[0.00434,0.00563]}$ & $\mathbf{0.00381\,[0.00322,0.00440]}$ & $\mathbf{0.00318\,[0.00261,0.00374]}$ & $\mathbf{0.00281\,[0.00227,0.00335]}$ \\
& SignCount-SH (Hoeffding) & $0.00804\,[0.00738,0.00870]$ & $0.00745\,[0.00667,0.00823]$ & $0.00704\,[0.00620,0.00789]$ & $0.00677\,[0.00591,0.00763]$ & $0.00665\,[0.00576,0.00754]$ \\
& Full-prefix SH & $\mathbf{0.00683\,[0.00614,0.00752]}$ & $0.00614\,[0.00538,0.00690]$ & $0.00573\,[0.00495,0.00650]$ & $0.00554\,[0.00473,0.00636]$ & $0.00542\,[0.00458,0.00627]$ \\
& Vanilla-SH & $0.00804\,[0.00738,0.00870]$ & $0.00745\,[0.00667,0.00823]$ & $0.00704\,[0.00620,0.00789]$ & $0.00677\,[0.00591,0.00763]$ & $0.00665\,[0.00576,0.00754]$ \\
& Successive Rejects & $0.01024\,[0.00944,0.01103]$ & $0.00936\,[0.00845,0.01028]$ & $0.00898\,[0.00798,0.00998]$ & $0.00867\,[0.00757,0.00976]$ & $0.00851\,[0.00731,0.00971]$ \\
& Adjacent-BAI & $0.01148\,[0.01068,0.01228]$ & $0.01110\,[0.01027,0.01192]$ & $0.01099\,[0.01012,0.01185]$ & $0.01077\,[0.00991,0.01164]$ & $0.01079\,[0.00986,0.01172]$ \\
& P1-RAGE & $0.01298\,[0.01210,0.01386]$ & $0.01298\,[0.01208,0.01388]$ & $0.01284\,[0.01197,0.01370]$ & $0.01286\,[0.01196,0.01376]$ & $0.01291\,[0.01202,0.01379]$ \\
\midrule
\multirow{7}{*}{$16$}
& SignCount-SH (Bernstein) & $0.00756\,[0.00655,0.00856]$ & $\mathbf{0.00389\,[0.00320,0.00458]}$ & $\mathbf{0.00336\,[0.00277,0.00395]}$ & $\mathbf{0.00289\,[0.00242,0.00335]}$ & $\mathbf{0.00258\,[0.00220,0.00295]}$ \\
& SignCount-SH (Hoeffding) & $0.00886\,[0.00782,0.00990]$ & $0.00837\,[0.00714,0.00960]$ & $0.00807\,[0.00673,0.00942]$ & $0.00807\,[0.00669,0.00945]$ & $0.00783\,[0.00645,0.00920]$ \\
& Full-prefix SH & $0.00921\,[0.00822,0.01020]$ & $0.00889\,[0.00773,0.01004]$ & $0.00860\,[0.00733,0.00987]$ & $0.00857\,[0.00731,0.00982]$ & $0.00847\,[0.00719,0.00974]$ \\
& Vanilla-SH & $0.00886\,[0.00782,0.00990]$ & $0.00837\,[0.00714,0.00960]$ & $0.00807\,[0.00673,0.00942]$ & $0.00807\,[0.00669,0.00945]$ & $0.00783\,[0.00645,0.00920]$ \\
& Successive Rejects & $\mathbf{0.00655\,[0.00538,0.00771]}$ & $0.00592\,[0.00463,0.00721]$ & $0.00566\,[0.00427,0.00706]$ & $0.00549\,[0.00410,0.00688]$ & $0.00540\,[0.00398,0.00683]$ \\
& Adjacent-BAI & $0.00886\,[0.00737,0.01035]$ & $0.00871\,[0.00703,0.01040]$ & $0.00862\,[0.00684,0.01041]$ & $0.00859\,[0.00674,0.01045]$ & $0.00854\,[0.00666,0.01041]$ \\
& P1-RAGE & $0.00935\,[0.00865,0.01005]$ & $0.00934\,[0.00861,0.01007]$ & $0.00927\,[0.00852,0.01002]$ & $0.00920\,[0.00846,0.00993]$ & $0.00920\,[0.00841,0.00998]$ \\
\bottomrule
\end{tabular}}
\end{table}

\section{Ablation on Non-Stationarity in NYC Taxi-Trip Dataset}
\label{app:ns-ablation}

We repeat the complete real-world evaluation on a shifted afternoon block.
The recommended-for slots begin at 14:00, 15:30, and 17:00, and the
corresponding decision slots begin at 12:30, 14:00, and 15:30. 
We find that the full-population leader in
decision slot $t$ remains a population leader in slot $t+1$ in $63.1\%$ of the 
afternoon tasks, compared with $65.9\%$ of the morning tasks. 
The average gap between a next-slot best arm and its strongest runner-up is $0.0107$ in the
morning and $0.0050$ in the afternoon. Thus both of these effects contribute to 
afternoon setting being more challenging than morning setting.

We report analogous results as in Section \ref{sec:nyc-taxi-results}. Though at 
budgets $B/K=6,8,16$, our proposed methods perform better, their relative 
advantage over stationary baselines are reduced due to the more challenging 
environment.

\begin{figure}[H]
    \centering
    \includegraphics[width=\linewidth]{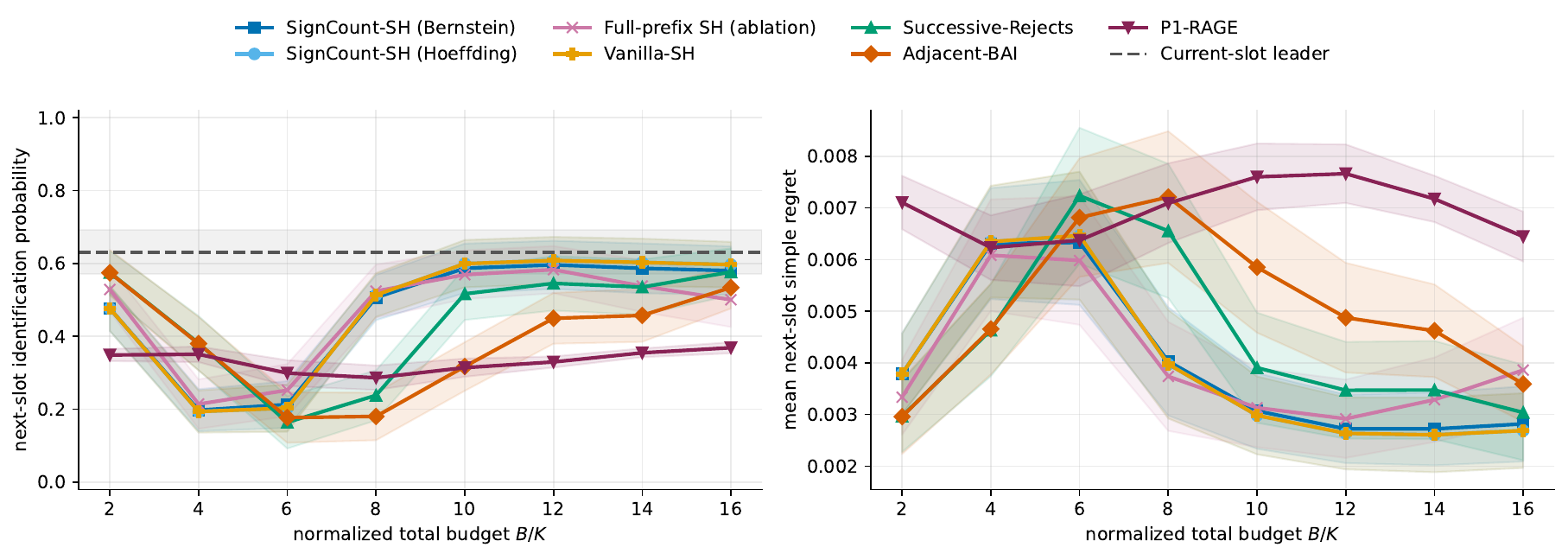}
    \caption{\emph{Afternoon timespan mean next-slot best arm identification
    probability (left) and mwan simple regret (right). Bands are 
    95\% confidence intervals.}}
    \label{fig:nyc-taxi-afternoon}
\end{figure}

\begin{table}[H]
\caption{\emph{Afternoon next-slot best arm identification probability with 
95\% confidence intervals.}}
\label{tab:nyc-taxi-afternoon-identification}
\centering
\resizebox{\linewidth}{!}{%
\begin{tabular}{lccccc}
\toprule
Method & $B/K=2$ & $B/K=4$ & $B/K=6$ & $B/K=8$ & $B/K=16$ \\
\midrule
SignCount-SH (Bernstein)
& $0.477\,[0.415,0.538]$ & $0.197\,[0.139,0.254]$
& $\mathbf{0.213\,[0.149,0.277]}$ & $0.508\,[0.446,0.570]$
& $0.582\,[0.515,0.648]$ \\
SignCount-SH (Hoeffding)
& $0.477\,[0.415,0.538]$ & $0.194\,[0.136,0.251]$
& $0.203\,[0.139,0.268]$ & $\mathbf{0.514\,[0.453,0.574]}$
& $\mathbf{0.597\,[0.534,0.660]}$ \\
Full-prefix SH
& $0.529\,[0.468,0.590]$ & $0.214\,[0.146,0.282]$
& $\mathbf{0.252\,[0.181,0.324]}$ & $\mathbf{0.524\,[0.452,0.597]}$
& $0.501\,[0.426,0.575]$ \\
Vanilla-SH
& $0.477\,[0.415,0.538]$ & $0.194\,[0.136,0.252]$
& $0.203\,[0.139,0.268]$ & $\mathbf{0.514\,[0.453,0.574]}$
& $\mathbf{0.597\,[0.534,0.660]}$ \\
Successive Rejects
& $\mathbf{0.575\,[0.515,0.635]}$ & $\mathbf{0.382\,[0.307,0.456]}$
& $0.164\,[0.092,0.236]$ & $0.238\,[0.170,0.307]$
& $0.577\,[0.512,0.641]$ \\
Adjacent-BAI (MAB)
& $0.575\,[0.512,0.637]$ & $0.380\,[0.307,0.454]$
& $0.177\,[0.108,0.246]$ & $0.180\,[0.115,0.246]$
& $0.534\,[0.477,0.592]$ \\
P1-RAGE
& $0.349\,[0.332,0.366]$ & $0.351\,[0.330,0.372]$
& $0.299\,[0.264,0.335]$ & $0.287\,[0.253,0.320]$
& $0.369\,[0.354,0.384]$ \\
\bottomrule
\end{tabular}}
\end{table}

\begin{table}[H]
\caption{\emph{Afternoon mean next-slot simple regret with 95\%
confidence intervals.}}
\label{tab:nyc-taxi-afternoon-regret}
\centering
\resizebox{\linewidth}{!}{%
\begin{tabular}{lccccc}
\toprule
Method & $B/K=2$ & $B/K=4$ & $B/K=6$ & $B/K=8$ & $B/K=16$ \\
\midrule
SignCount-SH (Bernstein)
& $0.00379\,[0.00300,0.00457]$ & $0.00632\,[0.00524,0.00740]$
& $\mathbf{0.00633\,[0.00513,0.00754]}$ & $0.00402\,[0.00297,0.00507]$
& $0.00281\,[0.00208,0.00355]$ \\
SignCount-SH (Hoeffding)
& $0.00379\,[0.00301,0.00457]$ & $0.00635\,[0.00526,0.00743]$
& $0.00646\,[0.00522,0.00770]$ & $\mathbf{0.00397\,[0.00292,0.00502]}$
& $\mathbf{0.00269\,[0.00197,0.00341]}$ \\
Full-prefix SH
& $0.00334\,[0.00261,0.00406]$ & $0.00608\,[0.00500,0.00717]$
& $\mathbf{0.00598\,[0.00474,0.00723]}$ & $\mathbf{0.00374\,[0.00268,0.00479]}$
& $0.00386\,[0.00285,0.00487]$ \\
Vanilla-SH
& $0.00379\,[0.00300,0.00457]$ & $0.00635\,[0.00526,0.00743]$
& $0.00647\,[0.00523,0.00770]$ & $0.00397\,[0.00292,0.00502]$
& $\mathbf{0.00269\,[0.00197,0.00341]}$ \\
Successive Rejects
& $0.00297\,[0.00227,0.00366]$ & $\mathbf{0.00463\,[0.00374,0.00553]}$
& $0.00724\,[0.00592,0.00855]$ & $0.00656\,[0.00526,0.00786]$
& $0.00304\,[0.00211,0.00396]$ \\
Adjacent-BAI (MAB)
& $\mathbf{0.00296\,[0.00223,0.00368]}$ & $0.00466\,[0.00377,0.00554]$
& $0.00681\,[0.00566,0.00796]$ & $0.00721\,[0.00593,0.00849]$
& $0.00359\,[0.00286,0.00432]$ \\
P1-RAGE
& $0.00711\,[0.00659,0.00762]$ & $0.00623\,[0.00561,0.00686]$
& $0.00637\,[0.00548,0.00727]$ & $0.00709\,[0.00632,0.00786]$
& $0.00645\,[0.00596,0.00693]$ \\
\bottomrule
\end{tabular}}
\end{table}

\section{Target-Time BAI on the NYC Taxi Dataset} \label{app:current}

\paragraph{Motivation and leakage-safe protocol.}
The main real-data experiment evaluates a practically motivated recommendation
for slot $t+1$. That metric necessarily combines two sources of error: whether
the algorithm identifies the best arm from observations available at $t$, and
whether the arm ordering changes between $t$ and $t+1$. To isolate the first
component, we repeat the experiment as target-time BAI: the algorithm observes
the same 24-slot reverse-chronological history ending at $t$, recommends an arm
for $t$, and is evaluated against the arm ordering in $t$ itself.

Because the target slot is now also observable to the algorithm, we reinstate
the deterministic trip-level split constructed before any experiment. Each
trip is assigned, independently of its pickup zone, to either an observation
pool or a held-out truth pool. All reward queries use only the observation
pool, whereas correctness and regret use only the disjoint truth pool.

The observation pool contains approximately one half of the trips in each
slot. If its size in historical slot $s$ is $N_s^{\mathrm{obs}}$, a reward
query uses $m_s^{\mathrm{obs}} \min\{4000,N_s^{\mathrm{obs}}\}$ 
sampled trips. This approximately matches the effective
$\min\{4000,\lfloor N_s/2\rfloor\}$ query size in the forecast experiment,
while making observation and evaluation samples exactly disjoint. A query
still costs one budget unit irrespective of $m_s^{\mathrm{obs}}$.

We retain the same four design-selected zones, budgets, algorithms and timespans as in 
Section \ref{sec:experiments}. The figures and tables below indicate that \texttt{SignCount-SH (Bernstein)} 
performs favorably across many budgets in the morning timespan. However, in the afternoon timespan where the 
inter-arm gaps are more challenging, \texttt{SignCount-SH (Bernstein)} falls back to the 
performance of Vanilla-SH owing to the tie-breaks.

\begin{figure}[H]
    \centering
    \includegraphics[width=\linewidth]{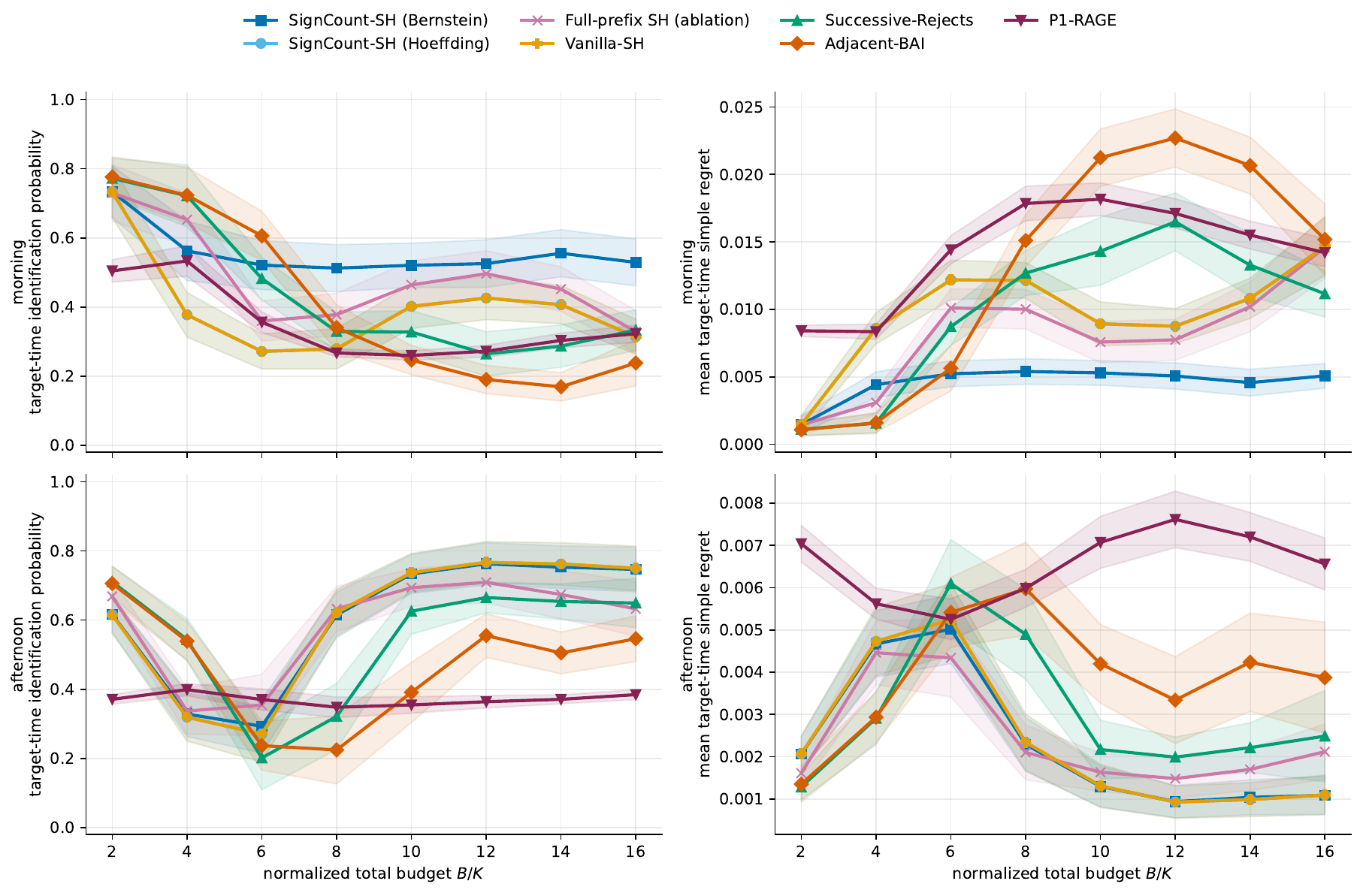}
    \caption{\emph{Mean Target-time best-arm identification probability (left) and mean
    simple regret (right) for the morning (top) and afternoon (bottom) spans.
    Algorithms use only the observation-pool histories ending at $t$ and are
    scored against the disjoint truth pool in $t$. Bands are 
    95\% confidence intervals.}}
    \label{fig:nyc-target-time-budget}
\end{figure}

\begin{table}[H]
\caption{\emph{Morning mean target-time best-arm identification probability with 95\% confidence intervals.}}
\label{tab:nyc-target-morning-identification}
\centering
\resizebox{\linewidth}{!}{%
\begin{tabular}{lccccc}
\toprule
Method & $B/K=2$ & $B/K=4$ & $B/K=6$ & $B/K=8$ & $B/K=16$ \\
\midrule
SignCount-SH (Bernstein) & $0.733\,[0.659,0.808]$ & $0.562\,[0.477,0.648]$ & $0.521\,[0.450,0.592]$ & $\mathbf{0.513\,[0.445,0.581]}$ & $\mathbf{0.529\,[0.461,0.597]}$ \\
SignCount-SH (Hoeffding) & $0.733\,[0.659,0.808]$ & $0.377\,[0.313,0.442]$ & $0.272\,[0.221,0.322]$ & $0.279\,[0.221,0.337]$ & $0.314\,[0.264,0.365]$ \\
Full-prefix SH & $0.730\,[0.648,0.811]$ & $0.653\,[0.577,0.729]$ & $0.360\,[0.302,0.417]$ & $0.378\,[0.316,0.440]$ & $0.329\,[0.267,0.390]$ \\
Vanilla-SH & $0.733\,[0.659,0.808]$ & $0.377\,[0.313,0.442]$ & $0.272\,[0.221,0.322]$ & $0.279\,[0.221,0.337]$ & $0.314\,[0.264,0.365]$ \\
Successive-Rejects & $0.772\,[0.714,0.830]$ & $0.722\,[0.632,0.811]$ & $0.482\,[0.421,0.544]$ & $0.329\,[0.273,0.385]$ & $0.333\,[0.275,0.392]$ \\
Adjacent-BAI & $\mathbf{0.776\,[0.718,0.834]}$ & $\mathbf{0.723\,[0.642,0.804]}$ & $\mathbf{0.606\,[0.535,0.677]}$ & $0.340\,[0.274,0.406]$ & $0.238\,[0.172,0.305]$ \\
P1-RAGE & $0.504\,[0.472,0.537]$ & $0.533\,[0.489,0.577]$ & $0.356\,[0.327,0.386]$ & $0.267\,[0.256,0.278]$ & $0.323\,[0.298,0.348]$ \\
\bottomrule
\end{tabular}}
\end{table}

\begin{table}[H]
\caption{\emph{Morning target-time mean simple regret with 95\% confidence intervals.}}
\label{tab:nyc-target-morning-regret}
\centering
\resizebox{\linewidth}{!}{%
\begin{tabular}{lccccc}
\toprule
Method & $B/K=2$ & $B/K=4$ & $B/K=6$ & $B/K=8$ & $B/K=16$ \\
\midrule
SignCount-SH (Bernstein) & $0.00145\,[0.00077,0.00213]$ & $0.00442\,[0.00347,0.00537]$ & $\mathbf{0.00523\,[0.00426,0.00619]}$ & $\mathbf{0.00540\,[0.00445,0.00634]}$ & $\mathbf{0.00507\,[0.00415,0.00599]}$ \\
SignCount-SH (Hoeffding) & $0.00145\,[0.00077,0.00213]$ & $0.00860\,[0.00745,0.00975]$ & $0.01219\,[0.01073,0.01364]$ & $0.01215\,[0.01083,0.01347]$ & $0.01467\,[0.01251,0.01682]$ \\
Full-prefix SH & $0.00144\,[0.00079,0.00209]$ & $0.00308\,[0.00217,0.00399]$ & $0.01010\,[0.00868,0.01153]$ & $0.01001\,[0.00854,0.01148]$ & $0.01460\,[0.01230,0.01690]$ \\
Vanilla-SH & $0.00145\,[0.00077,0.00213]$ & $0.00860\,[0.00745,0.00975]$ & $0.01219\,[0.01073,0.01364]$ & $0.01215\,[0.01083,0.01347]$ & $0.01467\,[0.01251,0.01682]$ \\
Successive-Rejects & $0.00110\,[0.00065,0.00156]$ & $\mathbf{0.00156\,[0.00079,0.00234]}$ & $0.00872\,[0.00733,0.01010]$ & $0.01269\,[0.01102,0.01436]$ & $0.01116\,[0.00942,0.01289]$ \\
Adjacent-BAI & $\mathbf{0.00107\,[0.00062,0.00152]}$ & $0.00160\,[0.00087,0.00233]$ & $0.00564\,[0.00396,0.00732]$ & $0.01510\,[0.01317,0.01704]$ & $0.01518\,[0.01255,0.01782]$ \\
P1-RAGE & $0.00841\,[0.00799,0.00884]$ & $0.00834\,[0.00778,0.00891]$ & $0.01442\,[0.01337,0.01547]$ & $0.01785\,[0.01657,0.01913]$ & $0.01421\,[0.01315,0.01527]$ \\
\bottomrule
\end{tabular}}
\end{table}

\begin{table}[H]
\caption{\emph{Afternoon mean target-time best-arm identification probability with 95\% confidence intervals.}}
\label{tab:nyc-target-afternoon-identification}
\centering
\resizebox{\linewidth}{!}{%
\begin{tabular}{lccccc}
\toprule
Method & $B/K=2$ & $B/K=4$ & $B/K=6$ & $B/K=8$ & $B/K=16$ \\
\midrule
SignCount-SH (Bernstein) & $0.616\,[0.564,0.669]$ & $0.328\,[0.263,0.393]$ & $0.293\,[0.216,0.370]$ & $0.615\,[0.549,0.681]$ & $0.747\,[0.682,0.811]$ \\
SignCount-SH (Hoeffding) & $0.616\,[0.563,0.668]$ & $0.319\,[0.250,0.389]$ & $0.271\,[0.190,0.352]$ & $0.621\,[0.554,0.689]$ & $\mathbf{0.750\,[0.686,0.814]}$ \\
Full-prefix SH & $0.669\,[0.619,0.719]$ & $0.337\,[0.270,0.404]$ & $0.355\,[0.266,0.443]$ & $\mathbf{0.633\,[0.567,0.698]}$ & $0.632\,[0.554,0.711]$ \\
Vanilla-SH & $0.615\,[0.562,0.668]$ & $0.319\,[0.250,0.388]$ & $0.271\,[0.190,0.352]$ & $0.621\,[0.554,0.689]$ & $\mathbf{0.750\,[0.686,0.814]}$ \\
Successive-Rejects & $\mathbf{0.711\,[0.666,0.755]}$ & $\mathbf{0.544\,[0.483,0.604]}$ & $0.201\,[0.109,0.294]$ & $0.321\,[0.226,0.417]$ & $0.649\,[0.578,0.720]$ \\
Adjacent-BAI & $0.706\,[0.655,0.756]$ & $0.539\,[0.483,0.596]$ & $0.237\,[0.166,0.308]$ & $0.225\,[0.126,0.323]$ & $0.546\,[0.480,0.612]$ \\
P1-RAGE & $0.371\,[0.357,0.385]$ & $0.399\,[0.381,0.417]$ & $\mathbf{0.370\,[0.340,0.401]}$ & $0.348\,[0.318,0.378]$ & $0.384\,[0.370,0.399]$ \\
\bottomrule
\end{tabular}}
\end{table}

\begin{table}[H]
\caption{\emph{Afternoon target-time mean simple regret with 95\% confidence intervals.}}
\label{tab:nyc-target-afternoon-regret}
\centering
\resizebox{\linewidth}{!}{%
\begin{tabular}{lccccc}
\toprule
Method & $B/K=2$ & $B/K=4$ & $B/K=6$ & $B/K=8$ & $B/K=16$ \\
\midrule
SignCount-SH (Bernstein) & $0.00206\,[0.00164,0.00248]$ & $0.00467\,[0.00388,0.00546]$ & $0.00502\,[0.00420,0.00583]$ & $0.00229\,[0.00165,0.00293]$ & $\mathbf{0.00109\,[0.00064,0.00154]}$ \\
SignCount-SH (Hoeffding) & $0.00207\,[0.00164,0.00249]$ & $0.00473\,[0.00392,0.00554]$ & $0.00525\,[0.00440,0.00610]$ & $0.00234\,[0.00168,0.00301]$ & $0.00110\,[0.00063,0.00157]$ \\
Full-prefix SH & $0.00161\,[0.00128,0.00195]$ & $0.00446\,[0.00371,0.00522]$ & $\mathbf{0.00434\,[0.00341,0.00526]}$ & $\mathbf{0.00210\,[0.00145,0.00275]}$ & $0.00212\,[0.00147,0.00277]$ \\
Vanilla-SH & $0.00207\,[0.00165,0.00249]$ & $0.00473\,[0.00392,0.00554]$ & $0.00525\,[0.00440,0.00610]$ & $0.00234\,[0.00168,0.00301]$ & $0.00110\,[0.00063,0.00157]$ \\
Successive-Rejects & $\mathbf{0.00128\,[0.00098,0.00159]}$ & $\mathbf{0.00291\,[0.00229,0.00353]}$ & $0.00610\,[0.00505,0.00714]$ & $0.00490\,[0.00383,0.00596]$ & $0.00249\,[0.00141,0.00357]$ \\
Adjacent-BAI & $0.00135\,[0.00093,0.00178]$ & $0.00294\,[0.00233,0.00354]$ & $0.00542\,[0.00459,0.00624]$ & $0.00597\,[0.00487,0.00708]$ & $0.00387\,[0.00256,0.00518]$ \\
P1-RAGE & $0.00704\,[0.00661,0.00748]$ & $0.00562\,[0.00526,0.00598]$ & $0.00525\,[0.00476,0.00574]$ & $0.00599\,[0.00554,0.00643]$ & $0.00656\,[0.00595,0.00718]$ \\
\bottomrule
\end{tabular}}
\end{table}

\end{document}